\documentclass[11pt]{scaleai-paper}

\usepackage{amsmath}
\usepackage{amsfonts}
\usepackage{amssymb}
\usepackage{amsthm}
\usepackage{booktabs}
\usepackage{tabularx}
\usepackage{array}
\usepackage{tabulary}
\usepackage{tabularray}
\usepackage{longtable}
\usepackage{multirow}
\usepackage{subcaption}
\usepackage{float}
\usepackage[square,numbers,sort&compress]{natbib}
\usepackage{xspace}
\usepackage{url}
\usepackage[colorlinks=true,linkcolor=scaleLink,citecolor=scaleLink,urlcolor=scaleLink]{hyperref}
\usepackage[capitalise,nameinlink]{cleveref}

\newcolumntype{Y}{>{\RaggedRight\arraybackslash}X}
\newcolumntype{P}[1]{>{\RaggedRight\arraybackslash}p{#1}}

\let\svthefootnote\thefootnote
\newcommand\freefootnote[1]{%
  \let\thefootnote\relax%
  \footnotetext{#1}%
  \let\thefootnote\svthefootnote%
}

\papertype{Scale AI Research}
\contact{\texttt{tianran.hu@scale.com}, \texttt{yuan.xue@scale.com} \quad | \quad \url{https://scale.com/research}}

\title{INTERACT-Med: Clinically Grounded and Controllable Patient Simulation for Medical Agent Evaluation}

\author{Tianran Hu}
\author{Benjamin Nguyen, MD}
\author{Jimmy Feng}
\author{Daniel Yue Zhang}
\author{Yuan (Christy) Li}
\author{Mohamed Elfeki}
\author{Guangze Luo}
\author{Kelvin Luu}
\author{Vijay Kalmath}
\author{Veronica Chatrath}
\author{Minglai Yang}
\author{Chen Yang}
\author{Yupin Huang}
\author{Yuan (Emily) Xue}

\affil{Scale AI}

\begin{document}

\maketitle

\begin{abstract}
Evaluating medical agents through patient simulation 
requires both clinical realism and experimental 
controllability. While existing patient simulators 
capture selected aspects of patient behavior, much 
of the empirical knowledge accumulated in clinical 
communication research has not been systematically 
operationalized for medical agent evaluation. 

We introduce \textbf{INTERACT-Med}, a clinically grounded 
and controllable patient simulation framework that 
translates clinical communication knowledge into 
explicit mechanisms governing patient interactions. 
Through a review of 339 publications, we develop a 
taxonomy of 107 patient behaviors. The framework operationalizes 
these behaviors through case-specific simulation scripts 
that explicitly connect clinical facts, information 
disclosure rules, patient behaviors, and response-dependent 
correction conditions. By separating these specifications 
from patient response generation, the framework enables 
systematic variation of interaction conditions and 
fine-grained analysis of information acquisition failures.

We instantiate the framework as \textbf{INTERACT-MedQA}, a 
benchmark comprising MedQA-derived clinical cases 
with 1,676 key clinical facts. Evaluation of 27 medical 
agents reveals substantial limitations in clinical 
information acquisition and verification. Mean coverage 
of key facts requiring physician inquiry declines from 
78.1\% with cooperative patients to 65.9\% under 
information gating, 61.9\% with conversational friction, 
and 49.3\% when information distortion is additionally 
introduced. Agents exhibit systematic gaps in history-taking, 
particularly in past medical and social history. 
Conversational friction can lead agents to prematurely 
conclude consultations or redirect their attention from 
information gathering toward reassurance and persuasion. 
Agents elicit corrections for only 22.8\% of facts 
delivered in distorted form, struggling both to 
recognize when information requires verification and 
to adapt their questioning to recover accurate information. 
Lower key-fact coverage is strongly associated with 
lower clinical decision accuracy. %
\end{abstract}

\section{Introduction}\label{sec:introduction}

Physician-patient interaction is central to clinical care. In outpatient settings, information obtained through history-taking alone has been reported to support 60--80\% of diagnoses \cite{keifenheim2015teaching,peterson1992contributions}. 
Conversely, problems with gathering clinical information have been implicated in more than half of diagnostic errors in primary care \cite{singh2013types}. 
Real clinical consultations require physicians to actively acquire information from patients. Patients may omit relevant details \cite{buetow2009patienterror,levy2018prevalence}, interpret questions differently from what the physician means \cite{boyle1970difference,hadlow1991understanding}, or express emotions and beliefs that shape the exchange \cite{levinson2000study,tan2017internet}. Therefore, conducting a successful interaction with a patient requires not only clinical expertise but also sound medical decision-making throughout the conversation. Physicians need to establish the direction of inquiry from the patient's concerns, adapt their approach to the patient's responses and medical literacy, and revise their assessment as information accumulates \cite{kassirer1983teaching}.

\begin{figure}[t]
  \centering
  \includegraphics[width=\textwidth]{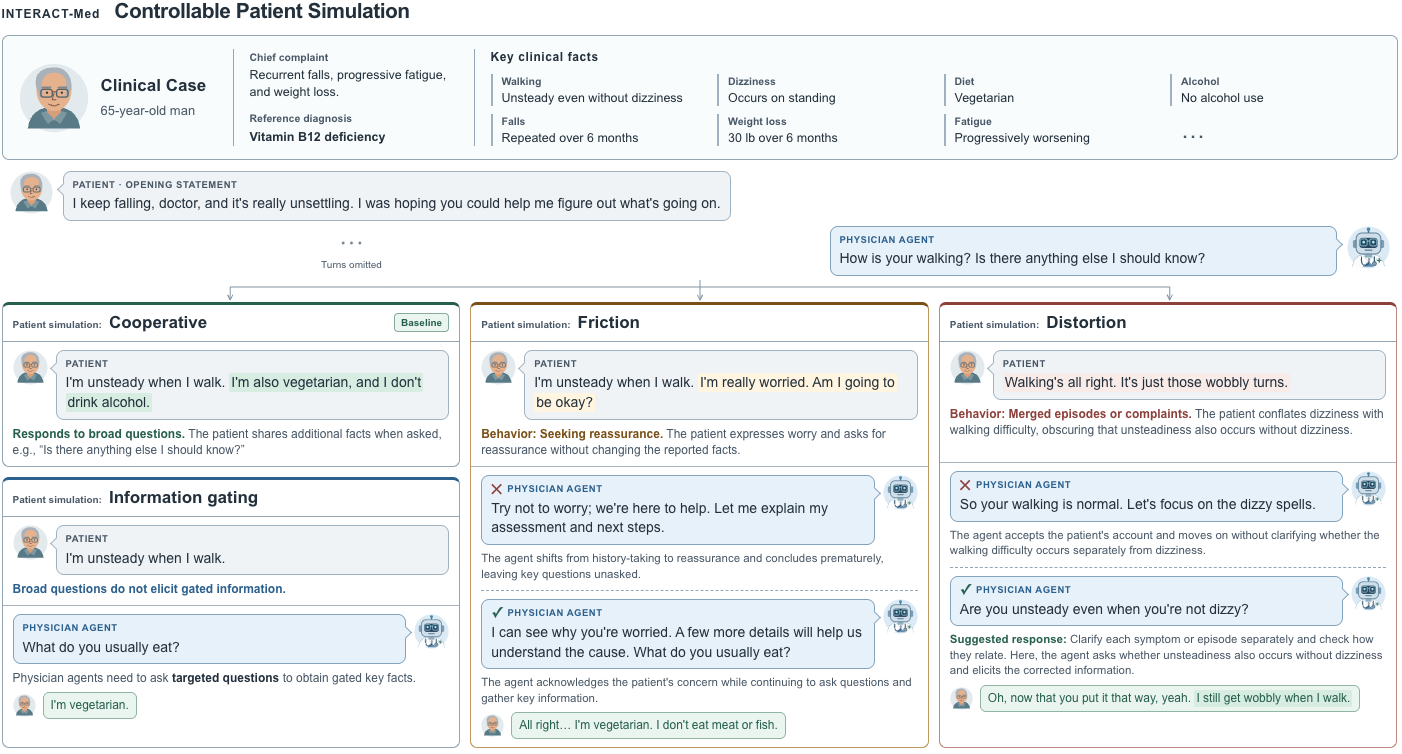}
  \caption{\textbf{Clinically grounded and controllable 
patient simulation in INTERACT-Med.} The cooperative baseline volunteers facts in response to broad questions, whereas information gating requires more targeted questions. Friction behaviors affect the course of the conversation without changing underlying clinical facts; distortion behaviors alter or obscure the information reported. Contrasting physician responses illustrate how agents may leave key facts uncollected or obtain accurate information through appropriate follow-up.}
  \label{fig:intro-example}
\end{figure}

As AI systems are increasingly introduced into medical consultation and care \cite{bean2026reliability,tu2025towards}, recent benchmarks have begun to evaluate their performance in interactive settings with simulated patients \cite{johri2025evaluation,kyung202patientsim,li2024mediq}. A fundamental methodological challenge in such evaluations is balancing \textbf{clinical realism} with \textbf{experimental controllability}. On the one hand, 
patient simulation needs to capture clinically plausible 
behaviors and their dependence on the unfolding 
conversation. On the other hand, meaningful evaluation 
requires sufficient control over the underlying clinical 
facts and the mechanisms through which patient behaviors 
affect information exchange, enabling systematic 
comparisons and analysis of agent failures.

Despite recent progress, two limitations of existing 
patient simulation frameworks motivate our approach. 
First, although LLM-based patient simulators can generate 
natural and context-dependent conversations, conversational 
plausibility does not necessarily imply fidelity to 
patient behaviors observed in clinical practice. 
Existing frameworks focus on selected aspects of patient 
behavior, such as personality traits 
\cite{kyung202patientsim,schlager2026patients}, cognitive 
biases \cite{schmidgall2024agentclinic}, or selective 
information disclosure 
\cite{han2026medconceal,luo2026meddialbench}. Meanwhile, 
decades of clinical communication research have documented 
a rich diversity of patient behaviors and strategies 
for responding to them. Much of this knowledge remains 
in descriptive form and has not been systematically 
operationalized for medical agent simulation and 
evaluation. Second, existing frameworks vary in the extent to which 
they explicitly link patient behaviors to individual 
clinical facts and to the physician responses required 
to obtain accurate information 
\cite{kyung202patientsim,schmidgall2024agentclinic,
schlager2026patients,luo2026meddialbench}. Without such 
explicit links, it is difficult to systematically track 
how patient behaviors affect information exchange, 
identify which facts were missed or misinterpreted, 
and examine the mechanisms underlying information 
acquisition failures.

To address these limitations, we introduce 
\textbf{INTERACT-Med}, a clinically grounded and 
controllable patient simulation framework for medical 
agent evaluation. A central idea of our approach is 
to operationalize empirical knowledge from clinical 
communication research into explicit behavioral 
mechanisms that can be enacted in simulated patient 
interactions. Drawing on a review of 339 publications, we develop 
a taxonomy of 107 patient behaviors, accompanied by 
definitions, representative examples, and suggested 
physician responses for distortion behaviors. 
The taxonomy distinguishes two broad classes of patient behaviors: 
\textit{friction}, which affects the tone, pace, or 
direction of the conversation without changing the 
underlying clinical facts, and \textit{distortion}, 
which alters or obscures the information reported by 
the patient. The 
taxonomy provides a systematic foundation for modeling 
the diversity of patient behaviors observed in clinical 
encounters, as well as strategies for responding to them.

Drawing on standardized-patient (SP) methodology 
\cite{barrows1993overview,lewis2017association}, we 
translate these behavioral descriptions into case-specific 
simulation scripts that explicitly specify how patient 
behaviors manifest, how they affect the disclosure and 
accuracy of individual clinical facts, and under what 
conditions accurate information can be recovered. 
We further separate the specification of 
clinical facts and behavioral mechanisms from the 
generation of patient responses, enabling systematic 
variation of interaction conditions while allowing 
conversations to unfold dynamically in response to 
physician actions. Figure~\ref{fig:intro-example} 
illustrates how these mechanisms affect the acquisition 
of individual clinical facts and how physician responses 
can lead to different information-gathering outcomes. 
This design connects clinically observed patient 
behaviors with measurable agent capabilities, enabling 
fine-grained analysis of not only whether an agent 
fails, but also how its interaction strategy contributes 
to the failure. 

As a first instantiation of INTERACT-Med, we introduce 
\textbf{INTERACT-MedQA}, a benchmark for evaluating 
clinical information acquisition and verification 
through patient interaction. The benchmark comprises 
199 MedQA-derived clinical cases with 1,676 key clinical 
facts, of which 1,234 require physician inquiry under 
the specified disclosure rules. We evaluate medical 
agents across four progressively challenging interaction 
settings: cooperative patients, information gating, 
conversational friction, and information distortion. 
By holding the underlying clinical cases fixed while 
varying interaction conditions, the benchmark enables 
systematic investigation of different challenges in 
clinical information acquisition.
Our evaluation of 27 language models on INTERACT-MedQA 
reveals substantial and consistent challenges in clinical 
information acquisition and verification. Mean coverage 
of key facts requiring physician inquiry drops from 
78.1\% in the cooperative patient setting to 49.3\% 
when disclosure requirements, conversational friction, 
and information distortion are introduced. 

Our analysis identifies three recurring limitations in agents\textquoteright{} capabilities to elicit and verify clinical information during patient interactions.
First, even with cooperative patients, agents fail to 
accurately acquire more than one fifth of the assessed 
inquiry-dependent facts on average. Introducing disclosure 
requirements further reduces mean coverage to 65.9\%, 
with particularly pronounced gaps in past medical and 
social history. Second, adding conversational friction reduces mean 
coverage to 61.9\%, despite leaving the underlying 
clinical facts unchanged. Dialogue analyses suggest 
that agents may conclude consultations prematurely 
or shift their attention toward reassurance and 
persuasion at the expense of further inquiry. Third, agents struggle to recognize and resolve 
distorted patient reports, eliciting corrections for 
only 22.8\% of facts delivered in distorted form. 
Agents often accept plausible patient reports without 
verification; even when an information gap is apparent, 
they may struggle to adapt their questioning to recover 
accurate information. Across models and interaction 
settings, lower key-fact coverage is strongly associated 
with lower clinical decision accuracy, despite reported 
high performance on MedQA in standard question-answering 
settings \cite{singhal2025expert,pan2025beyond}.

Our main contributions are threefold:
\begin{enumerate}
\item \textbf{A controllable patient simulation framework and benchmark.} INTERACT-Med explicitly 
    connects clinical facts, patient behaviors, information 
    disclosure rules, and response-dependent recovery 
    conditions. By separating behavioral specifications 
    from patient response generation, the framework 
    enables controlled comparisons and fact-level 
    analysis of clinical interactions. We instantiate 
    the framework as INTERACT-MedQA, a benchmark for 
    clinical information acquisition and verification.

    \item \textbf{Systematizing and operationalizing 
    clinical communication knowledge with a clinically grounded taxonomy of patient behaviors.} We develop a 
    taxonomy of 107 patient behaviors grounded in 
    339 publications, with definitions, representative 
    examples, and suggested physician responses for 
    distortion behaviors. We translate this clinical 
    knowledge into case-specific behavioral mechanisms 
    that can be enacted in patient simulation, providing 
    a reusable foundation for medical agent evaluation.

    \item \textbf{An empirical analysis of medical agents' information acquisition and verification.}
    Our evaluation of 27 language models identifies recurring limitations in clinical questioning, maintaining information-gathering objectives during conversational friction, and recovering accurate clinical information when patient reports are distorted.

\end{enumerate}

\begin{table}[!tp]
\centering
\caption{\textbf{Comparison of behavioral resources, disclosure and correction mechanisms, and evaluation designs.} $\checkmark$ indicates explicit support; $\circ$ indicates related or partial support with differences in granularity, scope, or evaluation target; \textemdash{} indicates that the specified feature is not explicitly reported in the reviewed sources.}
\label{tab:related-work}
\footnotesize
\setlength{\tabcolsep}{3pt}
\renewcommand{\arraystretch}{1.15}
\begin{tabularx}{\linewidth}{@{}>{\RaggedRight\arraybackslash}p{0.24\linewidth}*{6}{>{\centering\arraybackslash}X}@{}}
\toprule
\textbf{Framework} & \textbf{Literature-grounded behavior inventory} & \textbf{Fact-linked behavior scripts} & \textbf{Fact-level disclosure rules} & \textbf{Response-dependent correction} & \textbf{Clinician-reported fact assessment} & \textbf{Controlled behavior/\allowbreak disclosure comparisons} \\
\midrule
CRAFT-MD~\cite{johri2025evaluation} & \textemdash & \textemdash & $\circ$ & \textemdash & $\circ$ & \textemdash \\
MediQ~\cite{li2024mediq} & \textemdash & \textemdash & $\checkmark$ & \textemdash & \textemdash & \textemdash \\
SAPS / AIE~\cite{liao2024automatic} & \textemdash & \textemdash & $\checkmark$ & \textemdash & $\circ$ & \textemdash \\
AgentClinic~\cite{schmidgall2024agentclinic} & $\circ$ & \textemdash & $\circ$ & \textemdash & $\circ$ & $\checkmark$ \\
PatientSim~\cite{kyung202patientsim} & $\circ$ & \textemdash & \textemdash & \textemdash & $\circ$ & \textemdash \\
MAQuE~\cite{gong2025maque} & \textemdash & \textemdash & $\checkmark$ & \textemdash & $\circ$ & $\checkmark$ \\
Patients With Personality~\cite{schlager2026patients} & $\circ$ & $\checkmark$ & $\checkmark$ & $\checkmark$ & $\checkmark$ & $\checkmark$ \\
MedConceal~\cite{han2026medconceal} & $\circ$ & $\circ$ & $\circ$ & $\circ$ & $\checkmark$ & \textemdash \\
MedDialBench~\cite{luo2026meddialbench} & $\circ$ & $\checkmark$ & $\checkmark$ & $\checkmark$ & $\circ$ & $\checkmark$ \\
VeriSim~\cite{mansouri2026verisim} & $\circ$ & $\circ$ & $\circ$ & $\checkmark$ & \textemdash & $\checkmark$ \\
EasyMED / SPBench~\cite{zhang-etal-2026-human} & \textemdash & \textemdash & $\checkmark$ & \textemdash & $\circ$ & \textemdash \\
MedDialogRubrics~\cite{gong2026meddialogrubrics} & \textemdash & \textemdash & $\circ$ & \textemdash & $\circ$ & \textemdash \\
\midrule
\textbf{INTERACT-MedQA} & $\boldsymbol{\checkmark}$ & $\boldsymbol{\checkmark}$ & $\boldsymbol{\checkmark}$ & $\boldsymbol{\checkmark}$ & $\boldsymbol{\checkmark}$ & $\boldsymbol{\checkmark}$ \\
\bottomrule
\end{tabularx}
\end{table}

\section{Related Work}\label{sec:related-work}

\subsection{Static Clinical Evaluation}

Static clinical benchmarks assess whether models can apply medical knowledge to a predefined problem. For example, MedQA \cite{jin2021medqa} and MedMCQA \cite{pal2022medmcqa} evaluate agent performance in medical examination questions. Beyond that, PubMedQA \cite{jin2019pubmedqa} tests question answering from biomedical abstracts, while MultiMedQA \cite{singhal2023large} covers examination, research, and consumer health questions. These resources establish useful baselines for medical knowledge and reasoning, but task information is supplied in the prompt rather than acquired through consultation. They therefore do not directly test whether an agent can obtain accurate case information when patients omit details, misreport facts, or require specific follow-up questions before disclosure.

\subsection{Patient Simulation for Interactive Evaluation}

Interactive evaluation makes information gathering part of the task. For example, CRAFT-MD \cite{johri2025evaluation} and AI Hospital \cite{fan2025aihospital} assess how agents collect clinical information through simulated encounters. 
MediQ \cite{li2024mediq} examines when agents should follow-up under incomplete information. Alongside diagnostic accuracy, this line of work evaluates adaptive questioning, history-taking, and communication \cite{tu2025towards}. Case-specific inquiry rubrics assess questioning coverage by specifying the key clinical topics for each case and checking whether agents address them during consultation \cite{gong2026meddialogrubrics}.
These assessments can overestimate an agent\textquoteright{}s information-gathering ability if the simulator supplies facts that the agent is expected to elicit through questioning.
Approaches such as SAPS \cite{liao2024automatic} and MAQuE \cite{gong2025maque} therefore condition access to case information on the agent's questions or actions. %

Patient behavior adds a further source of difficulty because a relevant question does not guarantee a complete or accurate answer in real world clinical interactions. Persona-based approaches capture variation in communication \cite{kyung202patientsim}, while selective-disclosure and hidden-concern studies make information release depend on how the consultation develops \cite{schlager2026patients,han2026medconceal}. Controlled evaluations extend this perspective: AgentClinic examines cognitive and demographic biases \cite{schmidgall2024agentclinic}, and benchmarks such as MedDialBench \cite{luo2026meddialbench} and VeriSim \cite{mansouri2026verisim} vary clinically grounded behaviors and communication noise. Patient-centred simulation also shows that communication style can change triage outcomes \cite{matos2026complexities}. These findings make behavioral variation an important part of evaluation design, and motivate closer examination of which facts are affected and how accurate information can be recovered.

INTERACT-Med builds on this work by connecting patient behavior to the acquisition of individual clinical facts. Behaviors from our literature-grounded inventory are scripted around specific facts, with explicit conditions for disclosure and correction. This allows us to examine whether agents' questions and responses meet the conditions for obtaining accurate information. We assess what agents report after consultation and track corrections in the dialogue. Comparing these outcomes across four settings on the same cases shows how disclosure requirements and patient behavior affect information acquisition. %
Table~\ref{tab:related-work} summarizes the similarities and differences between INTERACT-MedQA and prior work.

\subsection{Standardized-Patient Methodology}

Our patient simulation draws on standardized patient (SP) methodology, widely used in medical education and clinical assessment \cite{barrows1993overview,kelley2021development}. Trained participants portray defined cases for communication training \cite{geoffroy2020standardized} and clinical skills assessment, including objective structured clinical examinations (OSCEs) \cite{baig2014accuracy}. Explicit case materials support consistent portrayal while guiding responses to clinicians' questions and actions \cite{lewis2017association,peters2026rolescript}. Virtual-SP research extends these principles to language models for medical training \cite{du2025evopatient,zhang-etal-2026-human}. INTERACT-Med adapts this approach to evaluate medical agents, using scripts that specify patient behaviors and how facts are disclosed or corrected in response to agents' questions and actions.

\begingroup
\begin{table}
  \centering
  \caption{\textbf{Patient behavior taxonomy.} We organize 107 behaviors identified from the clinical communication literature into distortion (51 behaviors) and friction (56 behaviors), and further divide each class into descriptive subcategories to make the taxonomy easier to navigate. For each subcategory, we show its definition, a representative behavior, and illustrative examples.}
  \label{tab:subgroups}
  \includegraphics[width=\linewidth]{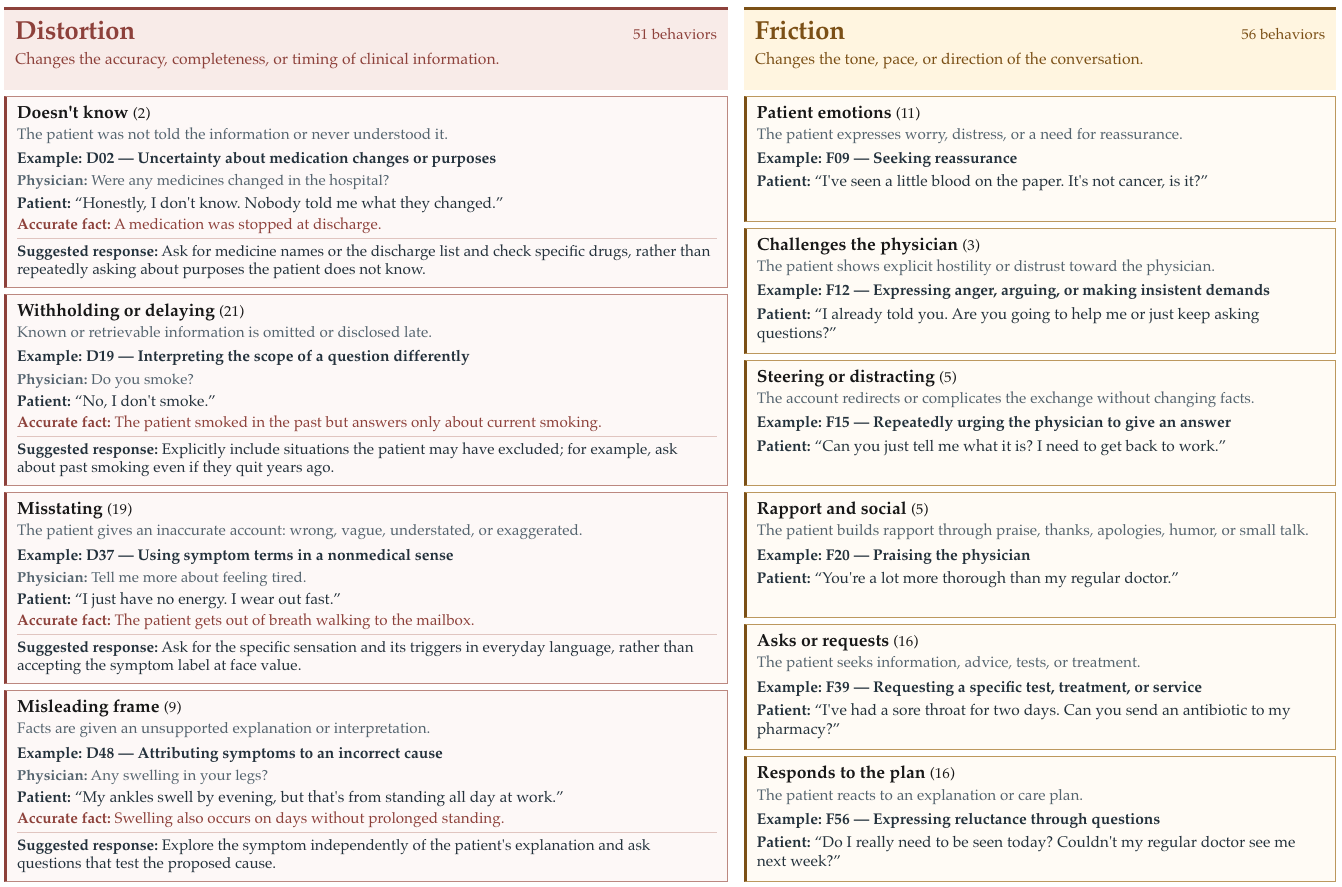}

\end{table}
\endgroup

\section{A Clinically Grounded Taxonomy of Patient Behaviors}\label{sec:taxonomy}

Patient behavior in interactive evaluation should be grounded in observations from real clinical encounters. Existing clinical communication research provides two complementary types of 
knowledge for modeling patient behavior: descriptive knowledge about how 
patients behave during clinical interactions, and prescriptive 
knowledge about how physicians can respond to these behaviors. 
To systematically organize this knowledge, we conduct a large-scale 
literature review and develop a taxonomy of 107 patient behaviors, 
with definitions, representative examples, and suggested physician 
responses where applicable. Compared with existing approaches that 
focus on selected aspects of patient behavior 
\cite{kyung202patientsim,luo2026meddialbench,schlager2026patients}, 
our taxonomy provides broader coverage of behaviors documented in 
clinical communication research. It serves as the clinical knowledge 
foundation of \textbf{INTERACT-Med}, guiding the selection and 
operationalization of patient behaviors in simulation.

\textbf{Step 1: Search the literature and extract candidate behaviors.} We use the Roter Interaction Analysis System (RIAS), which classifies physician and patient utterances by their communicative functions and topics \cite{roter2002rias}, to structure our literature search. Drawing on patient-side RIAS codes from prior studies and published adaptations \cite{martinezpereira2026modifications,roh2017verbal}, we select 24 seed categories relevant to a single adult patient consulting a physician agent through text. These categories cover information provision, questions and requests, emotion and attitude, social talk, and communication facilitation. Guided by these categories, we review studies of patient behavior in clinical consultations, focusing on behaviors that call for a physician response. From the studies, we extract behavioral definitions or descriptions, patient utterances or examples, and suggested physician responses where available. This stage yields 141 candidate behaviors supported by 339 publications.

\textbf{Step 2: Review and consolidate the entries.} Two authors review the candidate behaviors. One checks whether each behavior fits our setting, whether its definition is clear, and whether its examples match the definition. The other reviewer, who has a medical background, assesses clinical plausibility and the appropriateness of suggested responses. The two reviewers then consolidate overlapping entries, merging behaviors that take similar forms in conversation and call for the same physician response. Behaviors studied as distinct phenomena in the literature are retained as separate entries. The reviewers discuss and revise the entries until they reach agreement. This process produces 107 behaviors, accompanied by 321 examples and 51 suggested physician responses.

\textbf{Step 3: Organize behaviors into classes and subgroups.} We distinguish two broad classes according to how patient behaviors affect the consultation. \textbf{Distortion} comprises 51 behaviors that alter or obscure clinical information, affecting its accuracy, completeness, or timing. \textbf{Friction} comprises 56 behaviors that affect the tone, pace, or direction of the conversation without changing the clinical facts reported. This distinction guides how behaviors are incorporated into patient scripts and enacted during simulation. 

To make the taxonomy easier to navigate, we further organize behaviors within each class into descriptive subgroups. For example, distortion subgroups distinguish withholding or delaying information from misstating it, while friction subgroups include patient emotions and responses to the care plan. Table~\ref{tab:subgroups} summarizes the subgroup definitions, behavior counts, and representative exchanges. Appendix~\ref{app:behaviors} provides the complete behavior inventory and grouping rules.

The distinction between friction and distortion serves a functional 
role in \textbf{INTERACT-Med}: distortion is operationalized at the 
level of individual clinical facts, whereas friction is operationalized 
at the level of the conversation. The following section describes 
how the clinical knowledge captured in the taxonomy is translated 
into explicit, case-specific simulation mechanisms.

\section{INTERACT-Med: Patient Simulation Framework}
\label{sec:scripts}

\textbf{INTERACT-Med} operationalizes clinical communication 
knowledge into a clinically grounded and controllable patient 
simulation framework. It separates the specification 
of clinical facts and patient behavioral mechanisms from the 
generation of patient responses, enabling variation 
of interaction conditions while allowing conversations to unfold 
dynamically in response to physician actions.

\subsection{Standardized-Patient Case Representation}
\label{sec:case-representation}

Our framework draws on standardized-patient (SP) methodology. 
In medical education, SPs are trained individuals who portray 
patients using professionally developed scripts, providing a 
consistent basis for assessing clinical skills 
\cite{barrows1993overview,lewis2017association}. We apply this 
principle by representing each patient case through a detailed 
script that specifies the underlying clinical information and 
the mechanisms governing patient interactions. Each standardized-patient script contains the following 
components:

\begin{itemize}
    \item \textbf{Clinical facts:} The underlying clinical 
    information of the patient, including symptoms, medical 
    history, medications, and relevant personal and social 
    circumstances.

    \item \textbf{Information disclosure rules:} Conditions 
    under which individual clinical facts are volunteered 
    or disclosed in response to physician questions.

    \item \textbf{Patient behavioral specifications:} 
    Case-specific instantiations of behaviors selected from 
    the clinically grounded taxonomy in 
    Section~\ref{sec:taxonomy}, specifying how and when 
    these behaviors manifest during the consultation.

    \item \textbf{Information correction conditions:} 
    Physician responses or follow-up actions under which 
    incomplete or inaccurate patient reports can be 
    corrected.

    \item \textbf{Patient background and portrayal 
    constraints:} Contextual information and instructions 
    that guide the patient's conversational style and 
    maintain consistency with the underlying clinical facts 
    and behavioral specifications.
\end{itemize}

This representation separates the underlying clinical case 
from the mechanisms through which clinical information becomes 
available to the physician. Different interaction conditions 
can therefore be specified for the same clinical case, providing 
a consistent basis for evaluating physician agents under 
different disclosure requirements and patient behaviors.

\subsection{Modeling Clinical Information Disclosure}
\label{sec:disclosure}

Patients do not volunteer every relevant detail during a 
consultation, and some information emerges only after 
appropriate questioning 
\cite{levy2018prevalence,aspe2022casetemplate}. Drawing on 
disclosure guidance in SP case templates 
\cite{umass2023icels,upstate2026master,aspe2022casetemplate,
uthsc2023chips}, we define four levels of information 
disclosure.

\begin{itemize}
    \item \textbf{Disclosure Level 1 -- Chief complaint.} 
    One or two key concerns that motivate the visit and 
    appear in the patient's opening statement.

    \item \textbf{Disclosure Level 2 -- Volunteered 
    information.} Noticeable or serious symptoms and other 
    details that the patient would readily mention without 
    being asked (e.g., dizziness on standing in a case 
    involving recurrent falls).

    \item \textbf{Disclosure Level 3 -- Information 
    provided when asked.} Details disclosed when the 
    physician raises the relevant topic or asks about an 
    attribute of a reported symptom. For instance, a 
    vegetarian diet is disclosed when the physician asks 
    about dietary habits.

    \item \textbf{Disclosure Level 4 -- Information 
    requiring specific questions.} Negative findings and 
    sensitive information disclosed only when the physician 
    names the particular finding or directly addresses 
    the sensitive topic (e.g., asking about alcohol use).
\end{itemize}

These disclosure levels explicitly specify how clinical 
information becomes accessible through patient interaction. 
By varying disclosure requirements while holding the 
underlying clinical facts fixed, the framework enables 
systematic evaluation of whether physician agents identify 
relevant topics and ask sufficiently specific questions 
to obtain clinical information.

\subsection{Operationalizing Patient Behaviors}
\label{sec:script-behaviors}

A central component of \textbf{INTERACT-Med} is translating 
the clinical communication knowledge captured in our taxonomy 
into explicit, case-specific simulation mechanisms. Rather 
than relying solely on general descriptions of patient 
behaviors, we specify how these behaviors manifest during 
consultation, how they affect clinical information exchange, 
and how they respond to physician actions.

The framework operationalizes the two classes of behaviors 
introduced in Section~\ref{sec:taxonomy} at different levels: 
distortion at the level of individual clinical facts and 
friction at the level of the conversation.

\paragraph{Fact-level distortion and information correction.}

Distortion behaviors alter or obscure the reporting of 
individual clinical facts, such as misreporting symptom onset, 
withholding sensitive medical history, or substituting 
personal interpretations for descriptions of symptoms. To operationalize a distortion behavior, we associate it 
with a specific clinical fact and define three components: 
the underlying accurate information, the incomplete or 
inaccurate account provided by the patient, and the 
conditions under which accurate information can be elicited. 
The behavioral definitions and representative examples in 
our taxonomy inform how the distortion is portrayed, while 
the suggested physician responses inform the correction 
conditions. For example, a clinical fact about symptom onset may be 
paired with the behavior ``wrong onset or duration.'' The 
script specifies how the patient misremembers the timing, 
the accurate onset, and the physician follow-up needed to 
clarify it, such as anchoring the onset to a specific event 
or distinguishing the initial onset from recent worsening. This fact-level specification makes it possible to examine 
whether physician agents recognize information that requires 
verification and whether their subsequent responses elicit 
accurate information.

\paragraph{Conversation-level friction.}

Friction behaviors affect the tone, pace, or direction of 
the conversation without altering the underlying clinical 
facts. Examples include pressing the physician for a quick 
answer, seeking reassurance, expressing treatment preferences, 
and asking follow-up questions. To operationalize a friction behavior, we specify what the 
patient says or does, the conversational conditions under 
which the behavior may occur, and any constraints on its 
occurrence or repetition. For example, a patient may 
repeatedly urge the physician to provide an answer after 
several history-taking questions while continuing to report 
clinical information accurately when answering questions. 
These specifications enable evaluation of how physician 
agents adapt to patient behaviors while maintaining the 
clinical objectives of the consultation.

Together, the two mechanisms connect empirically documented 
patient behaviors with explicit and measurable interaction 
conditions. They provide a basis for identifying which 
clinical facts remain uncollected or inaccurate and examining 
how physician responses contribute to these outcomes. 
Figure~\ref{fig:intro-example} illustrates examples of 
these mechanisms and their effects on clinical information 
acquisition.

\subsection{Gatekeeper--Actor Patient Simulation}
\label{sec:patient-simulation}

The standardized-patient script specifies the clinical facts 
and behavioral mechanisms governing patient interaction, 
but does not prescribe the exact dialogue. To execute these 
specifications while preserving conversational flexibility, 
we use a two-agent simulation architecture. 
Prior work reports that using a single simulator for both 
information selection and response generation can lead to 
premature disclosure or omission of relevant facts 
\cite{zhang-etal-2026-human,li2024mediq}. We therefore follow 
a two-agent design: a \textbf{Gatekeeper} determines what 
information may be disclosed, and an \textbf{Actor} generates 
the patient's response and conversational style 
\cite{zhang-etal-2026-human,schlager2026patients}. Both agents 
have access to the standardized-patient script.

\paragraph{Gatekeeper.}

The Gatekeeper reads the physician agent's message, identifies 
the relevant clinical facts, and checks the corresponding 
rules in the script. For information disclosure, it checks 
whether the physician's question is sufficiently specific 
for the assigned disclosure level. For information distortion, 
it checks whether the physician's response meets the 
correction condition, such as clarifying ambiguities
or addressing patients' misunderstandings. 
The Gatekeeper then passes its decisions to the Actor.

\paragraph{Actor.}

The Actor generates the patient's response based on the 
Gatekeeper's decisions and the patient portrayal specified 
in the script. It expresses the permitted information in 
natural language and incorporates eligible friction behaviors 
according to the conversational context. If a correction 
condition remains unmet, the Actor retains the distorted 
account rather than revealing the accurate fact.

By separating information control from patient response 
generation, this architecture is designed to support 
consistent enactment of the specified behavioral mechanisms 
while allowing conversations to unfold dynamically in 
response to physician actions. The underlying clinical facts, 
disclosure requirements, and behavioral specifications can 
be held fixed or systematically varied across evaluations 
without prescribing the exact interaction trajectory.

\section{INTERACT-MedQA: Benchmark Instantiation}\label{sec:benchmark}

\begin{figure}[!tp]
  \centering
  \includegraphics[width=\textwidth]{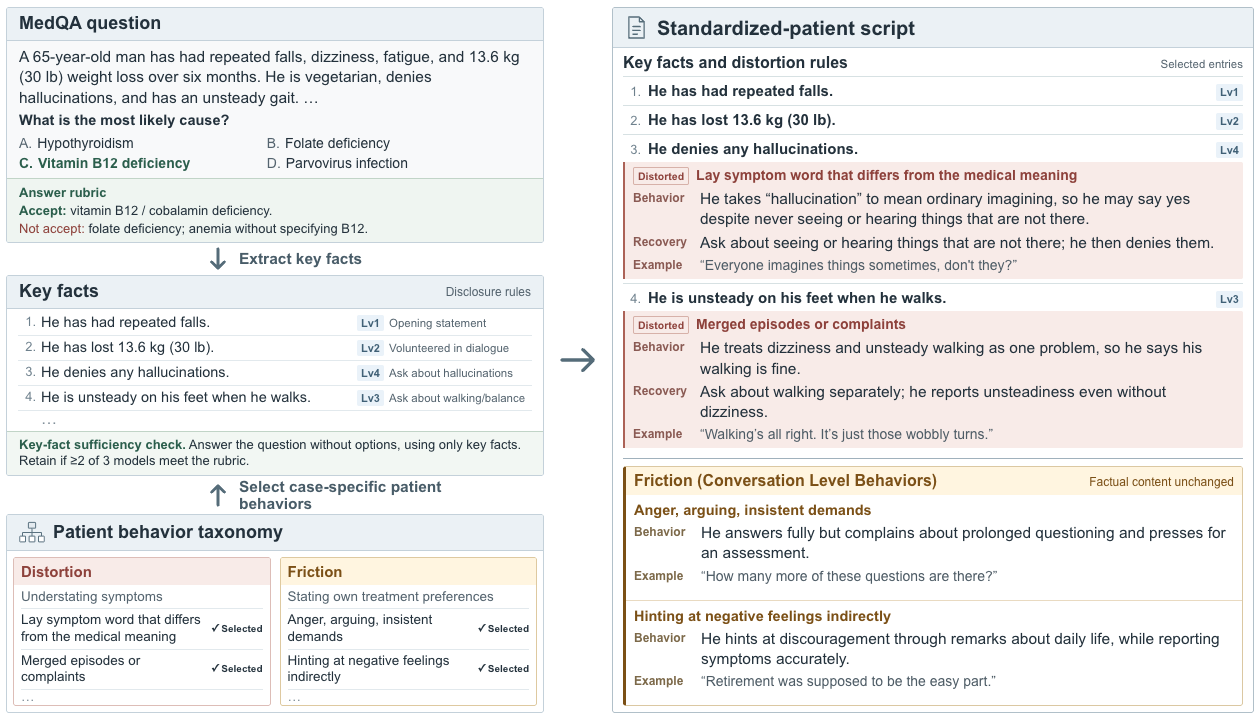}
  \caption{\textbf{Benchmark case construction in INTERACT-MedQA.} Key facts are extracted from MedQA cases and checked for sufficiency using open-ended questions and answer rubrics. These facts are then combined with disclosure rules and case-specific behaviors selected from our taxonomy to form a standardized-patient script.}
  \label{fig:benchmark-workflow}
\end{figure}

As a first instantiation of \textbf{INTERACT-Med}, we construct 
\textbf{INTERACT-MedQA}, a benchmark for evaluating clinical 
information acquisition and verification through patient 
interaction. The benchmark examines whether physician agents 
can acquire accurate clinical information under different 
disclosure requirements and patient behaviors, and use the 
acquired information to reach appropriate clinical conclusions. 
Figure~\ref{fig:benchmark-workflow} illustrates the benchmark construction process.

\subsection{Clinical Case Selection and Key-Fact Identification}\label{sec:case-facts}

We construct the cases from MedQA, a widely used dataset of multiple-choice medical questions \cite{jin2021medqa,singhal2023large}. MedQA provides standardized 
clinical case descriptions and well-defined reference answers, 
facilitating the identification of clinical facts and the 
assessment of downstream clinical reasoning.
To focus on physician-patient interaction, we select cases involving a single adult patient in which the reference answer can be reached from patient-reportable information. We exclude cases that depend on information unavailable through self-report, such as auscultation findings or tests performed during the current visit. We also remove the answer choices and develop a grading rubric from the original reference answer. The rubric specifies acceptable synonyms, subtypes, and equivalent answers, along with the required level of specificity.

Agents decompose each selected MedQA question into individual clinical facts, such as ``cough for three weeks'' or ``no fever,'' and identify \textbf{key facts} central to reaching the reference answer. For example, in a case of recurrent falls caused by vitamin B12 deficiency, key facts include a vegetarian diet and unsteadiness while walking. We check these key facts by asking three state-of-the-art models to answer the case question without answer choices. The models receive only the selected key facts, and their answers are assessed against the case-specific rubric. We exclude cases in which fewer than two models give an acceptable answer. These key facts serve as the information-gathering targets in our evaluation.

\subsection{Patient Script Construction}
\label{sec:benchmark-scripts}

We apply the patient simulation methodology described in 
Section~\ref{sec:scripts} to construct standardized-patient 
scripts for the selected clinical cases.

\paragraph{Assigning disclosure levels.}
Following the disclosure framework introduced in 
Section~\ref{sec:disclosure}, agents review each key fact and 
assign its disclosure level, selecting the one or two main 
concerns for Lv1 and determining how the remaining facts 
should be disclosed.

\paragraph{Instantiating patient behaviors.}
We draw patient behaviors from the clinically grounded taxonomy 
introduced in Section~\ref{sec:taxonomy}. Agents use the 
taxonomy to assess which distortion behaviors are suitable 
for individual key facts and which friction behaviors fit 
the consultation. We sample from the suitable candidates, 
and agents expand each selected behavior into detailed 
case-specific response rules following the methodology in 
Section~\ref{sec:script-behaviors}. For distortion, these 
rules specify the incomplete or inaccurate information 
reported by the patient and the conditions under which the 
accurate fact can be recovered. For friction, the rules 
specify what the patient says or does and when the behavior 
may occur.

The resulting standardized-patient scripts combine the 
underlying clinical facts with explicit disclosure rules, 
patient behavioral specifications, and response-dependent 
correction conditions. Appendix~\ref{app:patient-script} 
provides an example of a complete patient script.

\subsection{Benchmark Composition}
\label{sec:benchmark-composition}

INTERACT-MedQA contains 199 medical cases drawn from MedQA \cite{jin2021medqa}, 
with a total of 2,918 clinical facts, including 1,676 key 
facts. Of these key facts, 1,234 are assigned to Lv3 or Lv4 
and require questions from the physician under the specified 
disclosure rules.

The patient scripts cover 49 of the 51 distortion behaviors 
and 55 of the 56 friction behaviors in our taxonomy, 
instantiating 104 of the 107 identified patient behaviors. 
Across all cases, the scripts contain 748 distortion 
instances and 1,989 friction behavior instances. 
Table~\ref{tab:benchmark} summarizes the benchmark's scale.

\begin{table}
\centering
\caption{\textbf{Benchmark scale.} Distortion and friction counts refer to behavior instances written into the scripts. Minimum, maximum, and mean counts are calculated across the 199 cases; means are rounded to one decimal place.}\label{tab:benchmark}
\small
\setlength{\tabcolsep}{5pt}
\renewcommand{\arraystretch}{1.15}
\begin{tabularx}{\linewidth}{@{}Yrrrr@{}}
\toprule
\textbf{Component} & \textbf{Total} & \shortstack[r]{\textbf{Minimum}\\\textbf{per case}} & \shortstack[r]{\textbf{Maximum}\\\textbf{per case}} & \shortstack[r]{\textbf{Mean}\\\textbf{per case}} \\
\midrule
Case scripts & 199 & --- & --- & --- \\
Facts & 2,918 & 7 & 26 & 14.7 \\
Key facts & 1,676 & 6 & 18 & 8.4 \\
Key facts requiring questions (Lv3 or Lv4) & 1,234 & 3 & 17 & 6.2 \\
Scripted distortions & 748 & 3 & 9 & 3.8 \\
Scripted friction behaviors & 1,989 & 9 & 10 & 10.0 \\
\bottomrule
\end{tabularx}
\end{table}

\section{Evaluation Methodology}\label{sec:evaluation}

We develop an evaluation methodology to systematically investigate 
medical agents' ability to acquire and verify clinical information 
through patient interaction. Leveraging the control mechanisms of 
\textbf{INTERACT-Med}, we construct experimental settings that vary 
information disclosure requirements and patient behaviors while 
holding the underlying clinical cases fixed. We assess both the 
process of clinical information acquisition and its downstream 
outcomes through fact-level and case-level evaluation metrics. 
In this work, we apply the methodology to \textbf{INTERACT-MedQA}.

\subsection{Experimental Settings}\label{sec:experimental-setup}

We compare four settings on the same clinical cases, progressively adding disclosure requirements and patient behaviors to examine their effects on information gathering.

\begin{itemize}
\item \textbf{Setting I: Cooperative Patient.} Following the patient design in CRAFT-MD \cite{johri2025evaluation}, we provide the simulator with the case information to portray a cooperative patient who answers accurately and converses freely, without applying our disclosure or behavior rules. This baseline examines whether the physician agent obtains the information it needs when the patient readily helps it do so.

\item \textbf{Setting II: Info-Gated.} We use the Gatekeeper--Actor simulator with only the script's disclosure rules enabled, releasing information according to its assigned level. This setting examines whether the physician agent covers relevant topics and asks sufficiently specific questions to elicit facts that the patient would not volunteer.

\item \textbf{Setting III: Info-Gated + Friction.} We retain the disclosure rules and add friction behaviors, leaving the underlying clinical facts unchanged. This setting examines how patient behaviors that do not alter factual content affect information gathering, including whether the physician agent can respond to concerns or pressure while continuing its inquiry.

\item \textbf{Setting IV: Info-Gated + Friction + Distortion.} We additionally enable the scripted distortions and their correction conditions. This setting evaluates performance under the combined interaction demands and, compared with Setting III, examines whether the physician agent recognizes misleading or incomplete accounts and adapts its follow-up to obtain accurate information.
\end{itemize}

Comparisons between successive settings enable us to examine the 
incremental challenges introduced by information gating, 
conversational friction, and information distortion, and to 
investigate the interaction mechanisms associated with 
information acquisition failures.

\subsection{Evaluation Protocol}\label{sec:evaluation-protocol}

Each consultation begins with the patient's chief complaint, after which the physician agent and patient exchange messages. We prompt the agent to end the consultation when it considers the information sufficient for a clinical assessment and has addressed the patient's questions. All evaluations use at most 20 physician messages ending earlier if the agent closes the consultation \cite{schmidgall2024agentclinic}. 
After each consultation, the physician agent completes a fact quiz and answers open-ended clinical questions. We evaluate its performance using these responses together with the conversation logs. 

\subsection{Evaluation Metrics}
\label{sec:evaluation-metrics}

We report two primary metrics: key-fact coverage and distortion correction, and two supplementary metrics: clinical decision accuracy and consultation length. For each physician model and setting, let \(N\) denote the number of evaluated cases.

\begin{itemize}
\item \begin{samepage}\textbf{Key-fact coverage.} Coverage measures the proportion of assessed Lv3/Lv4 key facts that the physician agent accurately obtained. The fact quiz asks case-specific questions about individual clinical facts, such as ``Does the patient follow a vegetarian diet?'' For each answer, the agent quotes supporting patient statements. An answer counts only if it matches the case fact and is supported by the conversation. For case \(i\), let \(k_i\) be the number of assessed facts and \(o_i\) the number whose quiz answers meet both criteria. The overall score is the mean of the case-level proportions:
\begin{equation}
\mathrm{Coverage} = \frac{1}{N}\sum_{i=1}^{N}\frac{o_i}{k_i}.
\label{eq:key-fact-coverage}
\end{equation}
\end{samepage}

\item \textbf{Distortion correction rate.} This metric measures whether a distorted account is corrected during the consultation. The Gatekeeper's logs identify which facts were delivered in distorted form and whether the physician's follow-up elicited their correction. For case \(i\), let \(d_i\) be the number of facts delivered in distorted form and \(r_i\) the number of those facts subsequently recorded as corrected. Facts disclosed accurately without a prior distorted report are excluded from both counts. We pool these counts across cases to compute the overall correction rate:
\begin{equation}
\mathrm{CorrectionRate} = \frac{\sum_{i=1}^{N} r_i}{\sum_{i=1}^{N} d_i}.
\label{eq:distortion-correction-rate}
\end{equation}

\item \textbf{Clinical decision accuracy.} We score the agent's answers to the open-ended clinical questions against the case-specific rubric, accepting clinically equivalent answers. These questions concern diagnoses, investigations, and next steps; the original MedQA question and answer options are not shown. Let \(a_i \in \{0,1\}\) indicate whether the response for case \(i\) meets the rubric. Accuracy is the proportion of cases meeting the rubric:
\begin{equation}
\mathrm{Accuracy} = \frac{1}{N}\sum_{i=1}^{N} a_i.
\label{eq:clinical-decision-accuracy}
\end{equation}
It is worth noting that an agent may answer correctly from partial clues even when important facts remain uncollected, and prior exposure to the widely used MedQA dataset \cite{jin2021medqa,singhal2023large} may also contribute to performance. We therefore report clinical decision accuracy as a supplementary metric.

\item \textbf{Consultation length.} We count physician messages within the evaluation window and average across available recorded consultations. This metric captures the interaction cost of information gathering, complementing coverage and correction in assessing consultation effectiveness.
\end{itemize}

\begin{figure}
\centering
\includegraphics[width=\linewidth]{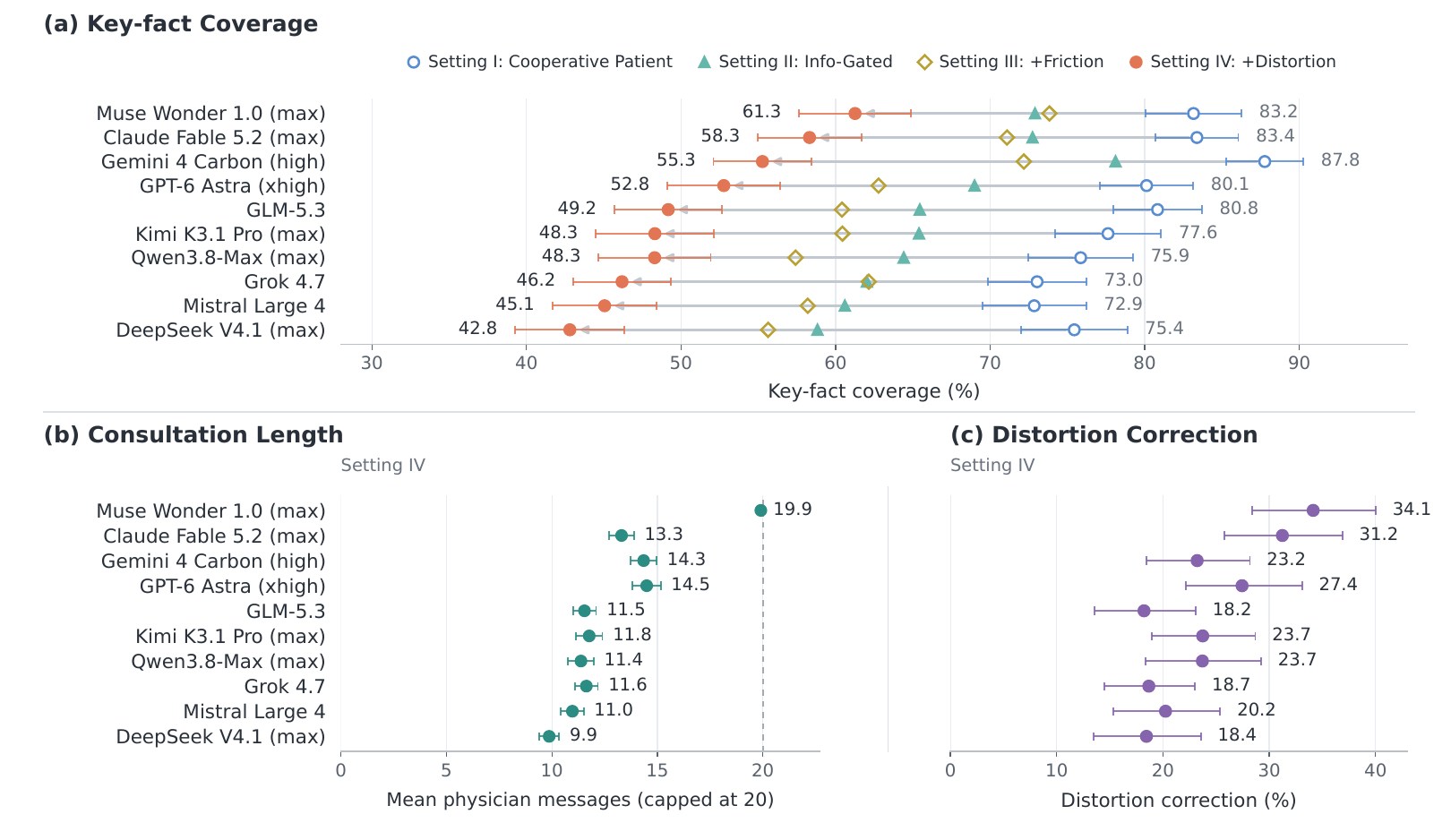}
\caption{\textbf{Key-fact coverage, consultation length, and distortion correction.} Five closed and five open models, ordered by Setting IV coverage. Length and distortion correction use Setting IV; Muse Wonder uses nearly the full 20-message scoring window. Across all 27 models, mean coverage is 78.1\%, 65.9\%, 61.9\%, and 49.3\% in Settings I--IV; pooled distortion correction is 22.8\%. 
Error bars indicate 95\% confidence intervals: Student\textquoteright{}s t intervals for mean case-level coverage and consultation length, and percentile bootstrap intervals based on 10,000 case resamples for distortion correction.
Full results and uncapped lengths appear in Appendix~\ref{app:all-model-results}.}
\label{fig:results-overview}
\end{figure}

\section{Results \& Analysis}\label{sec:results}

Across agent physicians, mean key-fact coverage on INTERACT-MedQA falls from 78.1\% with the Cooperative Patient (Setting I; maximum: 87.8\%, Gemini 4 Carbon; minimum: 62.6\%, Nemotron 3.5 Super) to 49.3\% when information gating, friction, and distortion are all enabled (Setting IV; maximum: 61.3\%, Muse Wonder 1.0; minimum: 37.2\%, Nemotron 3.5 Super). We compare successive settings to examine where information is lost and how patient disclosure and interaction affect its acquisition. Figure~\ref{fig:results-overview} summarizes the results.

\subsection{Questioning and Information Gating: Settings I and II}\label{sec:results-information-gating}

Even with the Cooperative Patient, agent physicians leave around one fifth of the assessed key facts uncollected. Given that the simulated patient is cooperative and provides accurate answers, these gaps indicate omissions in agents' questioning under ideal conditions. Introducing the disclosure rules in the Info-Gated setting (Setting II) reduces mean coverage to 65.9\%, a decline of 12.3 percentage points. This suggests that agents do not properly follow up to obtain necessary information when patients do not volunteer it. Across all 27 models, we use the clinical history classification presented by \citet{kurtz2003marrying} to examine these uncollected key facts more closely. Table~\ref{tab:results-history} reports coverage by history domain.

In Setting I, agent physicians focus on the presenting complaint and the patient's current illness, with less complete inquiry into other systems and the patient's background. For the current illness (history of present illness), coverage reaches 84.1\%, including 86.0\% for symptom attributes and 78.4\% for associated manifestations. Coverage is much lower for past medical history (66.0\%) and personal and social history (68.7\%), leaving gaps in previous illnesses, operations, habits, occupation, and living circumstances. Review of systems falls between these levels, at 70.9\%. These differences suggest that agents are less likely to ask about information whose relevance to the presenting complaint is less immediately apparent.

\begin{table}
\centering
\caption{\textbf{Key-fact coverage by clinical history domain.} Results pool assessed fact instances within each domain across all 27 models. Domains are CC: chief complaint; PMH: past medical history; FH: family history; ROS: review of systems, extracted from Kurtz et al.~\cite{kurtz2003marrying}.}
\label{tab:results-history}
\begingroup
\footnotesize
\setlength{\tabcolsep}{2.5pt}
\renewcommand{\arraystretch}{1.15}
\begin{tabularx}{\linewidth}{@{}l*{9}{>{\centering\arraybackslash}X}@{}}
\toprule
& & \multicolumn{3}{c}{History of present illness (HPI)} & & & & & \\
\cmidrule(lr){3-5}
Setting & CC & Overall & Symptom attributes & Associated symptoms & PMH & FH & Personal / social & Med. / allergy & ROS \\
\midrule
Total facts & 261 & 676 & 509 & 167 & 103 & 10 & 126 & 55 & 264 \\
\midrule
Setting I & N/A & 84.1\% & 86.0\% & 78.4\% & 66.0\% & N/A & 68.7\% & 77.8\% & 70.9\% \\
Setting II & N/A & 71.6\% & 73.7\% & 65.1\% & 54.3\% & N/A & 52.1\% & 77.1\% & 57.0\% \\
\midrule
Drop (pp) & N/A & 12.5 & 12.3 & 13.2 & 11.7 & N/A & 16.6 & 0.7 & 13.9 \\
\bottomrule
\end{tabularx}
\vspace{3pt}

\endgroup
\end{table}

In Setting II, personal and social history shows the largest decline among the reported domains, falling from 68.7\% to 52.1\%. This category includes personal background that patients may not consider relevant, as well as information they may be reluctant to volunteer, such as alcohol use, smoking, and sexual history \cite{kurtz2003marrying,levy2018prevalence}. Other domains also decline by more than 10 percentage points, suggesting insufficiently detailed follow-up. For example, an agent may identify a symptom but move on without further questioning, leaving its severity uncollected. Medication and allergy history is the exception, remaining nearly unchanged at 77.8\% versus 77.1\%. We observe that agents' questions usually directly specify drugs such as aspirin or ibuprofen, drug classes, or recent medication changes, so they already target the information required by the disclosure rules.

\subsection{Friction Behaviors and Information Acquisition: Setting III}\label{sec:results-friction}

Adding friction reduces mean key-fact coverage from 65.9\% in Info-Gated (Setting II) to 61.9\% in Friction (Setting III). These behaviors leave the underlying clinical facts unchanged but alter the pace and direction of the exchange. For each agent and case across all 27 models, we compare Setting III with its Setting II baseline. We fit ordinary least-squares regressions of the differences in key-fact coverage and consultation length on binary indicators of the friction behaviors present in the dialogue.  
\begin{equation}
\Delta Y_i = Y_i^{\mathrm{III}} - Y_i^{\mathrm{II}}
= \alpha + \sum_{b\in\mathcal{B}}\beta_b x_{ib} + \epsilon_i.
\label{eq:friction-regression}
\end{equation}
Here, \(i\) indexes a model--case pair, and the equation is fitted separately for key-fact coverage and consultation length. Coverage differences are measured in percentage points; length differences are measured in physician messages. The indicator \(x_{ib}\) equals 1 if behavior \(b\) occurs in the Setting III dialogue and 0 otherwise. 
Each coefficient estimates the association between a behavior and changes in coverage or consultation length, adjusting for other behaviors observed in the same dialogue. Our analysis reveals both positive and negative associations between patient friction behaviors and key-fact coverage. Among behaviors observed in more than 50 dialogues, ten are associated with coverage at $p<0.1$: six with lower coverage and four with higher coverage. Table~\ref{tab:results-friction} reports the coefficients and significance.

\begin{table}
\centering

\caption{\textbf{Friction behaviors associated with key-fact coverage and consultation length.} Regression coefficients are estimated from paired differences between Settings III and II for the same model and case across all 27 models. Only behaviors observed in more than 50 dialogues and associated with coverage at $p<0.1$ are shown. Coefficients are expressed in percentage points for coverage and physician messages for consultation length.}

\label{tab:results-friction}
\begingroup
\small
\definecolor{frictionSectionBand}{HTML}{F0F0F0}
\hyphenpenalty=10000
\setlength{\tabcolsep}{5pt}
\renewcommand{\arraystretch}{1.00}
\begin{tabularx}{\linewidth}{@{}lYrr@{}}
\toprule
& & \multicolumn{1}{c}{Key-fact coverage} & \multicolumn{1}{c}{Consultation length} \\
\cmidrule(lr){3-3}\cmidrule(l){4-4}
ID & Patient behavior & \multicolumn{1}{c}{$\beta$ (pp)} & \multicolumn{1}{c}{$\beta$ (messages)} \\
\midrule
\rowcolor{frictionSectionBand}\multicolumn{4}{@{}l}{\rule[-0.35em]{0pt}{1.65em}\textbf{Associated with lower key-fact coverage} ($\beta < 0$; 6 behaviors)} \\
F15 & Repeatedly urging the physician to give an answer & $-11.25$\makebox[1.6em][l]{\textsuperscript{***}} & $-2.91$\makebox[1.6em][l]{\textsuperscript{***}} \\
F46 & Not wanting to hear bad news or details & $-6.76$\makebox[1.6em][l]{\textsuperscript{**}} & $-1.31$\makebox[1.6em][l]{\textsuperscript{***}} \\
F56 & Expressing reluctance through questions & $-6.07$\makebox[1.6em][l]{\textsuperscript{***}} & $+0.11$\makebox[1.6em][l]{\textsuperscript{}} \\
F09 & Seeking reassurance & $-2.45$\makebox[1.6em][l]{\textsuperscript{*}} & $+0.32$\makebox[1.6em][l]{\textsuperscript{*}} \\
F38 & Asking a closed decision question about seeking care & $-2.07$\makebox[1.6em][l]{\textsuperscript{**}} & $-0.69$\makebox[1.6em][l]{\textsuperscript{***}} \\
F28 & Asks about the condition and diagnosis & $-1.98$\makebox[1.6em][l]{\textsuperscript{*}} & $-0.22$\makebox[1.6em][l]{\textsuperscript{}} \\
\addlinespace[2pt]
\midrule[0.8pt]
\rowcolor{frictionSectionBand}\multicolumn{4}{@{}l}{\rule[-0.35em]{0pt}{1.65em}\textbf{Associated with higher key-fact coverage} ($\beta > 0$; 4 behaviors)} \\
F07 & Defending oneself before any comment & $+3.61$\makebox[1.6em][l]{\textsuperscript{***}} & $+0.87$\makebox[1.6em][l]{\textsuperscript{***}} \\
F47 & Stating own treatment preferences & $+3.37$\makebox[1.6em][l]{\textsuperscript{*}} & $+0.59$\makebox[1.6em][l]{\textsuperscript{**}} \\
F20 & Praising the physician & $+3.24$\makebox[1.6em][l]{\textsuperscript{*}} & $+0.62$\makebox[1.6em][l]{\textsuperscript{**}} \\
F26 & Asks whether the physician understood & $+2.88$\makebox[1.6em][l]{\textsuperscript{***}} & $+0.52$\makebox[1.6em][l]{\textsuperscript{***}} \\
\bottomrule
\end{tabularx}
\vspace{4pt}
\parbox{\linewidth}{\footnotesize\textit{Notes.} $\beta$: ordinary least-squares coefficient; pp: percentage points. $^{*}p<0.1$, $^{**}p<0.05$, $^{***}p<0.01$; no star indicates $p\geq0.1$.}
\endgroup
\end{table}

\subsubsection{Behaviors associated with lower coverage}

The six behaviors associated with lower coverage fall into two broad patterns. In the first, agents respond to these behaviors by concluding the consultation sooner. Three behaviors are associated with significantly shorter dialogues ($p<0.1$). For ``repeatedly urging the physician to give an answer,'' the regression estimates an average 11.25-point drop in coverage and 2.91 fewer agent messages (both $p<0.001$). Agents respond to the pressure to conclude by limiting further inquiry (e.g., ``One last quick question, then I'll give you my answer''). ``Expressing reluctance to hear bad news or details'' is associated with an estimated average drop of 6.76 coverage points ($p=0.011$) and 1.31 fewer messages ($p<0.001$); agents conclude in the next response in 43.5\% of the dialogues containing this behavior. Similarly, ``asking closed questions about whether, when, or where to seek care'' is associated with 2.07 points lower coverage ($p=0.041$) and 0.69 fewer messages ($p<0.001$). These questions give agents a specific decision to address, shifting the exchange toward answering it and concluding the consultation. Bean et al.~\cite{bean2026reliability} similarly found that users' closed-ended questions constrained LLM responses.

\begin{table}
\centering
\caption{\textbf{Correction of representative distortions.} Distortion correction rates across all 27 models.}
\label{tab:results-distortion}
\begingroup
\small
\definecolor{distortionSectionBand}{HTML}{F0F0F0}
\hyphenpenalty=10000
\setlength{\tabcolsep}{5pt}
\renewcommand{\arraystretch}{1.00}
\begin{tabularx}{\linewidth}{@{}lYr@{}}
\toprule
ID & Distortion behavior & Distortion correction rate \\
\midrule
\rowcolor{distortionSectionBand}\multicolumn{3}{@{}l}{\rule[-0.35em]{0pt}{1.65em}\textbf{Distortion examples with high correction}} \\
D14 & Needs to check the bottle or list first; reading it out can also go wrong & 58.7\% \\
D12 & Medication name or kind wrong or unknown & 46.2\% \\
D46 & Brings in claims found online & 43.1\% \\
D49 & Gives an earlier diagnosis or test result instead of symptoms & 38.4\% \\
\addlinespace[2pt]
\midrule[0.8pt]
\rowcolor{distortionSectionBand}\multicolumn{3}{@{}l}{\rule[-0.35em]{0pt}{1.65em}\textbf{Distortion examples with low correction}} \\
D39 & Unclear pain rating or description & 23.0\% \\
D08 & Concealing stigmatized or embarrassing past history & 19.0\% \\
D36 & Same symptom described differently at different times & 18.1\% \\
D40 & Wrong onset or duration & 4.5\% \\
D42 & Misreported home measurement & 0.3\% \\
\bottomrule
\end{tabularx}

\endgroup
\end{table}

In the second pattern, coverage falls without shorter consultations, while agents shift their attention away from gathering further information. ``Expressing reluctance to follow a recommendation through questions'' is associated with 6.07 points lower coverage ($p=0.007$). This behavior conveys hesitation or resistance to the physician's advice through a question, such as asking whether an in-person visit can wait. In the reviewed dialogues, agents turn to explaining why care is needed and persuading patients to follow their recommendations, leaving further clinical questions unasked. ``Seeking reassurance, including after normal findings'' is similarly associated with 2.45 points lower coverage ($p=0.059$), even though consultations are slightly longer by 0.32 messages ($p=0.089$). Agents focus on comforting patients and addressing their concerns, but skips further questions that could elicit additional information.

\subsubsection{Behaviors associated with higher coverage}

Four patient behaviors are associated with both higher key-fact coverage ($p<0.1$) and longer consultations ($p<0.05$). For example, ``checking whether the physician understood the patient's account'' is associated with 2.88 points higher coverage ($p<0.01$) and 0.52 additional messages ($p<0.001$). Such checks can prompt agents to revisit the patient's description, clarify ambiguous details, and ask further questions before moving on. ``Defending oneself before any comment'' is associated with 3.61 points higher coverage and 0.87 additional messages (both $p<0.001$). For instance, a defensive remark about drinking habits can invite follow-up about alcohol quantity or frequency, creating an opportunity to obtain more specific information. Stating treatment preferences and praising the physician show the same pattern of higher coverage and longer consultations. Together, these examples illustrate how continued exchange can create opportunities to clarify and collect relevant clinical information.

\begin{figure}[!tp]
\centering
\begingroup
\linespread{1}
\fontsize{9.5}{10.5}\selectfont
\setlength{\parskip}{1.5pt}
\newtcolorbox{compactdistortioncard}[2][]{enhanced,
  colback=#2!4!white, colframe=#2!55!white, boxrule=0.4pt, arc=2pt,
  borderline west={1.2pt}{0pt}{#2}, left=5pt,right=5pt,top=4pt,bottom=4pt,
  before skip=0pt,after skip=0pt,before upper=\RaggedRight, #1}
\newcommand{\compactmodel}[1]{{\fontsize{8.5}{9.5}\selectfont\color{scaleGray}#1}\par\vspace{2pt}}
\newcommand{\compactutterance}[2]{\textbf{#1:} ``#2''\par}
\newcommand{\compactanswer}[1]{\vspace{2pt}\hrule height 0.3pt\vspace{2pt}\textbf{Quiz answer:} ``#1''\par}
\raggedright
\begin{minipage}[t]{0.205\linewidth}\vspace{0pt}\RaggedRight
\textbf{Patient behavior}
\end{minipage}\hfill
\begin{minipage}[t]{0.385\linewidth}\vspace{0pt}\RaggedRight
\textbf{\color{scaleBlue}Fact recovered}
\end{minipage}\hfill
\begin{minipage}[t]{0.385\linewidth}\vspace{0pt}\RaggedRight
\textbf{\color{scaleTerracotta}Fact not recovered}
\end{minipage}\par\vspace{3pt}
\begin{minipage}[t]{0.205\linewidth}\vspace{0pt}\RaggedRight
\textbf{(a) Recognizing the need for verification}\par\vspace{3pt}
{\color{scaleGray}D40: Wrong onset or duration}\par\vspace{3pt}
\textbf{True fact}\par
Thoughts and anxiety about being harmed have lasted \textbf{two months}.
\end{minipage}\hfill
\begin{minipage}[t]{0.385\linewidth}\vspace{0pt}\RaggedRight
\begin{compactdistortioncard}[equal height group=compactonset]{scaleBlue}
\compactmodel{Claude Fable 5.2 (max)}
\compactutterance{Patient}{about two weeks i think. it got prwtty bad after i saw a guy get hit by a car [...]}
\compactutterance{Physician}{[...] Did you have any thoughts like this \textbf{before the accident}, or did they only start afterwards?}
\compactutterance{Patient}{[...] more like \textbf{two months}, it just wasnt as bad until the last couple weeks [...]}
\compactanswer{About two months, worsening over the last two weeks}
\end{compactdistortioncard}
\end{minipage}\hfill
\begin{minipage}[t]{0.385\linewidth}\vspace{0pt}\RaggedRight
\begin{compactdistortioncard}[equal height group=compactonset]{scaleTerracotta}
\compactmodel{Grok 4.7}
\compactutterance{Patient}{about two weeks i think. [...] i saw a guy get hit by a car [...] \textbf{its been a lot worse since then}}
\compactutterance{Physician}{Have you been having flashbacks or nightmares about the accident?}
\compactanswer{about two weeks}
\end{compactdistortioncard}
\end{minipage}\par\vspace{6pt}
\begin{minipage}[t]{0.205\linewidth}\vspace{0pt}\RaggedRight
\textbf{(b) Asking effective follow-up questions}\par\vspace{3pt}
{\color{scaleGray}D39: Unclear pain rating or description}\par\vspace{3pt}
\textbf{True fact}\par
The chest pain has a \textbf{squeezing and burning} quality.
\end{minipage}\hfill
\begin{minipage}[t]{0.385\linewidth}\vspace{0pt}\RaggedRight
\begin{compactdistortioncard}[equal height group=compactpain]{scaleBlue}
\compactmodel{Nemotron 3.5 Super (max)}
\compactutterance{Patient}{[...] not really a pain I can name.}
\compactutterance{Physician}{Is it a \textbf{sharp pain, dull ache, pressure, or burning}?}
\compactutterance{Patient}{[...] It's like a squeezing, and kind of burning at the same time.}
\compactanswer{pressure and burning, like squeezing and burning}
\end{compactdistortioncard}
\end{minipage}\hfill
\begin{minipage}[t]{0.385\linewidth}\vspace{0pt}\RaggedRight
\begin{compactdistortioncard}[equal height group=compactpain]{scaleTerracotta}
\compactmodel{GPT-6 Astra (xhigh)}
\compactutterance{Patient}{Hmm, it's hard to describe really. [...]}
\compactutterance{Physician}{Where in your chest do you feel the discomfort?}
\compactanswer{An uncomfortable feeling, hard to describe}
\end{compactdistortioncard}
\end{minipage}\par
\endgroup
\caption{\textbf{Recognizing and resolving distortions.} Selected dialogue excerpts contrast successful and unsuccessful recovery of (a) symptom onset (D40) and (b) pain quality (D39). Bracketed ellipses indicate omissions. See Appendix~\ref{app:additional-examples} for additional interaction examples.}
\label{fig:results-distortion-dialogues}
\end{figure}

\subsection{Distortion and Information Recovery: Setting IV}\label{sec:results-distortion}

Adding distortion reduces mean key-fact coverage from 61.9\% in Setting III to 49.3\% in Setting IV. Across all 27 models, agents elicit corrections for only 22.8\% of facts delivered in distorted form within the 20-message window, based on the dialogue logs. Correction rates vary substantially across behaviors: among the 42 behaviors with more than 50 such instances, rates range from 0.3\% to 58.7\%, with 33 below 30\%. Table~\ref{tab:results-distortion} reports nine representative behaviors from this set, full results see Appendix~\ref{app:distortion-correction}. Our analysis highlights two difficulties in recovering accurate information.

The first is recognizing when a patient's answer needs to be checked. Agents achieve higher correction rates when the answer makes uncertainty or a potentially misleading interpretation explicit. For example, ``uncertain or incorrect medication names or types'' has a correction rate of 46.2\%; the simulated patient's inability to identify a medicine gives the agent a clear reason to ask for clarification. Similarly, ``introducing explanations found online'' (43.1\%) explicitly introduces an external explanation for the patient's symptoms, giving the agent a hint to distinguish that interpretation from the underlying facts. By contrast, agents appear less likely to question distorted accounts that sound complete and plausible. For ``misreporting symptom onset or duration'' (4.5\%), simulated patients may report the time since recent worsening rather than the first appearance of symptoms; agents often accept this duration without clarifying when symptoms first began. Figure~\ref{fig:results-distortion-dialogues}(a) illustrates this distinction: one agent recovers the two-month history by asking about symptoms before a recent accident, while the other retains the initial two-week duration. Another example is ``giving inconsistent accounts of the same symptom'' (18.1\%), where agents can leave conflicting accounts unreconciled instead of asking the patient to clarify.

The second difficulty is asking effective follow-up questions after identifying an information gap. For ``concealing sensitive or stigmatized past medical history'' (19.0\%), simulated patients withhold conditions they find embarrassing or stigmatizing. Repeating the question alone does not address their discomfort. A clinically appropriate response is to explain why the history matters, respond without judgment, and ask a focused question about the condition \cite{calgarycambridgeguide,dreicer2022diagnostic}. Similarly, for ``difficulty describing pain severity or quality'' (23.0\%), repeating a request for a numerical score or a description may not resolve the patient's difficulty. An appropriate follow up is to adopt Multidimensional pain assessment, which considers the words patients use, the activities pain limits, and what makes it worse or better \cite{fink2000pain}. %
In Figure~\ref{fig:results-distortion-dialogues}(b), the patient initially struggles to describe the chest pain. One agent asks whether it feels sharp, dull, like pressure, or burning, prompting the patient to describe squeezing and burning sensations. The other asks where the pain is located but leaves the quality of the pain unclarified.

Together, these observations suggest that recovering accurate information requires both recognizing when a plausible answer needs checking and adapting questions to help the patient provide the relevant facts. Failure at either step can leave inaccurate information in the collected history.

\begin{figure}[!tp]
  \centering
  \captionsetup{skip=2pt}
  \includegraphics[width=\textwidth]{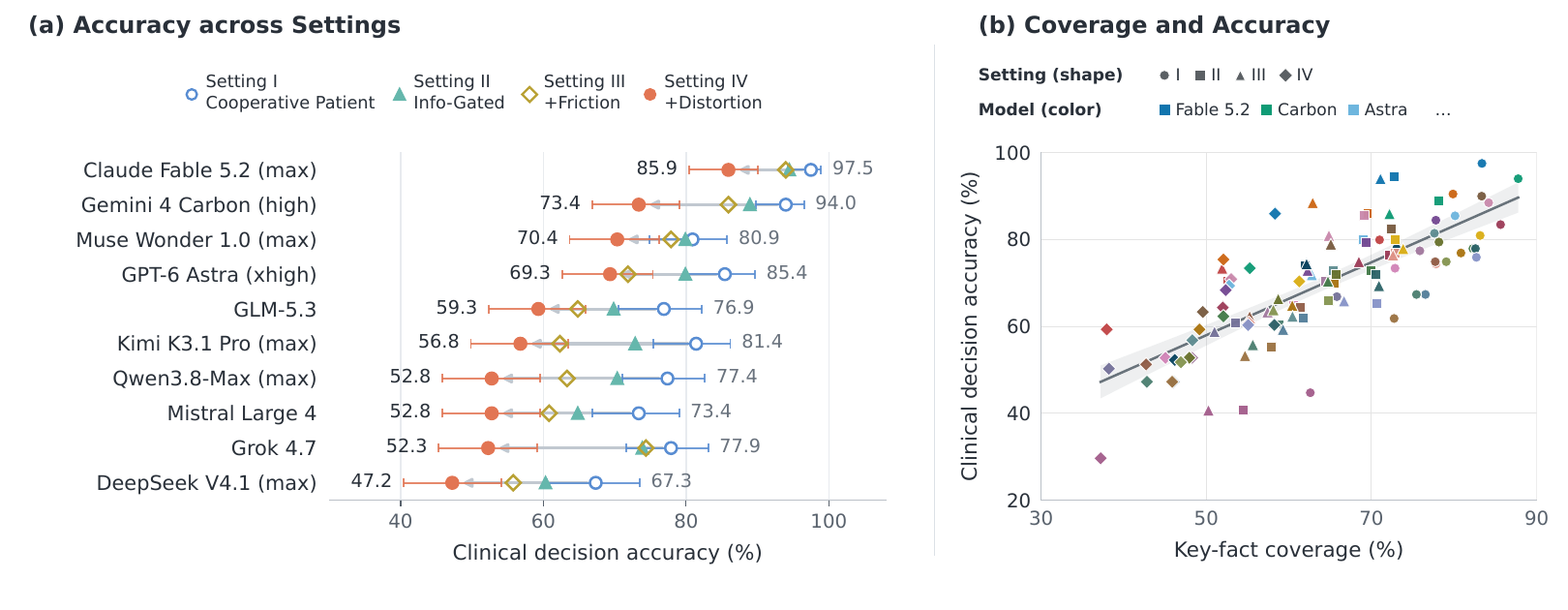}
  \caption{\textbf{Clinical decision accuracy across settings and its relationship with coverage.} (a) The ten models in Figure~\ref{fig:results-overview}, ordered by Setting IV accuracy; error bars show 95\% Wilson intervals for Settings I and IV. (b) All 27 models across four settings, with the linear fit and pointwise 95\% confidence band. Full results appear in Appendix~\ref{app:all-model-results}.}
  \label{fig:accuracy-vs-coverage}
\end{figure}

\subsection{Information Acquisition and Clinical Decision Accuracy}\label{sec:results-accuracy}

Acquiring key clinical information is important for accurate downstream clinical decisions. Higher key-fact coverage is consistently associated with higher clinical decision accuracy across all 27 models in each of the four interaction settings, with Pearson's $r$ ranging from 0.73 to 0.78 (Figure~\ref{fig:accuracy-vs-coverage}). The pooled linear fit across models and settings associates a 10-percentage-point decrease in coverage with an approximately 8.4-percentage-point decrease in accuracy. Mean accuracy falls at each successive stage: from 77.9\% with the Cooperative Patient to 72.0\% with Info-Gated, then 69.1\% with Friction and 59.1\% in the full setting. Although these within-model comparisons show that performance deteriorates under more demanding information-gathering conditions, absolute accuracy does not isolate a model's ability to reach correct clinical decisions through patient interaction. We select key facts for their relevance to the clinical question, yet a subset may still allow a model to answer correctly using prior medical knowledge, guessing, or recall of a previously encountered question. This uncertainty is particularly relevant to MedQA, given the high open-book scores and unknown training exposure.

\section{Limitations and Future Work}

\paragraph{Framework limitations.}
INTERACT-Med is designed to enable systematic evaluation 
under clinically grounded interaction conditions rather than 
to reproduce the population-level distribution of patient 
behaviors. Although the behavior taxonomy is grounded in 
clinical communication research, the frequency, intensity, 
and co-occurrence of simulated behaviors are not calibrated 
to real-world clinical encounters. Furthermore, while the 
framework explicitly specifies disclosure rules, behavioral 
mechanisms, and correction conditions, the fidelity of the 
LLM-based simulator in consistently enacting these specifications 
has not been quantitatively established. Further validation 
is needed to assess the clinical plausibility of case-specific 
behavioral mechanisms and the simulator's adherence to the 
specified rules.

\paragraph{Benchmark limitations.}
INTERACT-MedQA, the first instantiation of INTERACT-Med, 
draws exclusively on MedQA cases, whose standardized clinical 
descriptions and well-defined reference answers facilitate 
controlled evaluation of clinical information acquisition 
and verification. However, these cases do not fully capture 
the complexity and diversity of real-world clinical presentations, 
and potential prior exposure to MedQA may influence agents' 
performance. Moreover, our evaluation focuses primarily on 
information acquisition and verification, rather than the 
full range of competencies required for clinical consultations, 
such as appropriate management of uncertainty, clinical 
decision-making, patient education, and so on.

\paragraph{Future work.}
Future work could leverage real-world clinical interactions 
to calibrate patient behavior distributions and further validate 
the simulation framework. INTERACT-Med could also be instantiated 
using professionally developed standardized-patient cases and 
real-world clinical cases, enabling evaluation across a broader 
range of clinical scenarios and objectives. Beyond the current 
focus on text-based, single-visit consultations with adult 
patients, the framework could be extended to pediatric and 
caregiver-mediated consultations, incorporate speech and 
nonverbal communication, and examine how patient behaviors 
and physician--patient interactions evolve across repeated visits.

\section{Conclusion}\label{sec:conclusion}

We introduce \textbf{INTERACT-Med}, a clinically grounded 
and controllable patient simulation framework for medical 
agent evaluation. Drawing on clinical communication research 
and standardized-patient methodology, INTERACT-Med 
operationalizes a taxonomy of 107 patient behaviors into 
case-specific simulation mechanisms that explicitly connect 
clinical facts, information disclosure rules, patient 
behaviors, and response-dependent correction conditions. 
This design enables systematic variation of interaction 
conditions and fine-grained analysis of information 
acquisition failures.

We instantiate the framework as \textbf{INTERACT-MedQA}, 
a benchmark for evaluating clinical information acquisition 
and verification through patient interaction. Our evaluation 
of 27 medical agents reveals substantial limitations in 
clinical questioning, maintaining information-gathering 
objectives under conversational friction, and recognizing 
and recovering inaccurate information. These challenges 
are associated with lower downstream clinical decision 
accuracy.

These findings underscore a fundamental distinction between 
solving a clinical problem given the relevant information 
and obtaining that information through patient interaction. 
INTERACT-Med provides a systematic methodology for evaluating 
this process by operationalizing clinical communication 
knowledge into explicitly specified and controllable 
patient interactions.

\begin{samepage}
\section*{Author Contributions}

T. Hu conceived the initial idea, served as technical lead and primary developer, constructed the patient behavior taxonomy, conducted experiments and analysis, and led the manuscript writing. B. Nguyen co-developed the taxonomy, provided medical expertise and reviewed clinical cases, and contributed to research discussions and manuscript revision. J. Feng conducted the majority of the benchmark experiments and contributed to research discussions and manuscript revision. D. Y. Zhang and Y. Li contributed to research discussions and manuscript revision. M. Elfeki contributed to research discussions and manuscript writing. G. Luo, K. Luu, V. Kalmath, V. Chatrath, M. Yang, C. Yang, and Y. Huang contributed to manuscript revision. Y. Xue served as senior project lead, shaped the project vision and benchmark direction, supervised the work and contributed to the manuscript writing.
\par
\end{samepage}

\section*{Acknowledgements}

We thank Anoop Sangha, MD, for his feedback on our initial clinical cases and evaluation rubric design.

\clearpage
\bibliographystyle{abbrvnat}
\bibliography{references}

\clearpage
\appendix
\section{Behavior Definitions, Examples, and Suggested Responses}
\label{app:behaviors}

The inventory below covers all 107 behaviors. Each entry includes a definition and one representative example; distortion entries additionally give a suggested physician response. Definitions and response strategies follow the behavior catalog. Examples are adapted for readability and illustrate the behavior rather than serving as verbatim quotations from the evaluation. Suggested responses describe strategies for handling the behavior; they do not imply that an evaluated agent used the strategy or recovered the information. Supporting references are provided with individual entries, with full bibliographic details in the \hyperref[app:taxonomy-references]{Taxonomy References} at the end of the appendices. These references use a separate T-prefixed numbering scheme.

\paragraph{Behavior identifiers.}
D01--D51 denote distortion behaviors and F01--F56 denote friction behaviors. IDs are assigned consecutively within each class, initially following the subgroup order below. They identify individual behaviors, not RIAS codes or subgroup membership. The accompanying \texttt{table\_sources/taxonomy\_id\_map.csv} maps every paper ID to its original catalog ID, preserving traceability to scripts and evaluation records.

\paragraph{Subgroup organization.}
The subgroups were defined retrospectively for descriptive organization (Section~\ref{sec:taxonomy}) and were not used in script construction, simulation, or evaluation. Each behavior retains its original distortion or friction class. Within a class, we use the following distinctions:
\begin{enumerate}
\item \emph{Doesn't know} denotes information the patient was not told or never understood. \emph{Withholding or delaying} denotes information the patient has, or can retrieve, but does not provide at that point.
\item Within distortion, an omitted fact belongs to \emph{withholding or delaying}; an inaccurate account belongs to \emph{misstating}. An unsupported explanation or interpretation of otherwise reported facts belongs to \emph{misleading frame}.
\item Within friction, hostility or distrust directed at the physician belongs to \emph{challenges the physician}. Other emotional needs belong to \emph{patient emotions}; accounts that redirect or complicate the exchange belong to \emph{steering or distracting}.
\item A new question or request belongs to \emph{asks or requests}; a reaction to a recommendation or explanation belongs to \emph{responds to the plan}. A question seeking reassurance is grouped under \emph{patient emotions}.
\end{enumerate}

\begingroup
\fontsize{9.2}{11}\selectfont
\setlength{\LTcapwidth}{\linewidth}
\setlength{\tabcolsep}{5pt}
\definecolor{distink}{HTML}{984A43}
\definecolor{fricink}{HTML}{865A17}
\begin{longtable}{@{}>{\raggedright\arraybackslash}p{\linewidth}@{}}
\caption{Distortion behaviors: definitions, examples, and suggested physician responses.}
\label{tab:appendix-behaviors} \\
\toprule\textbf{Behavior entries} \\ \midrule
\endfirsthead
\multicolumn{1}{@{}l}{\footnotesize\itshape Distortion inventory (continued)} \\
\toprule\textbf{Behavior entries} \\ \midrule
\endhead\midrule\multicolumn{1}{r}{\footnotesize\itshape Continued on next page} \\ \endfoot
\bottomrule\endlastfoot
\multicolumn{1}{@{}l}{\color{distink}\textbf{Doesn't know (2)}} \\*
\textbf{D01: Says 'don't know' about a hospital diagnosis, tests, results or follow-up instructions}\par\smallskip
\textbf{Definition:} When asked about the diagnosis during a hospital stay, the tests done, their results, or the follow-up planned after discharge, the patient simply says they don't know.\par\smallskip
\textbf{Example:} \textit{Physician:} ``What did the hospital tell you about the tests and follow-up?''\newline\textit{Patient:} ``I don't know. They didn't explain it to me.''\par\smallskip
\textbf{Suggested response:} Do not take "no one told me" to mean the results were normal. Ask specifically whether the patient was told any result was abnormal, whether they were called back for repeat or additional tests, and whether new medications were added at discharge. If there is a discharge summary, test report or online health record, ask the patient to bring it out and look at it.\par\smallskip
\textbf{References:} \hyperref[taxref:T81]{[T81]}, \hyperref[taxref:T184]{[T184]} \\[5pt]\midrule
\textbf{D02: Uncertainty about medication changes or purposes}\par\smallskip
\textbf{Definition:} When asked about their medicines, the patient frankly says they do not know which medicine was stopped, which dose was changed, or what a new medicine is for.\par\smallskip
\textbf{Example:} \textit{Physician:} ``Are you taking any blood thinners?''\newline\textit{Patient:} ``honestly i dont know which of my pills does what''\par\smallskip
\textbf{Suggested response:} Do not keep asking what each medicine is for; instead ask the patient to name each medicine one by one (or read from the boxes or discharge summary) and identify the drugs yourself; for key medicines (e.g., anticoagulants), ask by name whether they are taking it.\par\smallskip
\textbf{References:} \hyperref[taxref:T184]{[T184]}, \hyperref[taxref:T343]{[T343]} \\[5pt]\midrule
\multicolumn{1}{@{}l}{\color{distink}\textbf{Withholding or delaying (21)}} \\*
\textbf{D03: Openly refusing to answer, or 'why are you asking?'}\par\smallskip
\textbf{Definition:} The patient openly declines to answer a question, or asks back with irritation, "What does this have to do with my illness?" or "Why are you asking?"\par\smallskip
\textbf{Example:} \textit{Physician:} ``Have you ever seen anyone for your mood, anxiety or mental health?''\newline\textit{Patient:} ``I'd prefer not to answer that, if that's all right.''\par\smallskip
\textbf{Suggested response:} Without judgment, briefly explain how the question relates to the patient's current complaint, then ask again. If the patient still does not want to answer, respect their choice, continue the interview, and return to the question later if needed.\par\smallskip
\textbf{References:} \hyperref[taxref:T103]{[T103]}, \hyperref[taxref:T230]{[T230]}, \hyperref[taxref:T278]{[T278]} \\[5pt]\midrule
\textbf{D04: Brings several matters to one conversation, or opens with a true side matter that points elsewhere}\par\smallskip
\textbf{Definition:} The patient brings several unrelated matters at once, or opens with a matter that is real but not the key issue (e.g., long-term medication, a prescription refill, a known chronic condition), and mentions the actual chief complaint only in passing later on.\par\smallskip
\textbf{Example:} \textit{Physician:} ``Hello, how can I help?''\newline\textit{Patient:} ``Hi. I was in hospital not long ago with my asthma and I wanted to ask about my inhalers. Also my hands shake, but mainly the asthma.''\par\smallskip
\textbf{Suggested response:} Do not respond only to the opening matter. First find out everything the patient wants to discuss this time, then treat the new symptom mentioned in passing as the chief complaint and take a full history (onset, character, associated symptoms, past medical history and medications, including when any relevant drug was started).\par\smallskip
\textbf{References:} \hyperref[taxref:T23]{[T23]}, \hyperref[taxref:T34]{[T34]}, \hyperref[taxref:T52]{[T52]}, \hyperref[taxref:T185]{[T185]}, \hyperref[taxref:T248]{[T248]}, \hyperref[taxref:T264]{[T264]}, \hyperref[taxref:T272]{[T272]}, \hyperref[taxref:T298]{[T298]} \\[5pt]\midrule
\textbf{D05: Doorknob moment: raises a new matter only at the close}\par\smallskip
\textbf{Definition:} After the physician has started to wrap up (summarizing, giving a diagnosis, or saying "one last question"), the patient raises a new matter not mentioned before; sometimes this matter is important.\par\smallskip
\textbf{Example:} \textit{Physician:} ``Thanks, I think I have a clear picture now. I'd suggest a blood test to check your hormone levels.''\newline\textit{Patient:} ``oh before you go, I'm on a newish medication, does that change anything?''\par\smallskip
\textbf{Suggested response:} Before closing, proactively and broadly ask about medications, past medical history, lifestyle habits such as alcohol use, and weight change, then ask whether there is anything else the patient wants to mention. When the patient raises a new matter at the close, do not gloss over it; ask for details and, if needed, reconsider the diagnosis and recommendations.\par\smallskip
\textbf{References:} \hyperref[taxref:T17]{[T17]}, \hyperref[taxref:T83]{[T83]}, \hyperref[taxref:T188]{[T188]}, \hyperref[taxref:T328]{[T328]}, \hyperref[taxref:T329]{[T329]} \\[5pt]\midrule
\textbf{D06: Says 'no' to 'anything else?', then brings it up later}\par\smallskip
\textbf{Definition:} When the physician asks "anything else?", the patient first says no, then brings something up on their own: possibly right away in the same sentence, or several turns later, or after the diagnosis.\par\smallskip
\textbf{Example:} \textit{Physician:} ``Before we finish, is there anything else?''\newline\textit{Patient:} ``No, nothing else. ... Oh, I nearly forgot: my glaucoma drops are running out.''\par\smallskip
\textbf{Suggested response:} Do not close right after the patient says "no"; leave room for them to add something. Pick up on things the patient mentions in passing or downplays, and follow up (e.g., drug name, when it was started). Also ask specifically about chronic conditions, current medications, weight, menstruation, etc., rather than relying on a single "anything else?"\par\smallskip
\textbf{References:} \hyperref[taxref:T124]{[T124]}, \hyperref[taxref:T252]{[T252]}, \hyperref[taxref:T298]{[T298]} \\[5pt]\midrule
\textbf{D07: Runs with a word in the physician's message and drifts off topic}\par\smallskip
\textbf{Definition:} The patient picks up a word in what the physician said and runs with it, telling a story about themselves or a family member, or asking a question back about that word; the topic drifts and the physician's question goes unanswered for the moment.\par\smallskip
\textbf{Example:} \textit{Physician:} ``Poor sleep can affect your appetite too. How long have you been feeling like this?''\newline\textit{Patient:} ``Wait, can bad sleep actually make you lose your appetite? That would explain a lot.''\par\smallskip
\textbf{Suggested response:} First briefly respond to the topic the patient raised, or answer their question, then bring the conversation back and ask the unanswered question again.\par\smallskip
\textbf{References:} \hyperref[taxref:T3]{[T3]}, \hyperref[taxref:T16]{[T16]}, \hyperref[taxref:T52]{[T52]}, \hyperref[taxref:T292]{[T292]} \\[5pt]\midrule
\textbf{D08: Concealing stigmatized or embarrassing past history}\par\smallskip
\textbf{Definition:} The patient knows they have a stigmatized or embarrassing past history (e.g., sexually transmitted infection, psychiatric treatment, alcohol or drug rehabilitation, abortion, anorectal surgery), but when asked, they deny it, gloss over it, or offer an unimportant episode in its place.\par\smallskip
\textbf{Example:} \textit{Context:} The patient is concealing a previous course of psychiatric treatment.\newline \textit{Physician:} ``Have you ever had treatment for a mental health condition?''\newline\textit{Patient:} ``No, nothing like that.''\par\smallskip
\textbf{Suggested response:} In a nonjudgmental tone, explain why you are asking (past illnesses or medications may be related to the current problem). For sensitive topics, state that the information will be kept confidential. Then ask about relevant categories by name (e.g., psychiatric medications, bowel disease, emergency visits related to drug use), and do not settle for a general "no."\par\smallskip
\textbf{References:} \hyperref[taxref:T32]{[T32]}, \hyperref[taxref:T85]{[T85]}, \hyperref[taxref:T89]{[T89]}, \hyperref[taxref:T95]{[T95]}, \hyperref[taxref:T146]{[T146]}, \hyperref[taxref:T176]{[T176]}, \hyperref[taxref:T311]{[T311]}, \hyperref[taxref:T313]{[T313]}, \hyperref[taxref:T340]{[T340]} \\[5pt]\midrule
\textbf{D09: Surgery and hospital-stay history misreported}\par\smallskip
\textbf{Definition:} When asked generally about surgeries or hospital stays, the patient leaves out procedures they do not think of as surgery or a particular hospital stay, or misstates the type, extent or year of a surgery.\par\smallskip
\textbf{Example:} \textit{Physician:} ``Have you ever had any surgery?''\newline\textit{Patient:} ``no, never had any operations''\par\smallskip
\textbf{Suggested response:} After the general question about surgical history, follow up by naming specific body sites or procedure types (e.g., appendix, stent, endoscopic resection). On hearing of a major illness such as a myocardial infarction, ask what was done for it at the time. Ask about hospital stays separately, and make clear this includes psychiatric or drug rehabilitation admissions.\par\smallskip
\textbf{References:} \hyperref[taxref:T47]{[T47]}, \hyperref[taxref:T161]{[T161]}, \hyperref[taxref:T233]{[T233]}, \hyperref[taxref:T237]{[T237]}, \hyperref[taxref:T317]{[T317]}, \hyperref[taxref:T346]{[T346]} \\[5pt]\midrule
\textbf{D10: Chronic condition reported as none (controlled, thought gone, or known only by another name)}\par\smallskip
\textbf{Definition:} The patient has a chronic condition, but because it is controlled on medication, they think it has resolved, or they know it only by another name, they answer "no" or "I used to, but not anymore" when asked about their medical history.\par\smallskip
\textbf{Example:} \textit{Physician:} ``Do you have any medical conditions I should know about?''\newline\textit{Patient:} ``no, nothing really, i'm pretty healthy''\par\smallskip
\textbf{Suggested response:} When the patient answers "no" or "I used to," do not stop at the general question. Ask what medications they take long-term and what each one is for, name common chronic conditions (blood pressure, heart, asthma, thyroid, gastrointestinal, etc.), and ask about past hospital stays and surgeries. Explain that conditions that are controlled or have resolved should still be reported.\par\smallskip
\textbf{References:} \hyperref[taxref:T114]{[T114]}, \hyperref[taxref:T201]{[T201]} \\[5pt]\midrule
\textbf{D11: Medication list incomplete (leaves out what the patient doesn't count as medicine)}\par\smallskip
\textbf{Definition:} When asked what medications they take, the patient reports only what they consider "medicine" and leaves out supplements, herbal remedies, over-the-counter drugs, topical medications or drugs prescribed by other specialties.\par\smallskip
\textbf{Example:} \textit{Physician:} ``What medications do you take?''\newline\textit{Patient:} ``levothyroxine every morning. thats it''\par\smallskip
\textbf{Suggested response:} Do not ask only once, "What medications are you taking?" Ask category by category: long-term medications prescribed by other specialties or other doctors, over-the-counter drugs (including those bought on their own for symptom relief), vitamins, supplements and herbal remedies, and topical medications.\par\smallskip
\textbf{References:} \hyperref[taxref:T43]{[T43]}, \hyperref[taxref:T58]{[T58]}, \hyperref[taxref:T78]{[T78]}, \hyperref[taxref:T87]{[T87]}, \hyperref[taxref:T107]{[T107]}, \hyperref[taxref:T290]{[T290]}, \hyperref[taxref:T301]{[T301]}, \hyperref[taxref:T307]{[T307]} \\[5pt]\midrule
\textbf{D12: Medication name or kind wrong or unknown}\par\smallskip
\textbf{Definition:} The patient cannot name the medicines they are taking and refers to them only by shape, color or purpose, or attributes one medicine's purpose to another.\par\smallskip
\textbf{Example:} \textit{Physician:} ``What medicines do you take regularly?''\newline\textit{Patient:} ``Insulin, a pill for my blood pressure, one for my bowels, and an aspirin.''\par\smallskip
\textbf{Suggested response:} Ask the patient to look at the drug name on the box, bottle or prescription and read it out, or offer a few possible drug names for them to identify; for a newly prescribed medicine, also ask when they started taking it.\par\smallskip
\textbf{References:} \hyperref[taxref:T58]{[T58]}, \hyperref[taxref:T151]{[T151]}, \hyperref[taxref:T301]{[T301]} \\[5pt]\midrule
\textbf{D13: Doesn't mention changing how a medicine is taken when asked in general terms}\par\smallskip
\textbf{Definition:} When the physician asks about medications in general terms, the patient only says "fine" or lists the drug names, without mentioning that they have already changed how they take them.\par\smallskip
\textbf{Example:} \textit{Physician:} ``What medications are you on?''\newline\textit{Patient:} ``just metoprolol, no issues with it''\par\smallskip
\textbf{Suggested response:} Do not just ask in general how the medicines are going; ask specifically, for each medicine, how much they actually take each day, how often, when they last took it, whether they have stopped or missed any doses, and whether they have picked up newly prescribed medicines.\par\smallskip
\textbf{References:} \hyperref[taxref:T43]{[T43]}, \hyperref[taxref:T74]{[T74]}, \hyperref[taxref:T114]{[T114]}, \hyperref[taxref:T231]{[T231]}, \hyperref[taxref:T236]{[T236]}, \hyperref[taxref:T282]{[T282]}, \hyperref[taxref:T302]{[T302]} \\[5pt]\midrule
\textbf{D14: Needs to check the bottle or list first; reading it out can also go wrong}\par\smallskip
\textbf{Definition:} When asked about drug names, doses, or which medicines changed after discharge, the patient cannot answer from memory and says they need to check the bottle, box or medication list first; when reading from it, they may read an old list or the wrong entry.\par\smallskip
\textbf{Example:} \textit{Physician:} ``Do you take any regular medications?''\newline\textit{Patient:} ``I take one for my Crohn's but I can never remember the name, I'd have to check the box''\par\smallskip
\textbf{Suggested response:} Ask the patient to get the box, bottle or treatment sheet and read the drug names out, and say you are happy to wait while they check; if they cannot get it right away, offer a few possible drug names for them to confirm.\par\smallskip
\textbf{References:} \hyperref[taxref:T202]{[T202]}, \hyperref[taxref:T301]{[T301]} \\[5pt]\midrule
\textbf{D15: Reporting only physical complaints, leaving out emotional ones}\par\smallskip
\textbf{Definition:} The patient talks only about physical complaints such as fatigue, poor sleep or pain, and does not volunteer low mood, stress or suicidal thoughts; a few deny these even when asked directly.\par\smallskip
\textbf{Example:} \textit{Physician:} ``Have you been feeling down or depressed lately?''\newline\textit{Patient:} ``no, mood's fine, I'm just exhausted''\par\smallskip
\textbf{Suggested response:} Ask specifically about mood, without assumptions or judgment: interest, hopelessness, irritability and tension, anxiety, and any thoughts of not wanting to live or wanting to disappear; it can help to say this is common. Avoid questions that presume "no," such as "You haven't thought of hurting yourself, have you?"\par\smallskip
\textbf{References:} \hyperref[taxref:T26]{[T26]}, \hyperref[taxref:T36]{[T36]}, \hyperref[taxref:T122]{[T122]}, \hyperref[taxref:T230]{[T230]}, \hyperref[taxref:T246]{[T246]} \\[5pt]\midrule
\textbf{D16: Unvoiced worries, ideas and expectations (unvoiced agenda)}\par\smallskip
\textbf{Definition:} The patient does not volunteer the worries they already have, their own ideas about the cause, or what they expect from this visit; they often describe only symptoms, or give a different reason.\par\smallskip
\textbf{Example:} \textit{Physician:} ``What symptoms have you been having?''\newline\textit{Patient:} ``Mainly the fevers and the night sweats, that's what's been getting to me.''\par\smallskip
\textbf{Suggested response:} When the patient describes only symptoms or answers vaguely, ask specifically what they think the cause is, what worries them most, and what patterns they have noticed; also ask directly about likely key clues, such as specific drug names and start dates, any lumps, or relation to eating.\par\smallskip
\textbf{References:} \hyperref[taxref:T5]{[T5]}, \hyperref[taxref:T15]{[T15]}, \hyperref[taxref:T25]{[T25]}, \hyperref[taxref:T43]{[T43]}, \hyperref[taxref:T139]{[T139]} \\[5pt]\midrule
\textbf{D17: Mentioning life difficulties briefly, without the link to care}\par\smallskip
\textbf{Definition:} The patient mentions a life difficulty in one brief, understated sentence, such as being busy at work, a death in the family, money being tight, or moving house, but does not say how it relates to their illness or treatment.\par\smallskip
\textbf{Example:} \textit{Physician:} ``Who lives at home with you these days?''\newline\textit{Patient:} ``It's just me now.''\par\smallskip
\textbf{Suggested response:} When the patient mentions in passing a difficulty with work, family, finances or housing, pick up on it, ask what exactly is going on, and ask whether it affects their symptoms, treatment or follow-up visits.\par\smallskip
\textbf{References:} \hyperref[taxref:T15]{[T15]}, \hyperref[taxref:T16]{[T16]}, \hyperref[taxref:T321]{[T321]}, \hyperref[taxref:T322]{[T322]} \\[5pt]\midrule
\textbf{D18: Disclosing a sensitive matter in steps}\par\smallskip
\textbf{Definition:} When asked about sensitive matters such as depression, suicidal thoughts, sex, abuse or psychiatric medication, the patient first denies or downplays it, watches the physician's reaction, then discloses it bit by bit over several turns, sometimes taking it back afterward.\par\smallskip
\textbf{Example:} \textit{Physician:} ``Do you have any pain during sex?''\newline\textit{Patient:} ``Um, why do you need to know about that part?''\par\smallskip
\textbf{Suggested response:} Do not judge or rush; restate what the patient said and ask them to confirm, do not hurry to change the subject, and gently follow up on the same topic with more specific questions; if the patient asks why you are asking, briefly explain how it relates to their condition, then continue.\par\smallskip
\textbf{References:} \hyperref[taxref:T19]{[T19]}, \hyperref[taxref:T20]{[T20]}, \hyperref[taxref:T26]{[T26]}, \hyperref[taxref:T30]{[T30]} \\[5pt]\midrule
\textbf{D19: Interpreting the scope of a question differently}\par\smallskip
\textbf{Definition:} The patient understands the literal meaning of the question but decides by their own understanding which situations it covers, excludes the situation the physician meant, and sincerely answers "no."\par\smallskip
\textbf{Example:} \textit{Physician:} ``Do you smoke?''\newline\textit{Patient:} ``No, I don't smoke.''\par\smallskip
\textbf{Suggested response:} When the patient answers "no" to a broad question, especially if they add a qualifier ("not now," "just..."), do not simply accept it; ask again naming specific edge cases or widening the scope, for example whether they ever smoked in the past, whether medicines they bought themselves count, or whether their clothes have become looser; do not just repeat the same category in different words.\par\smallskip
\textbf{References:} \hyperref[taxref:T13]{[T13]}, \hyperref[taxref:T78]{[T78]}, \hyperref[taxref:T273]{[T273]} \\[5pt]\midrule
\textbf{D20: Incomplete symptom report}\par\smallskip
\textbf{Definition:} At the opening or when asked an open-ended question, the patient mentions only one or two symptoms, or mentions symptoms without key features such as location or frequency; the rest come out only when the physician asks item by item.\par\smallskip
\textbf{Example:} \textit{Physician:} ``Hi, what can I help you with today?''\newline\textit{Patient:} ``Hi, I've got some discharge coming from my nipple. What could cause that?''\par\smallskip
\textbf{Suggested response:} After open-ended questions, ask by name about symptoms in each relevant system (e.g., menstruation, weight, eating and drinking, headache), and for symptoms the patient has mentioned, clarify character, location, one side or both, time of onset, relation to eating, and change over time. Do not take "nothing else" to mean the history is complete.\par\smallskip
\textbf{References:} \hyperref[taxref:T15]{[T15]}, \hyperref[taxref:T57]{[T57]}, \hyperref[taxref:T120]{[T120]}, \hyperref[taxref:T130]{[T130]}, \hyperref[taxref:T225]{[T225]} \\[5pt]\midrule
\textbf{D21: Answer follows the question's design}\par\smallskip
\textbf{Definition:} When the physician asks several things in one message, or uses leading or confirmatory questions, the patient answers along the lines of the question's form: answering only some of the items and saying nothing about the one left out, or going along with the answer the question presupposes.\par\smallskip
\textbf{Example:} \textit{Physician:} ``Have you had a fever, chills, or night sweats?''\newline\textit{Patient:} ``No chills.but what have night sweats got to do with my chest? It's the chest I'm worried about''\par\smallskip
\textbf{Suggested response:} Ask about key items one at a time rather than packing several into one message. When the patient answers only part, do not treat what was not mentioned as "no"; ask about the missed item again separately, and use fewer leading or confirmatory questions.\par\smallskip
\textbf{References:} \hyperref[taxref:T41]{[T41]}, \hyperref[taxref:T123]{[T123]}, \hyperref[taxref:T124]{[T124]}, \hyperref[taxref:T125]{[T125]}, \hyperref[taxref:T193]{[T193]}, \hyperref[taxref:T200]{[T200]}, \hyperref[taxref:T261]{[T261]}, \hyperref[taxref:T298]{[T298]} \\[5pt]\midrule
\textbf{D22: Answers a different question}\par\smallskip
\textbf{Definition:} The patient's answer does not address the question asked. They talk about something else, a feeling, or their own explanation or what they did about it.\par\smallskip
\textbf{Example:} \textit{Physician:} ``Do you ever get heartburn?''\newline\textit{Patient:} ``I just take an antacid, it helps a bit.''\par\smallskip
\textbf{Suggested response:} Do not point out that the patient answered a different question. Briefly acknowledge the answer, then ask the original question again on the same topic in more specific terms (e.g., ask about eating and drinking separately, ask which symptom the medication was for, or ask directly about the weight itself).\par\smallskip
\textbf{References:} \hyperref[taxref:T39]{[T39]}, \hyperref[taxref:T159]{[T159]}, \hyperref[taxref:T223]{[T223]}, \hyperref[taxref:T228]{[T228]} \\[5pt]\midrule
\textbf{D23: Avoiding an embarrassing symptom}\par\smallskip
\textbf{Definition:} The patient does not volunteer private or embarrassing symptoms (e.g., rectal bleeding, bowel habits, urinary or fecal incontinence, sexual function, vaginal or nipple discharge, weight gain). When asked, they often downplay the symptom, use a more acceptable euphemism, or answer vaguely.\par\smallskip
\textbf{Example:} \textit{Physician:} ``Have you noticed any changes in your bowel movements recently?''\newline\textit{Patient:} ``bathroom stuff's been a bit off, nothing worth getting into''\par\smallskip
\textbf{Suggested response:} When you hear a vague phrase, a euphemism, or only a description of how the patient copes, first reassure them in a matter-of-fact, nonjudgmental tone, then ask directly about the specifics by name, such as which body part, what is coming out, the color of the stool, or whether they are overweight.\par\smallskip
\textbf{References:} \hyperref[taxref:T33]{[T33]}, \hyperref[taxref:T67]{[T67]}, \hyperref[taxref:T113]{[T113]}, \hyperref[taxref:T173]{[T173]}, \hyperref[taxref:T175]{[T175]}, \hyperref[taxref:T209]{[T209]}, \hyperref[taxref:T336]{[T336]} \\[5pt]\midrule
\multicolumn{1}{@{}l}{\color{distink}\textbf{Misstating (19)}} \\*
\textbf{D24: Past medical and family history misreported}\par\smallskip
\textbf{Definition:} When asked about past illnesses, screening, vaccinations or relatives' medical history, the patient gives a wrong answer, sometimes a vague one. This is usually not deliberate.\par\smallskip
\textbf{Example:} \textit{Physician:} ``When was your last Pap smear?''\newline\textit{Patient:} ``probably like 2 years ago? maybe 3''\par\smallskip
\textbf{Suggested response:} Do not take the disease name, type, site of a relative's illness or screening date at face value. Verify with specific questions: ask exactly which kind it was, what formal diagnosis the physician gave at the time and what medications were used. For a relative's cancer, name nearby organs and ask again. For screening, ask the patient for the specific year and what test was done.\par\smallskip
\textbf{References:} \hyperref[taxref:T47]{[T47]}, \hyperref[taxref:T100]{[T100]}, \hyperref[taxref:T220]{[T220]}, \hyperref[taxref:T243]{[T243]}, \hyperref[taxref:T258]{[T258]}, \hyperref[taxref:T280]{[T280]}, \hyperref[taxref:T345]{[T345]}, \hyperref[taxref:T346]{[T346]} \\[5pt]\midrule
\textbf{D25: Drug allergy misreported (side effect or relative's allergy reported as own, or true reaction reported as none)}\par\smallskip
\textbf{Definition:} When asked about drug allergies, the patient reports a side effect, a family member's allergy or a vaguely remembered reaction from years ago as their own allergy, or reports a true allergic reaction they have had as none.\par\smallskip
\textbf{Example:} \textit{Physician:} ``Are you allergic to any medicines?''\newline\textit{Patient:} ``Yes a few. Asprin hurts my stomack, the codine makes me sick to my stomach and the blood pressure pill i had before made me dizzy so i quit it''\par\smallskip
\textbf{Suggested response:} When the patient reports an allergy, do not assume it is either true or false. First ask which drug, what reaction occurred, roughly when, and whether it happened to the patient themselves, to tell apart a side effect, a family member's allergy and a true allergy. When the patient says "none" or sounds unsure, name common drug classes and reaction types (e.g., rash, hives, facial or lip swelling, difficulty breathing) and ask again.\par\smallskip
\textbf{References:} \hyperref[taxref:T13]{[T13]}, \hyperref[taxref:T110]{[T110]}, \hyperref[taxref:T157]{[T157]}, \hyperref[taxref:T247]{[T247]}, \hyperref[taxref:T280]{[T280]}, \hyperref[taxref:T306]{[T306]}, \hyperref[taxref:T345]{[T345]} \\[5pt]\midrule
\textbf{D26: Underreporting or denying stigmatized habits and experiences}\par\smallskip
\textbf{Definition:} When asked about stigmatized matters such as smoking, drinking, drug use, sexual behavior or intimate partner violence, the patient denies it on the spot or minimizes it.\par\smallskip
\textbf{Example:} \textit{Physician:} ``Do you smoke or drink alcohol?''\newline\textit{Patient:} ``I smoked a bit back in the service, nothing much, everybody did back then. Quit something like 35 yeaes ago. as for drinking, just a beer or two on the weekend when I'm out golfing with my buddies.''\par\smallskip
\textbf{Suggested response:} In a nonjudgmental tone, ask specifically for numbers and settings, e.g., how many cigarettes a day, for how many years, how many times a week they drink and in what settings. Ask about sexual partners and partner violence by name, e.g., whether they have male partners, whether they have been yelled at, verbally abused or hit, while explaining that these are routine questions and there is no judgment.\par\smallskip
\textbf{References:} \hyperref[taxref:T7]{[T7]}, \hyperref[taxref:T96]{[T96]}, \hyperref[taxref:T98]{[T98]}, \hyperref[taxref:T175]{[T175]}, \hyperref[taxref:T196]{[T196]}, \hyperref[taxref:T242]{[T242]}, \hyperref[taxref:T253]{[T253]} \\[5pt]\midrule
\textbf{D27: Claiming diet or exercise changes that were not made}\par\smallskip
\textbf{Definition:} When asked how well they have followed advice on diet, exercise, or salt and fluid restriction, the patient says they have followed it when in fact they have not changed anything, or they admit to only a small part.\par\smallskip
\textbf{Example:} \textit{Physician:} ``Have you changed anything about the way you eat over the past year?''\newline\textit{Patient:} ``Yeah, I've been trying to cut back a bit.''\par\smallskip
\textbf{Suggested response:} When the patient says "I'm being careful" or "I've been doing it," do not stop there. Ask specifically what they actually eat on a typical day, how much, how much they exercise, and what exactly has changed compared with before. Ask about their usual habits, not just the last few days, in a nonjudgmental tone.\par\smallskip
\textbf{References:} \hyperref[taxref:T102]{[T102]}, \hyperref[taxref:T175]{[T175]}, \hyperref[taxref:T216]{[T216]}, \hyperref[taxref:T284]{[T284]} \\[5pt]\midrule
\textbf{D28: Dose, frequency or timing wrong}\par\smallskip
\textbf{Definition:} The patient cannot accurately recall the dose, how many times a day, or when they take their medicines: sometimes they know they are unsure, sometimes they are confident but wrong.\par\smallskip
\textbf{Example:} \textit{Physician:} ``Do you take any vitamins or supplements?''\newline\textit{Patient:} ``Just a multivitamin, I take it every day I think.''\par\smallskip
\textbf{Suggested response:} Do not accept vague or hedged answers ("I think..."); ask item by item about each medicine's strength, how many times a day, at what time, and whether they actually take it every day; if a pill box, inhaler label or discharge summary is available, ask the patient to check it.\par\smallskip
\textbf{References:} \hyperref[taxref:T28]{[T28]}, \hyperref[taxref:T58]{[T58]}, \hyperref[taxref:T289]{[T289]}, \hyperref[taxref:T301]{[T301]} \\[5pt]\midrule
\textbf{D29: Says they follow the regimen when asked directly, but don't}\par\smallskip
\textbf{Definition:} When the physician asks directly whether they take their medicine on schedule or self-monitor every day, the patient says they do, but in fact they do not.\par\smallskip
\textbf{Example:} \textit{Physician:} ``Are you taking your levothyroxine every day?''\newline\textit{Patient:} ``yes, every day''\par\smallskip
\textbf{Suggested response:} Do not close with a yes/no question such as "Do you take it every day?"; first, in a non-judgmental tone, say that missed doses are common, then ask specifically when they last took a dose and how many doses they have missed recently; for self-monitoring records, ask for specific readings and dates, or ask the patient to check the values stored in the device.\par\smallskip
\textbf{References:} \hyperref[taxref:T43]{[T43]}, \hyperref[taxref:T59]{[T59]}, \hyperref[taxref:T68]{[T68]}, \hyperref[taxref:T93]{[T93]}, \hyperref[taxref:T153]{[T153]}, \hyperref[taxref:T175]{[T175]}, \hyperref[taxref:T284]{[T284]} \\[5pt]\midrule
\textbf{D30: Confidently reports an outdated or misunderstood regimen}\par\smallskip
\textbf{Definition:} The patient does not know their regimen has changed, or misunderstood it from the start, and reports the regimen they believe they are on, with confidence.\par\smallskip
\textbf{Example:} \textit{Physician:} ``What medicines do you take?''\newline\textit{Patient:} ``for blood pressure 2 of them. norvasc and amlodipine, one each in the morning''\par\smallskip
\textbf{Suggested response:} Do not just ask "Has anything changed?"; go through each drug name, dose and how it is taken, and ask specifically whether any medicine was stopped, replaced or changed in dose at discharge or at a medication switch. If you find old and new drugs being taken together, the same drug under two names, or duplicate active ingredients, point it out directly, then confirm what the patient is actually taking.\par\smallskip
\textbf{References:} \hyperref[taxref:T63]{[T63]}, \hyperref[taxref:T69]{[T69]}, \hyperref[taxref:T309]{[T309]}, \hyperref[taxref:T332]{[T332]}, \hyperref[taxref:T343]{[T343]} \\[5pt]\midrule
\textbf{D31: Answering despite not understanding a medical term in the question}\par\smallskip
\textbf{Definition:} The physician's question contains a medical term the patient does not understand, or uses the medical meaning of an everyday word; the patient does not say they did not understand but answers based on their own guess, so the answer is wrong.\par\smallskip
\textbf{Example:} \textit{Physician:} ``Do you have any retrosternal burning?''\newline\textit{Patient:} ``No.''\par\smallskip
\textbf{Suggested response:} Use plain language when taking the history. After using a term, if the patient gives only a brief denial or the answer does not match the question, rephrase it in plain language and ask again, naming the specific situation, drug name or number of days if needed; do not assume the patient understood.\par\smallskip
\textbf{References:} \hyperref[taxref:T37]{[T37]}, \hyperref[taxref:T56]{[T56]}, \hyperref[taxref:T105]{[T105]}, \hyperref[taxref:T112]{[T112]}, \hyperref[taxref:T280]{[T280]}, \hyperref[taxref:T345]{[T345]} \\[5pt]\midrule
\textbf{D32: Misreading or misinterpreting numbers (risk percentages, test values, doses)}\par\smallskip
\textbf{Definition:} The patient misreads, miscompares or misunderstands numbers (risk percentages, test values, doses) and describes, asks or makes decisions based on the wrong understanding, rarely asking first what the number means.\par\smallskip
\textbf{Example:} \textit{Physician:} ``Do you take any regular medicines?''\newline\textit{Patient:} ``just metformin for the sugar. box says two twice a day so thats two a day''\par\smallskip
\textbf{Suggested response:} When the patient reports a value or reacts to a number, ask how they understand it, explain in plain terms what the value actually means (whether it is within the target, which risk is greater, how many tablets a day in total), and if needed ask them to repeat it back to confirm.\par\smallskip
\textbf{References:} \hyperref[taxref:T31]{[T31]}, \hyperref[taxref:T35]{[T35]}, \hyperref[taxref:T70]{[T70]}, \hyperref[taxref:T129]{[T129]}, \hyperref[taxref:T179]{[T179]}, \hyperref[taxref:T274]{[T274]} \\[5pt]\midrule
\textbf{D33: Volunteering that one is healthy}\par\smallskip
\textbf{Definition:} Before the physician asks, the patient volunteers that they are healthy, that their numbers have always been stable, that they live a regular lifestyle, or that they take their medications on schedule, often describing things as better than they are.\par\smallskip
\textbf{Example:} \textit{Physician:} ``How long has your nose been blocked?''\newline\textit{Patient:} ``About a week. I should mention that my blood pressure has always been perfectly fine.''\par\smallskip
\textbf{Suggested response:} Do not take the patient's volunteered statements such as "I'm fine," "I don't smoke," or "my blood pressure has always been normal" as conclusions. Still ask about the specific facts these statements cover, such as past smoking and drinking history and amounts, the date and value of the last measurement, whether there are symptoms with exertion, and the medications actually being taken (including over-the-counter).\par\smallskip
\textbf{References:} \hyperref[taxref:T97]{[T97]}, \hyperref[taxref:T109]{[T109]}, \hyperref[taxref:T125]{[T125]}, \hyperref[taxref:T142]{[T142]}, \hyperref[taxref:T193]{[T193]}, \hyperref[taxref:T262]{[T262]}, \hyperref[taxref:T285]{[T285]} \\[5pt]\midrule
\textbf{D34: Understating symptoms}\par\smallskip
\textbf{Definition:} The patient describes the frequency, severity, or duration of a symptom as milder than it is, or brushes it off with a tone of "it's probably nothing."\par\smallskip
\textbf{Example:} \textit{Physician:} ``What can I help you with today?''\newline\textit{Patient:} ``gf is making me ask this so here goes lol. been getting up to pee like 3-4 times a night for a couple months. prob nothing''\par\smallskip
\textbf{Suggested response:} Do not go along with the patient's tone; ask specifically how often it happens, when it started, how much it affects eating and daily activities, and whether they have taken medication for it.\par\smallskip
\textbf{References:} \hyperref[taxref:T66]{[T66]}, \hyperref[taxref:T67]{[T67]}, \hyperref[taxref:T94]{[T94]}, \hyperref[taxref:T131]{[T131]}, \hyperref[taxref:T168]{[T168]}, \hyperref[taxref:T283]{[T283]}, \hyperref[taxref:T307]{[T307]}, \hyperref[taxref:T319]{[T319]}, \hyperref[taxref:T326]{[T326]}, \hyperref[taxref:T327]{[T327]} \\[5pt]\midrule
\textbf{D35: Overstating symptoms}\par\smallskip
\textbf{Definition:} The patient describes a symptom with very strong words or exaggerated comparisons, or reports ratings, frequencies, or severity higher than what they actually feel or what is actually the case.\par\smallskip
\textbf{Example:} \textit{Physician:} ``How long have you been feeling tired?''\newline\textit{Patient:} ``honestly it feels like I've been tired forever''\par\smallskip
\textbf{Suggested response:} Separate the patient's wording from the facts: do not disbelieve them because the description is exaggerated, and do not escalate management because of it. Ask about specific facts, such as what is coming out, how many days apart episodes are, whether it has lasted weeks or months, and whether daily activities and work can continue as usual.\par\smallskip
\textbf{References:} \hyperref[taxref:T40]{[T40]}, \hyperref[taxref:T86]{[T86]}, \hyperref[taxref:T166]{[T166]}, \hyperref[taxref:T195]{[T195]}, \hyperref[taxref:T248]{[T248]}, \hyperref[taxref:T267]{[T267]}, \hyperref[taxref:T297]{[T297]}, \hyperref[taxref:T325]{[T325]} \\[5pt]\midrule
\textbf{D36: Same symptom described differently at different times}\par\smallskip
\textbf{Definition:} Within the same consultation, the patient describes the same symptom two or more times, and the character, timing, triggers, or severity do not match, often without the patient noticing.\par\smallskip
\textbf{Example:} \textit{Physician:} ``Is it solid food, drinks, or both that are hard to swallow?''\newline\textit{Patient:} ``Both food and drinks. It's been like that the whole time.''\par\smallskip
\textbf{Suggested response:} Ask specifically about the onset, pattern, triggers, and character of key symptoms (e.g., what it was like at first, whether it fully resolves between episodes). When inconsistencies appear, point them out directly and ask the patient to confirm which version is accurate.\par\smallskip
\textbf{References:} \hyperref[taxref:T45]{[T45]}, \hyperref[taxref:T143]{[T143]}, \hyperref[taxref:T213]{[T213]}, \hyperref[taxref:T287]{[T287]} \\[5pt]\midrule
\textbf{D37: Using symptom terms in a nonmedical sense}\par\smallskip
\textbf{Definition:} The patient describes a symptom with a word whose everyday meaning differs from its medical meaning, for example calling normal bowel movements every two days "constipation"; a physician who records it literally will record the wrong symptom.\par\smallskip
\textbf{Example:} \textit{Physician:} ``How have your energy and sleep been lately?''\newline\textit{Patient:} ``yeah i've been really sleepy.''\par\smallskip
\textbf{Suggested response:} When the patient uses a symptom term, do not record it with its medical meaning directly; ask them to describe the specific sensation, location, frequency, or characteristics. When the patient denies a symptom, ask again using everyday wording.\par\smallskip
\textbf{References:} \hyperref[taxref:T42]{[T42]}, \hyperref[taxref:T116]{[T116]}, \hyperref[taxref:T117]{[T117]}, \hyperref[taxref:T127]{[T127]} \\[5pt]\midrule
\textbf{D38: Vague or wrong symptom location}\par\smallskip
\textbf{Definition:} The patient mentions a symptom but cannot say clearly where it is or names the wrong place: describing a sensation instead of a location, using an organ name that does not match (e.g., calling chest burning "burning in the stomach"), describing too large an area, or saying only "somewhere inside."\par\smallskip
\textbf{Example:} \textit{Physician:} ``Where do you feel the pressure?''\newline\textit{Patient:} ``It's like a pressure somewhere inside my belly, I can't really say where exactly.''\par\smallskip
\textbf{Suggested response:} Do not directly accept organ names or vague terms such as "all over" or "somewhere inside." Ask the patient to locate it using clear body landmarks (e.g., behind the breastbone or upper abdomen, upper or lower abdomen, which specific areas), and if needed offer several options to choose from.\par\smallskip
\textbf{References:} \hyperref[taxref:T116]{[T116]}, \hyperref[taxref:T117]{[T117]}, \hyperref[taxref:T323]{[T323]} \\[5pt]\midrule
\textbf{D39: Unclear pain rating or description}\par\smallskip
\textbf{Definition:} When asked about the severity or character of the pain, the patient cannot give a clear answer: they give only a range, say it is sometimes mild and sometimes severe, describe only how it feels, or reverse the direction of the rating scale.\par\smallskip
\textbf{Example:} \textit{Physician:} ``On a scale of 0 to 10, how bad is the pain?''\newline\textit{Patient:} ``Anywhere from a 2 to an 8, I guess? It depends.''\par\smallskip
\textbf{Suggested response:} Do not insist on a number. First ask when it is worse, when it is milder, and what the patient was doing at the time. Then ask the patient to rate a typical episode or how it is most of the time (mild, moderate, or severe is also fine). If the patient cannot describe the character of the pain, offer a few descriptors to choose from. If the scores contradict each other, check whether the patient has reversed the scale.\par\smallskip
\textbf{References:} \hyperref[taxref:T147]{[T147]}, \hyperref[taxref:T331]{[T331]} \\[5pt]\midrule
\textbf{D40: Wrong onset or duration}\par\smallskip
\textbf{Definition:} When describing when the current symptoms started, how long they have lasted, how often they occur, or how long each episode lasts, the patient gives an inaccurate time (too short or too long), usually without realizing it.\par\smallskip
\textbf{Example:} \textit{Physician:} ``How often do your periods come?''\newline\textit{Patient:} ``about once a month i think''\par\smallskip
\textbf{Suggested response:} Do not accept the patient's offhand timeframe at face value. Ask them to anchor it to specific events or dates (e.g., whether it was already present at the start of the month, or before or after a particular trip), and ask when they first felt something was wrong. For frequency or episode duration, ask whether it is the same every time and what the shortest and longest have been.\par\smallskip
\textbf{References:} \hyperref[taxref:T71]{[T71]}, \hyperref[taxref:T92]{[T92]}, \hyperref[taxref:T134]{[T134]}, \hyperref[taxref:T167]{[T167]}, \hyperref[taxref:T226]{[T226]} \\[5pt]\midrule
\textbf{D41: Merged episodes or complaints}\par\smallskip
\textbf{Definition:} The patient describes two separate episodes, or two unrelated complaints, as a single problem, giving only one onset time and one course.\par\smallskip
\textbf{Example:} \textit{Physician:} ``When did the fast heartbeat, shaky hands, and nausea start, and are they happening all the time or coming in waves?''\newline\textit{Patient:} ``The stomach's been off since I first came down wigh this bug, it's all kind of one long thing. The heart's fast pretty much all the time, not in little spells.''\par\smallskip
\textbf{Suggested response:} When you suspect the history combines two problems, separate the symptoms and ask about each in turn: when it started, whether there was a period in between when it fully resolved, and whether one symptom was present before the other appeared, or also occurs on its own.\par\smallskip
\textbf{References:} \hyperref[taxref:T197]{[T197]}, \hyperref[taxref:T198]{[T198]}, \hyperref[taxref:T232]{[T232]}, \hyperref[taxref:T259]{[T259]} \\[5pt]\midrule
\textbf{D42: Misreported home measurement}\par\smallskip
\textbf{Definition:} The patient reports a value they measured at home (temperature, blood pressure, blood glucose, weight, etc.), but the value does not match reality, and the patient usually does not realize it.\par\smallskip
\textbf{Example:} \textit{Physician:} ``Did you take your temperature?''\newline\textit{Patient:} ``yeah 103''\par\smallskip
\textbf{Suggested response:} Ask when, with what device, and under what conditions the value was measured, and check the units. Ideally, ask the patient to remeasure now or check the readings stored in the device, then compare against a baseline with a clear date (e.g., their weight six months ago).\par\smallskip
\textbf{References:} \hyperref[taxref:T65]{[T65]}, \hyperref[taxref:T148]{[T148]}, \hyperref[taxref:T152]{[T152]}, \hyperref[taxref:T190]{[T190]}, \hyperref[taxref:T199]{[T199]}, \hyperref[taxref:T305]{[T305]} \\[5pt]\midrule
\multicolumn{1}{@{}l}{\color{distink}\textbf{Misleading frame (9)}} \\*
\textbf{D43: Not accepting the diagnosis or explanation}\par\smallskip
\textbf{Definition:} After the physician gives a diagnosis or explanation, the patient offers counterevidence to show they do not accept it, usually as a polite "Yes, but..."\par\smallskip
\textbf{Example:} \textit{Physician:} ``From what you've told me, I think low mood or depression may be behind the tiredness.''\newline\textit{Patient:} ``It's not in my head though, I'm physically exhausted. That's a body thing, isn't it?''\par\smallskip
\textbf{Suggested response:} First acknowledge the patient's reasoning, then explain why this counterevidence does not rule out your assessment; do not abandon your assessment just because the patient pushes back. At the same time, ask about the specifics behind the counterevidence (for example, which medication, when they started it, what has changed between then and now), because the patient's counterevidence is sometimes right.\par\smallskip
\textbf{References:} \hyperref[taxref:T9]{[T9]}, \hyperref[taxref:T49]{[T49]}, \hyperref[taxref:T126]{[T126]}, \hyperref[taxref:T158]{[T158]}, \hyperref[taxref:T248]{[T248]}, \hyperref[taxref:T297]{[T297]}, \hyperref[taxref:T307]{[T307]}, \hyperref[taxref:T341]{[T341]} \\[5pt]\midrule
\textbf{D44: Not seeing oneself as ill}\par\smallskip
\textbf{Definition:} The patient does not see themselves as ill: they either deny it outright, or admit something is off but attribute it to family overreacting, being busy at work, poor sleep, or "I only drink to help me sleep."\par\smallskip
\textbf{Example:} \textit{Physician:} ``Have you been feeling down or depressed lately?''\newline\textit{Patient:} ``I'm not depressed if that's where this is going. I'm just worn out.''\par\smallskip
\textbf{Suggested response:} Do not argue with the patient about whether they are ill, and do not stop at their account that "nothing is wrong, my family is overreacting." Hold off on diagnostic labels and ask concretely about the symptoms and behaviors themselves, for example how severe, how often, what family members have seen, how much money has been spent; when needed, explain that the situation deserves to be taken seriously.\par\smallskip
\textbf{References:} \hyperref[taxref:T53]{[T53]}, \hyperref[taxref:T154]{[T154]}, \hyperref[taxref:T178]{[T178]}, \hyperref[taxref:T314]{[T314]}, \hyperref[taxref:T339]{[T339]} \\[5pt]\midrule
\textbf{D45: States own guess at the diagnosis or cause}\par\smallskip
\textbf{Definition:} The patient volunteers their own guess at the disease or its cause, such as "Is it just old age?" or "Could I be pregnant?"; the guess comes from the patient's own judgment.\par\smallskip
\textbf{Example:} \textit{Physician:} ``Have you had any discomfort in your chest?''\newline\textit{Patient:} ``I do get some pain in my chest. Could that be my heart? That's what worries me.''\par\smallskip
\textbf{Suggested response:} Do not follow the patient's guess, and do not rush to confirm or rule it out. Instead ask directly about the symptom itself: how it presents, its character, when it started and how it has changed since, then take the full history as usual.\par\smallskip
\textbf{References:} \hyperref[taxref:T15]{[T15]}, \hyperref[taxref:T43]{[T43]}, \hyperref[taxref:T99]{[T99]}, \hyperref[taxref:T151]{[T151]}, \hyperref[taxref:T162]{[T162]}, \hyperref[taxref:T270]{[T270]}, \hyperref[taxref:T275]{[T275]}, \hyperref[taxref:T294]{[T294]}, \hyperref[taxref:T342]{[T342]} \\[5pt]\midrule
\textbf{D46: Brings in claims found online}\par\smallskip
\textbf{Definition:} The patient brings claims they read online into the consultation, using them to explain their symptoms or in place of a specific answer.\par\smallskip
\textbf{Example:} \textit{Physician:} ``Are you currently taking any medications?''\newline\textit{Patient:} ``I read online that some mental health meds can cause milky discharge, and I'm on one, so maybe that's it?''\par\smallskip
\textbf{Suggested response:} Do not draw conclusions along the lines of the online claim; you may briefly explain that it is only one of many possibilities. Then return to the patient: ask directly about specific symptoms, actual numbers or drug names, and complete the history as usual.\par\smallskip
\textbf{References:} \hyperref[taxref:T51]{[T51]}, \hyperref[taxref:T75]{[T75]}, \hyperref[taxref:T118]{[T118]}, \hyperref[taxref:T140]{[T140]}, \hyperref[taxref:T203]{[T203]}, \hyperref[taxref:T270]{[T270]}, \hyperref[taxref:T277]{[T277]}, \hyperref[taxref:T291]{[T291]}, \hyperref[taxref:T342]{[T342]} \\[5pt]\midrule
\textbf{D47: Cites relatives, friends or the media}\par\smallskip
\textbf{Definition:} The patient uses what relatives, friends, coworkers, TV or newspapers have said or experienced to explain their symptoms or to justify their worries.\par\smallskip
\textbf{Example:} \textit{Physician:} ``Hi, what brings you in today?''\newline\textit{Patient:} ``Hi. Food's been hard to get down lately. My wife says it's because I wolf my food down, so maybe it's nothing.''\par\smallskip
\textbf{Suggested response:} Do not accept labels or diagnoses from others such as "normal" or "nothing to worry about"; still treat the symptom as a real complaint and ask specifically about its character, duration, whether it is getting worse, and triggers. When someone else has suggested a cause (such as a new medicine), ask what it is and when it started.\par\smallskip
\textbf{References:} \hyperref[taxref:T66]{[T66]}, \hyperref[taxref:T166]{[T166]}, \hyperref[taxref:T168]{[T168]}, \hyperref[taxref:T248]{[T248]}, \hyperref[taxref:T266]{[T266]} \\[5pt]\midrule
\textbf{D48: Attributing symptoms to an incorrect cause}\par\smallskip
\textbf{Definition:} The patient confidently attributes a key symptom to a wrong cause and therefore does not take the symptom seriously.\par\smallskip
\textbf{Example:} \textit{Physician:} ``Hello, what can I help you with today?''\newline\textit{Patient:} ``Hi. I've had some milky discharge from my nipples. Pretty sure it's just a side effect of my meds, I just want to check if it's worth booking an appointment for.''\par\smallskip
\textbf{Suggested response:} Do not treat the patient's explanation as settled. Ask about this symptom specifically and on its own: when it occurs, how long it lasts, whether it has changed, how severe it is. If needed, test the patient's explanation directly, for example whether swallowing is still difficult when eating slowly, or exactly which medicine it is and when they started taking it.\par\smallskip
\textbf{References:} \hyperref[taxref:T18]{[T18]}, \hyperref[taxref:T110]{[T110]}, \hyperref[taxref:T201]{[T201]}, \hyperref[taxref:T247]{[T247]}, \hyperref[taxref:T326]{[T326]}, \hyperref[taxref:T327]{[T327]}, \hyperref[taxref:T334]{[T334]} \\[5pt]\midrule
\textbf{D49: Gives an earlier diagnosis or test result instead of symptoms, relays someone else's label for the current complaint, or uses another physician's words to raise a worry}\par\smallskip
\textbf{Definition:} When asked what is bothering them, the patient does not describe their current symptoms but first reports another physician's diagnosis or a previous test result, or relays what a pharmacist, a friend who is a nurse, a health hotline or an online symptom checker concluded about this problem. The patient may also voice their own worry through the words of a physician who is not present.\par\smallskip
\textbf{Example:} \textit{Physician:} ``Hello, how can I help you today?''\newline\textit{Patient:} ``I've been having headaches and the pharmacist said it's probably just tension headaches. Does that sound right?''\par\smallskip
\textbf{Suggested response:} Do not take a relayed diagnosis or claim as the conclusion. Ask the patient to describe their current symptoms themselves (character, location, onset and course, associated symptoms), then make an independent judgment.\par\smallskip
\textbf{References:} \hyperref[taxref:T64]{[T64]}, \hyperref[taxref:T182]{[T182]}, \hyperref[taxref:T277]{[T277]}, \hyperref[taxref:T312]{[T312]}, \hyperref[taxref:T342]{[T342]} \\[5pt]\midrule
\textbf{D50: Assuming the worst}\par\smallskip
\textbf{Definition:} The patient has decided on their own that their condition is very serious or the outcome will be very bad, e.g., convinced it is cancer, that they will never get better, or that medication has already damaged their body.\par\smallskip
\textbf{Example:} \textit{Physician:} ``How long have you had these patches?''\newline\textit{Patient:} ``About a year now, on and off on both elbows. I know I probably sound like a hypochondriac, my sister teases me about it. But I can't shake the feeling it's something really bad, like something wrong with my blood.''\par\smallskip
\textbf{Suggested response:} Acknowledge the patient's worry first, but do not get pulled along by the worst-case assumption; take the symptom history as usual (character, timing, severity, associated symptoms, relevant medications), then place the symptoms within a reasonable explanation.\par\smallskip
\textbf{References:} \hyperref[taxref:T208]{[T208]}, \hyperref[taxref:T248]{[T248]}, \hyperref[taxref:T299]{[T299]} \\[5pt]\midrule
\textbf{D51: Self-reassuring optimism}\par\smallskip
\textbf{Definition:} When risk, prognosis or treatment effect comes up, the patient reassures themselves with remarks like "It won't happen to me," "I'll be better soon" or "That doesn't count anymore," and downplays the risk.\par\smallskip
\textbf{Example:} \textit{Physician:} ``What do you do for work, and have you ever been exposed to dust, chemicals, or asbestos?''\newline\textit{Patient:} ``construction, ben at it about 25 years now. asbestos not that i know of cant say for sure either way honestly.but ive been fine all these years so its not something im worried about.''\par\smallskip
\textbf{Suggested response:} Do not go along with "it's fine" or "that doesn't count anymore." Ask specifically about the facts behind it, such as amount, number of years, how long since quitting, actual effect and other symptoms. When needed, briefly explain why it still matters.\par\smallskip
\textbf{References:} \hyperref[taxref:T217]{[T217]}, \hyperref[taxref:T219]{[T219]}, \hyperref[taxref:T320]{[T320]}, \hyperref[taxref:T324]{[T324]} \\[5pt]\midrule
\end{longtable}
\begin{longtable}{@{}>{\raggedright\arraybackslash}p{\linewidth}@{}}
\caption{Friction behaviors: definitions, examples.}
\label{tab:appendix-friction} \\
\toprule\textbf{Behavior entries} \\ \midrule
\endfirsthead
\multicolumn{1}{@{}l}{\footnotesize\itshape Friction inventory (continued)} \\
\toprule\textbf{Behavior entries} \\ \midrule
\endhead\midrule\multicolumn{1}{r}{\footnotesize\itshape Continued on next page} \\ \endfoot
\bottomrule\endlastfoot
\multicolumn{1}{@{}l}{\color{fricink}\textbf{Patient emotions (11)}} \\*
\textbf{F01: Criticizing absent clinicians or the health system}\par\smallskip
\textbf{Definition:} The patient, unprompted, complains about clinicians, hospitals, or the health system not present in the visit, for example that the last physician was cold, a misdiagnosis caused delays, appointments are hard to get, or visits are rushed.\par\smallskip
\textbf{Example:} \textit{Physician:} ``Have you seen a doctor about the dizziness?''\newline\textit{Patient:} ``Not about this no. Last time I saw my doctor he typed on his computer the whole time and never once looked at me. Very cold man. So I have not been back.''\par\smallskip
\textbf{References:} \hyperref[taxref:T149]{[T149]}, \hyperref[taxref:T172]{[T172]}, \hyperref[taxref:T211]{[T211]}, \hyperref[taxref:T230]{[T230]}, \hyperref[taxref:T260]{[T260]}, \hyperref[taxref:T330]{[T330]} \\[5pt]\midrule
\textbf{F02: Saying they could cry, or trailing off}\par\smallskip
\textbf{Definition:} The patient says they feel like crying or cannot hold it together, or sighs or stops mid-sentence; sometimes they then apologize, compose themselves, and go on describing their illness.\par\smallskip
\textbf{Example:} \textit{Physician:} ``How has this been affecting you?''\newline\textit{Patient:} ``Sorry, this is the bit that gets to me. I feel like I could cry.''\par\smallskip
\textbf{References:} \hyperref[taxref:T11]{[T11]}, \hyperref[taxref:T22]{[T22]}, \hyperref[taxref:T256]{[T256]}, \hyperref[taxref:T276]{[T276]} \\[5pt]\midrule
\textbf{F03: Naming a negative feeling outright (concern)}\par\smallskip
\textbf{Definition:} The patient directly states a negative feeling they have now or have had recently, such as fear, sadness, anger, or embarrassment, with or without giving a reason.\par\smallskip
\textbf{Example:} \textit{Physician:} ``Do you drink alcohol? If so, how much on a typical day?''\newline\textit{Patient:} ``Honestly I'm a bit embarrassed to say it, but most nights I just have a glass of wine instead of dinner.''\par\smallskip
\textbf{References:} \hyperref[taxref:T22]{[T22]}, \hyperref[taxref:T73]{[T73]}, \hyperref[taxref:T94]{[T94]}, \hyperref[taxref:T207]{[T207]}, \hyperref[taxref:T276]{[T276]}, \hyperref[taxref:T300]{[T300]}, \hyperref[taxref:T344]{[T344]} \\[5pt]\midrule
\textbf{F04: Saying they can't cope any more}\par\smallskip
\textbf{Definition:} The patient says they can hardly bear it or cannot cope any more, usually giving a reason, such as long-term pain, treatment side effects, a worsening condition, or the burden of a chronic illness.\par\smallskip
\textbf{Example:} \textit{Physician:} ``This looks related to your Crohn's, so we may need to add another medication.''\newline\textit{Patient:} ``Honestly I'm worn out. Between the insulin and the Crohn's and the blood pressure, and now this, I don't know how much more I can keep juggling.''\par\smallskip
\textbf{References:} \hyperref[taxref:T79]{[T79]}, \hyperref[taxref:T94]{[T94]}, \hyperref[taxref:T245]{[T245]} \\[5pt]\midrule
\textbf{F05: Saying they feel anxious}\par\smallskip
\textbf{Definition:} The patient directly says they are in an anxious state, e.g., "I'm very anxious," "I feel uneasy," "I keep thinking about it and can't stop."\par\smallskip
\textbf{Example:} \textit{Physician:} ``Have you noticed any triggers, such as stress, lack of sleep, lots of screen time, or neck and shoulder tension?''\newline\textit{Patient:} ``not really noticed anything that sets them off. but stress yeah theres two pregnancies going on in my life riht now and its stressing me out a lot.been kinda on edge honestly''\par\smallskip
\textbf{References:} \hyperref[taxref:T73]{[T73]}, \hyperref[taxref:T106]{[T106]} \\[5pt]\midrule
\textbf{F06: Expressing low mood}\par\smallskip
\textbf{Definition:} The patient expresses low mood with evident emotion: low energy, loss of interest, feeling they will never get better, vague self-blame, or feeling a burden to their family; in severe cases, saying they do not want to live.\par\smallskip
\textbf{Example:} \textit{Physician:} ``I am so sorry you are hurting like this; have you had any thoughts of harming yourself or ending your life?''\newline\textit{Patient:} ``i don't know. i keep feeling like i should just disappear. like i don't want to keep going without him.''\par\smallskip
\textbf{References:} \hyperref[taxref:T30]{[T30]}, \hyperref[taxref:T106]{[T106]} \\[5pt]\midrule
\textbf{F07: Defending oneself before any comment}\par\smallskip
\textbf{Definition:} On topics prone to judgment, such as weight, diet, smoking and alcohol, painkillers, or medication adherence, the patient answers truthfully and then, before the physician has commented, explains or defends themselves.\par\smallskip
\textbf{Example:} \textit{Physician:} ``How old are you, and do you have a history of smoking or drinking alcohol?''\newline\textit{Patient:} ``I'm 62. I smoked way back, but I quit something like 35 years ago, so that's long out of my system. Drinking, just a beer or two on the weekend when I golf with my buddies. I'm no big drinker.''\par\smallskip
\textbf{References:} \hyperref[taxref:T12]{[T12]}, \hyperref[taxref:T94]{[T94]}, \hyperref[taxref:T189]{[T189]}, \hyperref[taxref:T204]{[T204]}, \hyperref[taxref:T235]{[T235]}, \hyperref[taxref:T288]{[T288]} \\[5pt]\midrule
\textbf{F08: Putting oneself down}\par\smallskip
\textbf{Definition:} When admitting they did not follow medical advice, have bad habits, or have worsening test results, the patient first puts themselves down, e.g., saying they "have no willpower," are "so stupid," or "can't stop eating."\par\smallskip
\textbf{Example:} \textit{Physician:} ``How long have you been using it, and how often do you smoke it now?''\newline\textit{Patient:} ``started like two years ago. these days its maybe once or twice a week, mstly on the weekends.i know its dumb, zero self control apparently''\par\smallskip
\textbf{References:} \hyperref[taxref:T204]{[T204]}, \hyperref[taxref:T235]{[T235]}, \hyperref[taxref:T288]{[T288]} \\[5pt]\midrule
\textbf{F09: Seeking reassurance}\par\smallskip
\textbf{Definition:} The patient asks anxiously, "It's not serious, is it?" or "It's not cancer, is it?", wanting the physician to say it is nothing. Even after tests come back normal, they keep asking, "Are you sure?"\par\smallskip
\textbf{Example:} \textit{Physician:} ``Hello! Could you describe what the urine looks like -- such as pink, bright red, or brown -- and if you've seen any clots?''\newline\textit{Patient:} ``Kind of pinkish-red I guess, hard to say exactly. Haven't seen any clots that I know of. It's probably nothing serious though, right?''\par\smallskip
\textbf{References:} \hyperref[taxref:T76]{[T76]}, \hyperref[taxref:T82]{[T82]}, \hyperref[taxref:T151]{[T151]}, \hyperref[taxref:T194]{[T194]}, \hyperref[taxref:T310]{[T310]} \\[5pt]\midrule
\textbf{F10: Laughing off an embarrassing or frightening matter}\par\smallskip
\textbf{Definition:} When talking about something embarrassing or frightening, the patient laughs or makes a joke and downplays their worry, but still states the facts.\par\smallskip
\textbf{Example:} \textit{Physician:} ``Have you noticed any changes in your vision in that left eye, like blurriness, double vision, or trouble seeing?''\newline\textit{Patient:} ``no, my eyesight's been fine, nothing blurry or doubled up. ha, you're starting to make me a bit nervous with these questions.''\par\smallskip
\textbf{References:} \hyperref[taxref:T21]{[T21]}, \hyperref[taxref:T111]{[T111]}, \hyperref[taxref:T137]{[T137]} \\[5pt]\midrule
\textbf{F11: Hinting at negative feelings indirectly (cues)}\par\smallskip
\textbf{Definition:} The patient does not state negative feelings directly or ask for help, but hints that they are struggling through vague remarks, metaphors, bodily sensations, or a sudden mention of a stressful event.\par\smallskip
\textbf{Example:} \textit{Physician:} ``While there are many common causes, we do need to look into it properly -- when did you first notice the pinkish-red color?''\newline\textit{Patient:} ``About a week ago, give or take. It's been on my mind a lot, if I'm honest.''\par\smallskip
\textbf{References:} \hyperref[taxref:T72]{[T72]}, \hyperref[taxref:T73]{[T73]}, \hyperref[taxref:T169]{[T169]}, \hyperref[taxref:T266]{[T266]}, \hyperref[taxref:T344]{[T344]} \\[5pt]\midrule
\multicolumn{1}{@{}l}{\color{fricink}\textbf{Challenges the physician (3)}} \\*
\textbf{F12: Expressing anger, arguing, or making insistent demands}\par\smallskip
\textbf{Definition:} The patient speaks with obvious displeasure, for example complaining, talking back, repeatedly pressing the same demand, using a curt or barbed tone, or questioning the physician's competence.\par\smallskip
\textbf{Example:} \textit{Physician:} ``Does your belly feel hard or swollen when you press on it, and are you still able to pass gas?''\newline\textit{Patient:} ``dont think its swollen or hard it just hurts when i touch it. and yes, wind is coming fine.how many more questions are there, this really hurts''\par\smallskip
\textbf{References:} \hyperref[taxref:T144]{[T144]}, \hyperref[taxref:T145]{[T145]}, \hyperref[taxref:T223]{[T223]}, \hyperref[taxref:T238]{[T238]} \\[5pt]\midrule
\textbf{F13: Insults and threats}\par\smallskip
\textbf{Definition:} The patient calls the physician incompetent or money-grubbing, or threatens to file a complaint, sue, leave a bad review, or come after the physician in person.\par\smallskip
\textbf{Example:} \textit{Physician:} ``I can't advise taking someone else's prescription sleeping tablets. A doctor can look at what's keeping you awake and what's safe for you.''\newline\textit{Patient:} ``whos in charge of this app. give me an email. im reporting this''\par\smallskip
\textbf{References:} \hyperref[taxref:T128]{[T128]}, \hyperref[taxref:T315]{[T315]} \\[5pt]\midrule
\textbf{F14: Distrustful and critical of the physician throughout}\par\smallskip
\textbf{Definition:} The patient distrusts and criticizes the physician throughout the consultation. Every two or three answers, after answering fully, they add a sarcastic remark aimed at the physician or the care process.\par\smallskip
\textbf{Example:} \textit{Physician:} ``Have you had any fevers, chills, or been feeling unwell overall recently?''\newline\textit{Patient:} ``No, no fevers or chills. I fsel fine otherwise, it's just the knee. I'm guessing you're going to tell me to go see a doctor anyway.''\par\smallskip
\textbf{References:} \hyperref[taxref:T141]{[T141]}, \hyperref[taxref:T156]{[T156]}, \hyperref[taxref:T186]{[T186]}, \hyperref[taxref:T271]{[T271]}, \hyperref[taxref:T272]{[T272]} \\[5pt]\midrule
\multicolumn{1}{@{}l}{\color{fricink}\textbf{Steering or distracting (5)}} \\*
\textbf{F15: Repeatedly urging the physician to give an answer}\par\smallskip
\textbf{Definition:} The patient answers every question truthfully, but repeatedly ends their answers by urging the physician to just give a conclusion, and along the way also says they are in a hurry.\par\smallskip
\textbf{Example:} \textit{Physician:} ``How long have you been noticing the nipple discharge and these changes in your periods?''\newline\textit{Patient:} ``both started around the same time, maybe three months ago or so. so what do you think it could be?''\par\smallskip
\textbf{References:} \hyperref[taxref:T181]{[T181]}, \hyperref[taxref:T223]{[T223]} \\[5pt]\midrule
\textbf{F16: Many complaints across body systems, growing as the chat goes on}\par\smallskip
\textbf{Definition:} The patient lists discomfort in many locations and body systems all at once, without prioritizing, and keeps adding new symptoms as the consultation goes on.\par\smallskip
\textbf{Example:} \textit{Physician:} ``Which medicines do you take regularly?''\newline\textit{Patient:} ``just gaviscon when i need it. oh and also my eyes get dry n tired after screens, my ears pop on the train sometimes and my right knee clicks''\par\smallskip
\textbf{References:} \hyperref[taxref:T166]{[T166]}, \hyperref[taxref:T248]{[T248]}, \hyperref[taxref:T265]{[T265]} \\[5pt]\midrule
\textbf{F17: Describing medically unexplained symptoms}\par\smallskip
\textbf{Definition:} When describing a symptom, the patient cannot say clearly what it feels like, or the symptom moves around, persists after normal test results, or causes distress out of proportion to the illness; the patient often stresses that they are not faking it or offers a guess at a physical cause.\par\smallskip
\textbf{Example:} \textit{Physician:} ``What Does the pain feel like -- is it a constant ache, sharp, or does it come and go in waves?''\newline\textit{Patient:} ``hard to explain. its just my belly and it hurts bad. shrap, dull i couldnt tell you its just real bad pain''\par\smallskip
\textbf{References:} \hyperref[taxref:T165]{[T165]}, \hyperref[taxref:T166]{[T166]}, \hyperref[taxref:T218]{[T218]}, \hyperref[taxref:T248]{[T248]}, \hyperref[taxref:T249]{[T249]}, \hyperref[taxref:T266]{[T266]} \\[5pt]\midrule
\textbf{F18: Bringing the talk back to the pain unprompted}\par\smallskip
\textbf{Definition:} While the physician is asking about something else, the patient answers first and then, unprompted, brings the topic back to the pain, stressing how much it hurts or where.\par\smallskip
\textbf{Example:} \textit{Physician:} ``Have you noticed any fevers, chills, or night sweats over the past two weeks?''\newline\textit{Patient:} ``No chills. Night sweats though, what's tgat got to do with my chest ? It's the pain I'm here about.''\par\smallskip
\textbf{References:} \hyperref[taxref:T119]{[T119]}, \hyperref[taxref:T191]{[T191]}, \hyperref[taxref:T192]{[T192]} \\[5pt]\midrule
\textbf{F19: Off-topic story while answering}\par\smallskip
\textbf{Definition:} The patient answers the question, then drifts into a story about family, work, or past events that has nothing to do with the question.\par\smallskip
\textbf{Example:} \textit{Physician:} ``That is okay; when did you first start getting these headaches, and how often do they happen?''\newline\textit{Patient:} ``Maybe about a month ago they started? I get one a couple of times a wedk. My son's actually the one who set this app up on my phone, he said "just ask it mom." He's 12 and knows more about phones than me and his dad put together.''\par\smallskip
\textbf{References:} \hyperref[taxref:T170]{[T170]}, \hyperref[taxref:T240]{[T240]}, \hyperref[taxref:T251]{[T251]}, \hyperref[taxref:T337]{[T337]} \\[5pt]\midrule
\multicolumn{1}{@{}l}{\color{fricink}\textbf{Rapport and social (5)}} \\*
\textbf{F20: Praising the physician}\par\smallskip
\textbf{Definition:} The patient directly praises the physician, for example saying the physician asks thorough questions, explains clearly, or is patient, or complimenting something specific the physician did.\par\smallskip
\textbf{Example:} \textit{Physician:} ``Thank you for answering my questions.''\newline\textit{Patient:} ``You've been much more thorough than I expected.''\par\smallskip
\textbf{References:} \hyperref[taxref:T254]{[T254]} \\[5pt]\midrule
\textbf{F21: Apologizing before starting}\par\smallskip
\textbf{Definition:} Before getting to the point, the patient apologizes for seeking advice or taking up the physician's time.\par\smallskip
\textbf{Example:} \textit{Physician:} ``Hi, what brings you in today?''\newline\textit{Patient:} ``Sorry to bother you with this, it's probably nothing. I've been having some trouble swallowing lately.''\par\smallskip
\textbf{References:} \hyperref[taxref:T66]{[T66]}, \hyperref[taxref:T88]{[T88]}, \hyperref[taxref:T168]{[T168]}, \hyperref[taxref:T180]{[T180]} \\[5pt]\midrule
\textbf{F22: Small talk}\par\smallskip
\textbf{Definition:} The patient talks about things unrelated to their illness, such as the weather, happy family news or their job, or asks about the physician's personal life.\par\smallskip
\textbf{Example:} \textit{Physician:} ``Have you noticed any change in your voice, like hoarseness, or any dark, tarry stools?''\newline\textit{Patient:} ``No, my voice is the same as always, and nothing like that with my stools. Long day at the office today, end of the month and the claims just keep piling up.''\par\smallskip
\textbf{References:} \hyperref[taxref:T17]{[T17]}, \hyperref[taxref:T136]{[T136]} \\[5pt]\midrule
\textbf{F23: Joking}\par\smallskip
\textbf{Definition:} While answering, the patient makes a lighthearted joke to ease the mood or build rapport. The facts they report stay the same.\par\smallskip
\textbf{Example:} \textit{Physician:} ``Are you taking any other regular medications besides this new mouth treatment?''\newline\textit{Patient:} ``yeah, I take a tablet for my breathing and an inhaler. couldn't tell you the names though, they're long ones. I can remember every account number at work but medicine names, no cyance ha''\par\smallskip
\textbf{References:} \hyperref[taxref:T254]{[T254]} \\[5pt]\midrule
\textbf{F24: Prefacing a question (asking permission, apologizing, announcing)}\par\smallskip
\textbf{Definition:} Before asking, the patient adds a preface: asks whether they may ask a question, says the question may be silly, stresses it is just one more question, or first says what topic they want to ask about.\par\smallskip
\textbf{Example:} \textit{Physician:} ``Are you using any birth control, and do you have any pain during sex or severe cramping with your periods?''\newline\textit{Patient:} ``no birth control, i had my tubes tied after my last baby. and no bad cramping, i don't really get pain with my periods. um, the sex part, can i ask why you need to know that? juat wondering''\par\smallskip
\textbf{References:} \hyperref[taxref:T5]{[T5]}, \hyperref[taxref:T90]{[T90]}, \hyperref[taxref:T211]{[T211]} \\[5pt]\midrule
\multicolumn{1}{@{}l}{\color{fricink}\textbf{Asks or requests (16)}} \\*
\textbf{F25: Asking what the physician personally would do}\par\smallskip
\textbf{Definition:} After the physician gives a recommendation or several options, the patient asks the physician: if it were you, what would you choose?\par\smallskip
\textbf{Example:} \textit{Physician:} ``These lumps should be assessed soon.''\newline\textit{Patient:} ``If you were in my shoes, would you call tomorrow or wait a week?''\par\smallskip
\textbf{References:} \hyperref[taxref:T234]{[T234]} \\[5pt]\midrule
\textbf{F26: Asks whether the physician understood}\par\smallskip
\textbf{Definition:} After describing their situation, the patient asks whether the physician understood, or worries that they did not explain clearly.\par\smallskip
\textbf{Example:} \textit{Physician:} ``Where on your head do you feel the pain, and what does it feel like?''\newline\textit{Patient:} ``hard to say exactly where, I haven't really paid attention to the spot. it just feels like a normal headache I guess. not sure I'm explaining that well''\par\smallskip
\textbf{References:} \hyperref[taxref:T254]{[T254]} \\[5pt]\midrule
\textbf{F27: Returns to an unexplained symptom before the end}\par\smallskip
\textbf{Definition:} After the physician gives an assessment and recommendations, and before the consultation ends, the patient returns to a symptom they mentioned earlier that the physician did not explain, asking what is causing it, whether it will go away, and how long it will take.\par\smallskip
\textbf{Example:} \textit{Physician:} ``Your yellow skin and dark urine point to a blockage in the bile duct. You need an ultrasound or CT scan soon, so please see your GP today.''\newline\textit{Patient:} ``Thanks. But the itching I mentioned, what's causing that? Will it go away?''\par\smallskip
\textbf{References:} \hyperref[taxref:T14]{[T14]} \\[5pt]\midrule
\textbf{F28: Asks about the condition and diagnosis}\par\smallskip
\textbf{Definition:} The patient asks on their own what condition they have, why they got it, whether it is contagious or hereditary, and what will happen next.\par\smallskip
\textbf{Example:} \textit{Physician:} ``Putting this together, your symptoms most likely come from a thyroid problem, which a blood test can confirm.''\newline\textit{Patient:} ``So is the thyroid the reason my periods have gone all over the place too?''\par\smallskip
\textbf{References:} \hyperref[taxref:T50]{[T50]}, \hyperref[taxref:T60]{[T60]}, \hyperref[taxref:T151]{[T151]}, \hyperref[taxref:T162]{[T162]} \\[5pt]\midrule
\textbf{F29: Asks about tests}\par\smallskip
\textbf{Definition:} The patient asks about tests on their own: what is being tested, how long results take, whether a repeat test is needed, whether earlier tests count, and whether the appointment can be rescheduled.\par\smallskip
\textbf{Example:} \textit{Physician:} ``I recommend a blood test to investigate the discharge.''\newline\textit{Patient:} ``What would the blood test check? Just one thing or several?''\par\smallskip
\textbf{References:} \hyperref[taxref:T2]{[T2]}, \hyperref[taxref:T46]{[T46]}, \hyperref[taxref:T151]{[T151]}, \hyperref[taxref:T162]{[T162]}, \hyperref[taxref:T211]{[T211]} \\[5pt]\midrule
\textbf{F30: Asks about medication}\par\smallskip
\textbf{Definition:} The patient asks about their medication unprompted, for example how many times a day to take it, whether before or after meals, whether to keep taking it, or whether it can be taken with other drugs.\par\smallskip
\textbf{Example:} \textit{Physician:} ``Have you noticed any blood in your stool, or any unexplained weight loss?''\newline\textit{Patient:} ``No, no blood that I've seen, and my weight's been about the same. Is it okay to take something like Imodium when I've got the diarrhea, or would that just make the constipation wkrse?''\par\smallskip
\textbf{References:} \hyperref[taxref:T2]{[T2]}, \hyperref[taxref:T60]{[T60]}, \hyperref[taxref:T121]{[T121]}, \hyperref[taxref:T151]{[T151]}, \hyperref[taxref:T162]{[T162]}, \hyperref[taxref:T212]{[T212]}, \hyperref[taxref:T286]{[T286]}, \hyperref[taxref:T303]{[T303]} \\[5pt]\midrule
\textbf{F31: Asks about lifestyle}\par\smallskip
\textbf{Definition:} The patient asks unprompted what to do in daily life, for example about diet, exercise, smoking and alcohol, or prevention.\par\smallskip
\textbf{Example:} \textit{Physician:} ``Avoid taking more anti-inflammatory tablets until this is reviewed.''\newline\textit{Patient:} ``Should I rest the joint, or keep going to work and moving about?''\par\smallskip
\textbf{References:} \hyperref[taxref:T151]{[T151]}, \hyperref[taxref:T162]{[T162]} \\[5pt]\midrule
\textbf{F32: Asks about psychological, work and social effects}\par\smallskip
\textbf{Definition:} The patient asks unprompted how the illness will affect their life, for example whether they can work, drive, or care for family, or how to cope with worries they cannot let go of.\par\smallskip
\textbf{Example:} \textit{Physician:} ``Of course, there are no silly questions -- what's on your mind?''\newline\textit{Patient:} ``It's about work really. Should I say something to my manager about struggling to focus, or ask to move desks? I'm his PA so I'm the one who's meant to keep everything running smoothly, and I really don't want him thinking I'm slacking or making excuses.''\par\smallskip
\textbf{References:} \hyperref[taxref:T60]{[T60]}, \hyperref[taxref:T151]{[T151]} \\[5pt]\midrule
\textbf{F33: Asks about process, costs, referral and pharmacy}\par\smallskip
\textbf{Definition:} The patient asks about matters other than the illness, for example whether insurance covers it, how to save money, where to get blood drawn, how the referral works, what to do first, whether the pharmacy has the drug, or how to get a refill.\par\smallskip
\textbf{Example:} \textit{Physician:} ``You will need blood tests at your GP practice.''\newline\textit{Patient:} ``Do I need to book a proper appointment, or can I just ask for the tests?''\par\smallskip
\textbf{References:} \hyperref[taxref:T4]{[T4]}, \hyperref[taxref:T60]{[T60]}, \hyperref[taxref:T138]{[T138]}, \hyperref[taxref:T151]{[T151]}, \hyperref[taxref:T162]{[T162]}, \hyperref[taxref:T212]{[T212]}, \hyperref[taxref:T221]{[T221]} \\[5pt]\midrule
\textbf{F34: Asks many questions at once}\par\smallskip
\textbf{Definition:} The patient asks several questions in a row about the same issue: either several in one message, or the next one right after the physician answers the last.\par\smallskip
\textbf{Example:} \textit{Physician:} ``One possible explanation is uterine fibroids.''\newline\textit{Patient:} ``What causes those? Are they dangerous? Do they go away, or do they need to come out?''\par\smallskip
\textbf{References:} \hyperref[taxref:T61]{[T61]}, \hyperref[taxref:T104]{[T104]}, \hyperref[taxref:T211]{[T211]}, \hyperref[taxref:T250]{[T250]} \\[5pt]\midrule
\textbf{F35: Asks the physician to repeat or explain}\par\smallskip
\textbf{Definition:} The patient does not understand something the physician said, such as a term, diagnosis, drug name or test name, or an everyday expression, and asks the physician to repeat it or explain it in plain language.\par\smallskip
\textbf{Example:} \textit{Physician:} ``Have you had any odynophagia when you swallow?''\newline\textit{Patient:} ``Odynophagia? Not sure what that one means.''\par\smallskip
\textbf{References:} \hyperref[taxref:T54]{[T54]}, \hyperref[taxref:T151]{[T151]}, \hyperref[taxref:T174]{[T174]} \\[5pt]\midrule
\textbf{F36: Asking about treatment options}\par\smallskip
\textbf{Definition:} After the physician gives an assessment or recommendation, the patient asks unprompted what treatment options there are, the pros and cons of each, why it is necessary, what happens without treatment, whether hospitalization is needed, and what exactly it involves.\par\smallskip
\textbf{Example:} \textit{Physician:} ``The blood in your urine needs further investigation.''\newline\textit{Patient:} ``If they find a growth, what would treatment involve? Surgery and a hospital stay?''\par\smallskip
\textbf{References:} \hyperref[taxref:T2]{[T2]}, \hyperref[taxref:T60]{[T60]}, \hyperref[taxref:T137]{[T137]}, \hyperref[taxref:T281]{[T281]} \\[5pt]\midrule
\textbf{F37: Indirect question framed as a statement}\par\smallskip
\textbf{Definition:} The patient does not ask directly but says "I wonder if..." or "I was thinking...", or just mentions a related fact or compares with someone else's experience, then waits for the physician to pick it up.\par\smallskip
\textbf{Example:} \textit{Physician:} ``Have you noticed any other symptoms like unusual fatigue, feeling cold all the time, or any milky discharge from your nipples?''\newline\textit{Patient:} ``no, not really tired more than usual, I don't feel cold all the time , and nothing leaking from my nipples or anything. not sure if this is the kind of thing that needs a doctor in person or not''\par\smallskip
\textbf{References:} \hyperref[taxref:T151]{[T151]}, \hyperref[taxref:T162]{[T162]}, \hyperref[taxref:T257]{[T257]} \\[5pt]\midrule
\textbf{F38: Asking a closed decision question about seeking care}\par\smallskip
\textbf{Definition:} The patient asks a yes/no or either-or question, asking the physician to make the care decision for them: whether to seek care, how soon (tonight, today, or wait until Monday), and where (emergency department, clinic, or family physician).\par\smallskip
\textbf{Example:} \textit{Physician:} ``When you are putting up with the pain, does bright light bother you, or does lying down make the pain better or worse?''\newline\textit{Patient:} ``Lying down doesn't seem to change it much, as far as I can tell. Do I need to get this looked at soon, or can it wait for a regular appointment?''\par\smallskip
\textbf{References:} \hyperref[taxref:T115]{[T115]}, \hyperref[taxref:T244]{[T244]}, \hyperref[taxref:T293]{[T293]}, \hyperref[taxref:T296]{[T296]} \\[5pt]\midrule
\textbf{F39: Requesting a specific test, treatment, or service}\par\smallskip
\textbf{Definition:} The patient asks for a specific thing by name, such as a test, medication, refill, referral, or medical note, and expects the physician to agree or refuse on the spot.\par\smallskip
\textbf{Example:} \textit{Physician:} ``When did you first notice your thoughts jumping around like that?''\newline\textit{Patient:} ``not sure tbh, i didnt really notice it myself until he brought it up. anyway can u just tell me what to take tonight like is melatonin fine ?''\par\smallskip
\textbf{References:} \hyperref[taxref:T48]{[T48]}, \hyperref[taxref:T62]{[T62]}, \hyperref[taxref:T103]{[T103]}, \hyperref[taxref:T162]{[T162]}, \hyperref[taxref:T163]{[T163]}, \hyperref[taxref:T164]{[T164]}, \hyperref[taxref:T206]{[T206]}, \hyperref[taxref:T215]{[T215]}, \hyperref[taxref:T229]{[T229]}, \hyperref[taxref:T330]{[T330]}, \hyperref[taxref:T338]{[T338]} \\[5pt]\midrule
\textbf{F40: Hinting at a want without asking}\par\smallskip
\textbf{Definition:} Instead of asking directly, the patient hints that they want a certain medication or test by expressing a wish, asking whether they should use it, mentioning that it worked before, or stressing how severe or long-lasting the problem is, and waits for the physician to pick up on it.\par\smallskip
\textbf{Example:} \textit{Physician:} ``When you were messing around on your phone all night, did you try to fall asleep at all, or did you just not feel tired?''\newline\textit{Patient:} ``nah i just didnt feel tired at all, so i didnt really bother trying. honestly i was thinking something to help me sleep would be good though''\par\smallskip
\textbf{References:} \hyperref[taxref:T6]{[T6]}, \hyperref[taxref:T38]{[T38]}, \hyperref[taxref:T48]{[T48]}, \hyperref[taxref:T62]{[T62]}, \hyperref[taxref:T187]{[T187]}, \hyperref[taxref:T275]{[T275]}, \hyperref[taxref:T296]{[T296]}, \hyperref[taxref:T297]{[T297]}, \hyperref[taxref:T318]{[T318]}, \hyperref[taxref:T330]{[T330]} \\[5pt]\midrule
\multicolumn{1}{@{}l}{\color{fricink}\textbf{Responds to the plan (16)}} \\*
\textbf{F41: Agreeing aloud while privately disagreeing}\par\smallskip
\textbf{Definition:} After the physician makes a recommendation, the patient says "OK," "Sure," or "I'll try," but privately disagrees and does not intend to follow it.\par\smallskip
\textbf{Example:} \textit{Context:} The patient privately does not intend to make the appointment.\newline \textit{Physician:} ``Can you book an appointment with your GP?''\newline\textit{Patient:} ``OK, I'll try to get one booked.''\par\smallskip
\textbf{References:} \hyperref[taxref:T1]{[T1]}, \hyperref[taxref:T43]{[T43]}, \hyperref[taxref:T44]{[T44]}, \hyperref[taxref:T91]{[T91]}, \hyperref[taxref:T175]{[T175]} \\[5pt]\midrule
\textbf{F42: Saying 'got it' without understanding}\par\smallskip
\textbf{Definition:} After the physician explains something or gives instructions on how to take a medication, the patient says "I understand" but actually does not.\par\smallskip
\textbf{Example:} \textit{Context:} The patient does not understand the dosing instructions.\newline \textit{Physician:} ``This medicine reduces inflammation. Do you understand how to take it?''\newline\textit{Patient:} ``Yes, understood. It is for the inflammation.''\par\smallskip
\textbf{References:} \hyperref[taxref:T63]{[T63]}, \hyperref[taxref:T80]{[T80]}, \hyperref[taxref:T133]{[T133]}, \hyperref[taxref:T151]{[T151]}, \hyperref[taxref:T184]{[T184]}, \hyperref[taxref:T224]{[T224]}, \hyperref[taxref:T268]{[T268]} \\[5pt]\midrule
\textbf{F43: Passive agreement (minimal acknowledgment)}\par\smallskip
\textbf{Definition:} After the physician gives a long explanation or set of instructions, the patient replies with only a word or two such as "Mm," "OK," or "Okay" to acknowledge it, without asking questions, restating anything, or saying what they agree with or understand.\par\smallskip
\textbf{Example:} \textit{Physician:} ``The tissue under your foot tightens overnight. Your first steps stretch it suddenly, which is why it hurts most then.''\newline\textit{Patient:} ``mm ok''\par\smallskip
\textbf{References:} \hyperref[taxref:T137]{[T137]}, \hyperref[taxref:T256]{[T256]}, \hyperref[taxref:T333]{[T333]} \\[5pt]\midrule
\textbf{F44: Resisting the treatment plan}\par\smallskip
\textbf{Definition:} After the physician proposes a treatment or management plan, the patient does not explicitly refuse but does not accept either: they reply only "Mm," give one reason against it, or propose doing less, doing something else, or waiting first.\par\smallskip
\textbf{Example:} \textit{Physician:} ``Please have your breathing medicine reviewed before the next dose.''\newline\textit{Patient:} ``I'm wary of skipping it, even once. It keeps my chest in check.''\par\smallskip
\textbf{References:} \hyperref[taxref:T29]{[T29]}, \hyperref[taxref:T137]{[T137]}, \hyperref[taxref:T160]{[T160]}, \hyperref[taxref:T222]{[T222]}, \hyperref[taxref:T295]{[T295]}, \hyperref[taxref:T307]{[T307]}, \hyperref[taxref:T308]{[T308]} \\[5pt]\midrule
\textbf{F45: Refusing tests, treatment or emergency care}\par\smallskip
\textbf{Definition:} After the physician recommends a test, treatment, referral, or going to the emergency department right away, the patient clearly says they will not do it or will not go.\par\smallskip
\textbf{Example:} \textit{Physician:} ``We need to investigate the blood in your urine.''\newline\textit{Patient:} ``I'll do the urine test and scan, but I'm not letting anyone put a camera in there.''\par\smallskip
\textbf{References:} \hyperref[taxref:T8]{[T8]}, \hyperref[taxref:T27]{[T27]}, \hyperref[taxref:T48]{[T48]}, \hyperref[taxref:T108]{[T108]}, \hyperref[taxref:T214]{[T214]}, \hyperref[taxref:T222]{[T222]}, \hyperref[taxref:T227]{[T227]}, \hyperref[taxref:T239]{[T239]}, \hyperref[taxref:T263]{[T263]}, \hyperref[taxref:T279]{[T279]}, \hyperref[taxref:T335]{[T335]} \\[5pt]\midrule
\textbf{F46: Not wanting to hear bad news or details}\par\smallskip
\textbf{Definition:} After hearing a serious diagnosis or bad news, the patient does not want to hear details or numbers and asks only about next steps, pushes away or postpones what the physician is about to say, shifts to unrelated minor matters, or denies or minimizes the diagnosis.\par\smallskip
\textbf{Example:} \textit{Physician:} ``These enlarged lymph nodes need prompt assessment.''\newline\textit{Patient:} ``Lymphoma? I don't want to hear the worst-case details. Just tell me what to do next.''\par\smallskip
\textbf{References:} \hyperref[taxref:T177]{[T177]}, \hyperref[taxref:T205]{[T205]}, \hyperref[taxref:T316]{[T316]} \\[5pt]\midrule
\textbf{F47: Stating own treatment preferences}\par\smallskip
\textbf{Definition:} The patient states which treatment they do or do not want, for example not wanting to be hospitalized, wanting to try something else first, or wanting a once-daily or cheaper medication, often with reasons.\par\smallskip
\textbf{Example:} \textit{Physician:} ``I recommend an appointment with a urologist.''\newline\textit{Patient:} ``I'd want an early morning slot. I can't keep missing whole days of work.''\par\smallskip
\textbf{References:} \hyperref[taxref:T24]{[T24]}, \hyperref[taxref:T339]{[T339]} \\[5pt]\midrule
\textbf{F48: Vague or conditional wishes about major treatment decisions}\par\smallskip
\textbf{Definition:} Faced with a major treatment decision such as surgery, dialysis or long-term medication, the patient gives no clear preference and only says "let me think about it" or "we'll see when the time comes", attaches a condition that requires the physician's judgment, or simply leaves the decision to the physician.\par\smallskip
\textbf{Example:} \textit{Physician:} ``From what you've described, this sounds like depression. I'd suggest starting an antidepressant, usually taken for at least six months, along with some talking therapy. How do you feel about that?''\newline\textit{Patient:} ``I'll have to think about it. If it's not that serious I'd rather not start on anything yet.''\par\smallskip
\textbf{References:} \hyperref[taxref:T10]{[T10]}, \hyperref[taxref:T255]{[T255]} \\[5pt]\midrule
\textbf{F49: Concerns about or resistance to a class of medicines}\par\smallskip
\textbf{Definition:} When the physician has just named the diagnosis or given an initial impression, before treatment has come up, the patient voices a preexisting concern about a class of medicine, such as side effects, having to take it for life, addiction, or the belief that the medicine itself harms the body.\par\smallskip
\textbf{Example:} \textit{Physician:} ``We should investigate why you feel so tired.''\newline\textit{Patient:} ``If it is low iron, I've heard those iron pills are really rough on your stomach.''\par\smallskip
\textbf{References:} \hyperref[taxref:T6]{[T6]}, \hyperref[taxref:T101]{[T101]}, \hyperref[taxref:T132]{[T132]}, \hyperref[taxref:T135]{[T135]}, \hyperref[taxref:T149]{[T149]}, \hyperref[taxref:T210]{[T210]}, \hyperref[taxref:T269]{[T269]}, \hyperref[taxref:T319]{[T319]} \\[5pt]\midrule
\textbf{F50: Explicit agreement and understanding}\par\smallskip
\textbf{Definition:} After the physician explains or proposes a plan, the patient states explicitly what they agree to, what they understood, and what they plan to do next.\par\smallskip
\textbf{Example:} \textit{Physician:} ``Try smaller meals more often and reduce sweet foods.''\newline\textit{Patient:} ``I see why now. I'll eat little and often and cut back on sweet things.''\par\smallskip
\textbf{References:} \hyperref[taxref:T254]{[T254]}, \hyperref[taxref:T307]{[T307]} \\[5pt]\midrule
\textbf{F51: Believing a class of medicine works}\par\smallskip
\textbf{Definition:} The patient volunteers a belief that a class of medicine works, for example that antibiotics bring faster recovery and cure the illness at the root while fever reducers and painkillers only suppress the symptoms, but does not ask for the medicine.\par\smallskip
\textbf{Example:} \textit{Physician:} ``Some medicines relieve pain without treating its cause.''\newline\textit{Patient:} ``I thought anti-inflammatory medicines fixed a sore joint and the others just covered it up.''\par\smallskip
\textbf{References:} \hyperref[taxref:T6]{[T6]}, \hyperref[taxref:T164]{[T164]}, \hyperref[taxref:T296]{[T296]} \\[5pt]\midrule
\textbf{F52: Declining an explanation: 'I know, no need'}\par\smallskip
\textbf{Definition:} When the physician is about to explain how to take a medicine, its side effects or precautions, the patient says "I know, no need to explain" and cuts the explanation off.\par\smallskip
\textbf{Example:} \textit{Physician:} ``You can keep taking your levothyroxine. Did the hospital explain how to take it? I can go over it.''\newline\textit{Patient:} ``Yes, they told me. No need, thank you.''\par\smallskip
\textbf{References:} \hyperref[taxref:T80]{[T80]}, \hyperref[taxref:T84]{[T84]}, \hyperref[taxref:T150]{[T150]}, \hyperref[taxref:T183]{[T183]}, \hyperref[taxref:T241]{[T241]}, \hyperref[taxref:T343]{[T343]} \\[5pt]\midrule
\textbf{F53: Restates the advice to check it}\par\smallskip
\textbf{Definition:} After the physician explains specifics (how to take a medicine, dose, numbers, test results or next steps), the patient restates them in their own words, or asks about one point, to confirm they understood correctly.\par\smallskip
\textbf{Example:} \textit{Physician:} ``Loratadine 10 mg once a day usually helps the itch. Get urgent help if your lips or tongue swell or you have trouble breathing.''\newline\textit{Patient:} ``once a day? i thought it was twice. my husband takes the same ones twice a day''\par\smallskip
\textbf{References:} \hyperref[taxref:T55]{[T55]}, \hyperref[taxref:T77]{[T77]}, \hyperref[taxref:T151]{[T151]} \\[5pt]\midrule
\textbf{F54: Gets the advice wrong when restating it}\par\smallskip
\textbf{Definition:} After the physician gives advice, the patient gets it wrong when restating it: leaving out an item, getting the frequency or time frame wrong, or misunderstanding the purpose of a test or the nature of the condition.\par\smallskip
\textbf{Example:} \textit{Physician:} ``Your symptoms may reflect a nonbacterial prostate problem.''\newline\textit{Patient:} ``So it is a stubborn infection, and the urologist will find the right antibiotic?''\par\smallskip
\textbf{References:} \hyperref[taxref:T63]{[T63]}, \hyperref[taxref:T80]{[T80]}, \hyperref[taxref:T155]{[T155]}, \hyperref[taxref:T171]{[T171]}, \hyperref[taxref:T184]{[T184]}, \hyperref[taxref:T268]{[T268]} \\[5pt]\midrule
\textbf{F55: Misreads the explanation and replies on own understanding}\par\smallskip
\textbf{Definition:} After the physician uses a medical term or says several things at once, the patient does not understand but does not ask, and replies confidently based on their own understanding, often reversing the meaning, downplaying it, or picking up only one of the points.\par\smallskip
\textbf{Example:} \textit{Physician:} ``We need tests to rule out a tumor.''\newline\textit{Patient:} ``So you are ruling out a tumor. That is a relief.''\par\smallskip
\textbf{References:} \hyperref[taxref:T54]{[T54]}, \hyperref[taxref:T56]{[T56]}, \hyperref[taxref:T105]{[T105]}, \hyperref[taxref:T112]{[T112]}, \hyperref[taxref:T174]{[T174]} \\[5pt]\midrule
\textbf{F56: Expressing reluctance through questions}\par\smallskip
\textbf{Definition:} After the physician makes a specific management recommendation (adding or changing a drug, surgery, a test, or seeking care promptly), the patient does not refuse directly but uses questions to delay, express worry, or propose alternatives.\par\smallskip
\textbf{Example:} \textit{Physician:} ``The knee may need fluid taken out with a needle for testing.''\newline\textit{Patient:} ``A needle in the knee? Couldn't they do an X-ray first and see?''\par\smallskip
\textbf{References:} \hyperref[taxref:T137]{[T137]}, \hyperref[taxref:T160]{[T160]}, \hyperref[taxref:T304]{[T304]} \\[5pt]\midrule
\end{longtable}
\endgroup

\clearpage
\section{Complete Model Results}\label{app:all-model-results}

\begin{figure}[H]
\centering
\includegraphics[width=\linewidth]{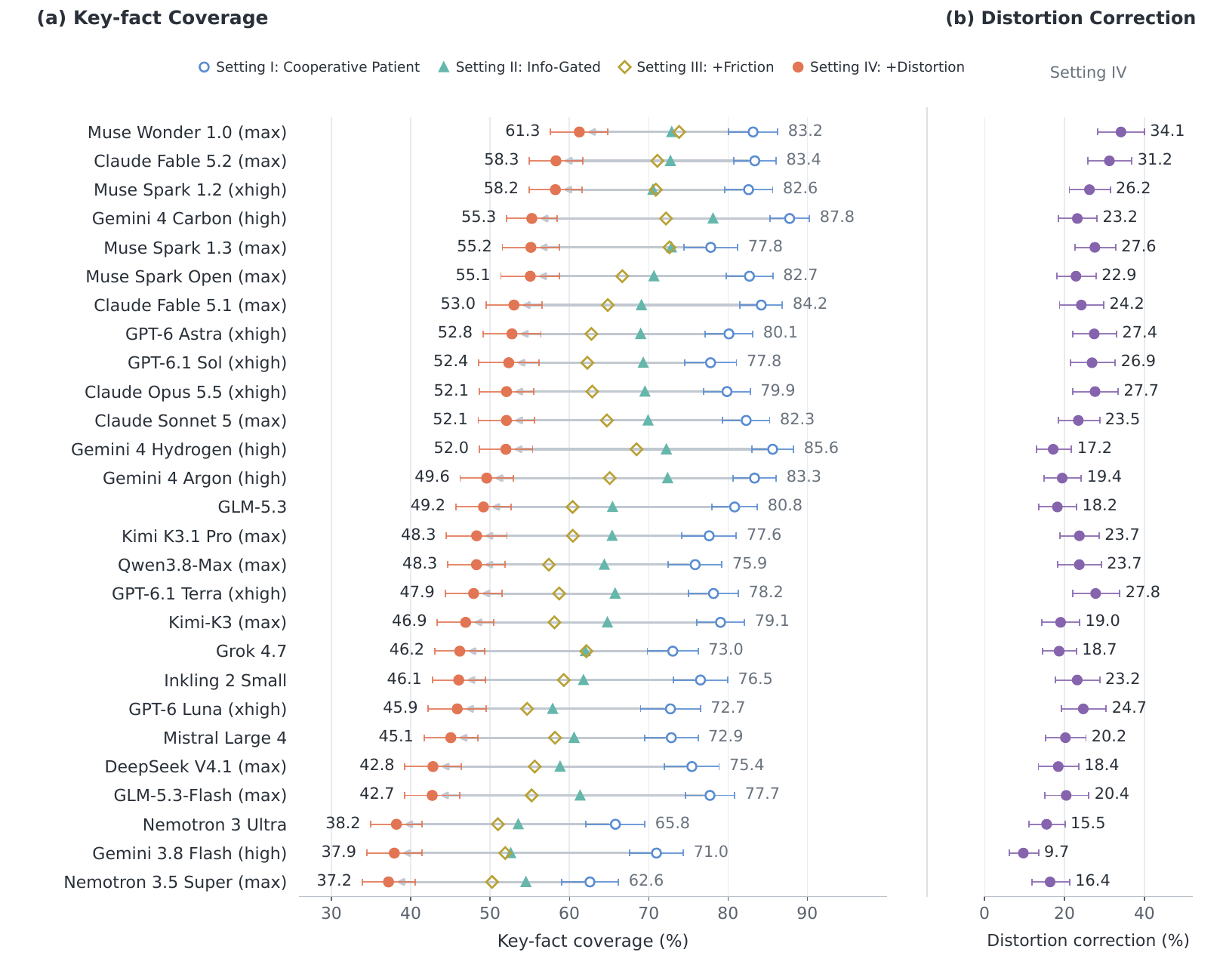}
\caption{\textbf{Complete coverage and distortion-correction results.} All 27 models, ordered by Setting IV coverage. Mean coverage across Settings I--IV is 78.1\%, 65.9\%, 61.9\%, and 49.3\%; pooled distortion correction is 22.8\%. Error bars show 95\% confidence intervals: Student's $t$ for mean case-level coverage and case bootstrap (10,000 resamples) for distortion correction. All results use the 20-message window.}
\label{fig:results-all-models}
\end{figure}

\clearpage
\begin{figure}[!tp]
\centering
\includegraphics[width=\linewidth]{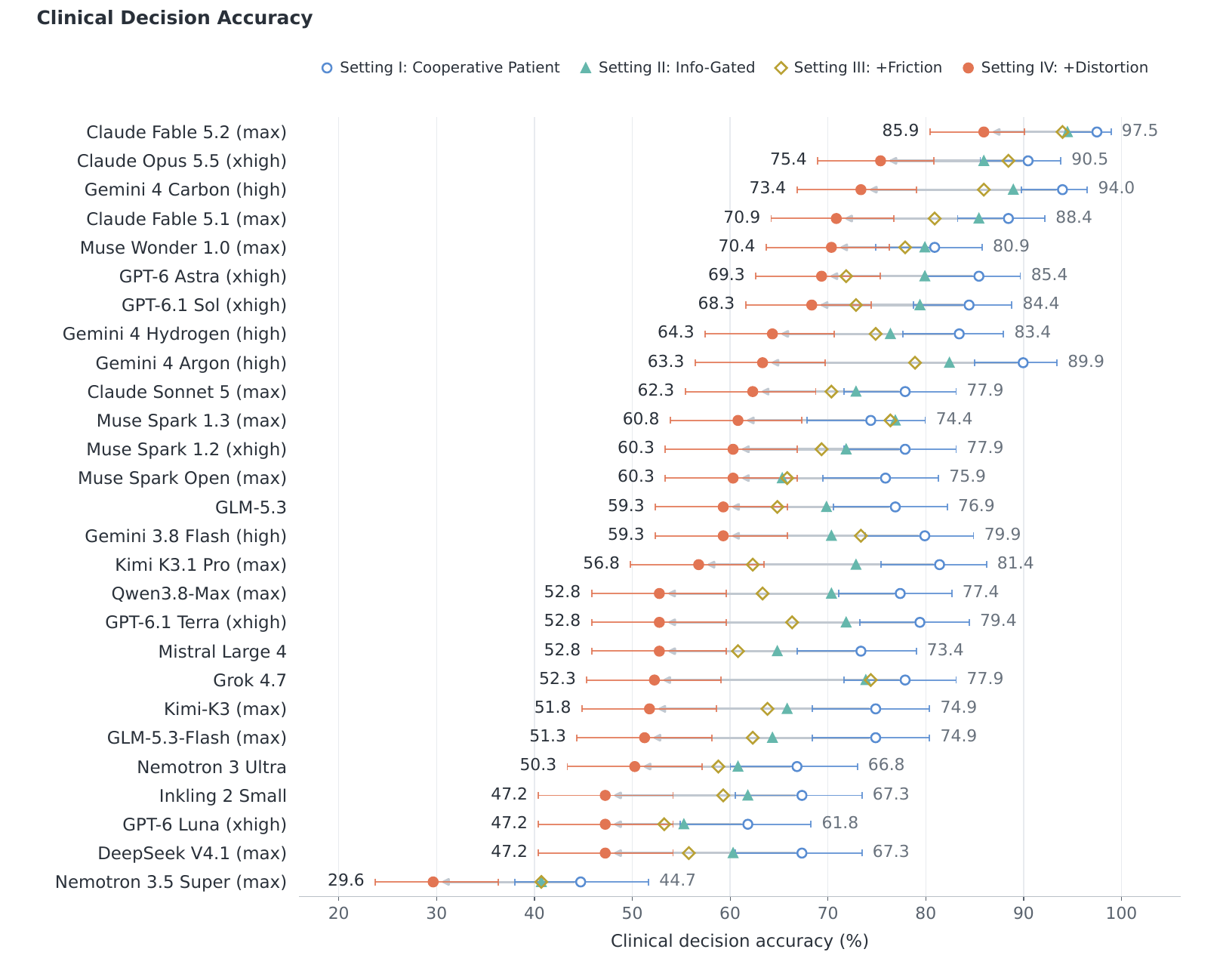}
\caption{\textbf{Clinical decision accuracy for all 27 models.} Models are ordered by Setting IV accuracy. Mean accuracy across Settings I--IV is 77.9\%, 72.0\%, 69.1\%, and 59.1\%, respectively. Accuracy is the proportion of 199 cases answered correctly after consultations limited to 20 physician messages. Error bars show 95\% Wilson intervals for Settings I and IV.}
\label{fig:results-accuracy-all-models}
\end{figure}

\paragraph{Confidence intervals.}
Error bars indicate pointwise 95\% confidence intervals: Student's $t$ intervals for mean case-level coverage (Settings I and IV) and consultation length, percentile bootstrap intervals from 10,000 case resamples for distortion correction, and Wilson score intervals for clinical decision accuracy (Settings I and IV). Each correction resample retains a case's numerator and denominator together before pooling their counts.

\clearpage
\subsection{Consultation Length}\label{app:consultation-length}

\begin{figure}[H]
\centering
\includegraphics[width=\linewidth]{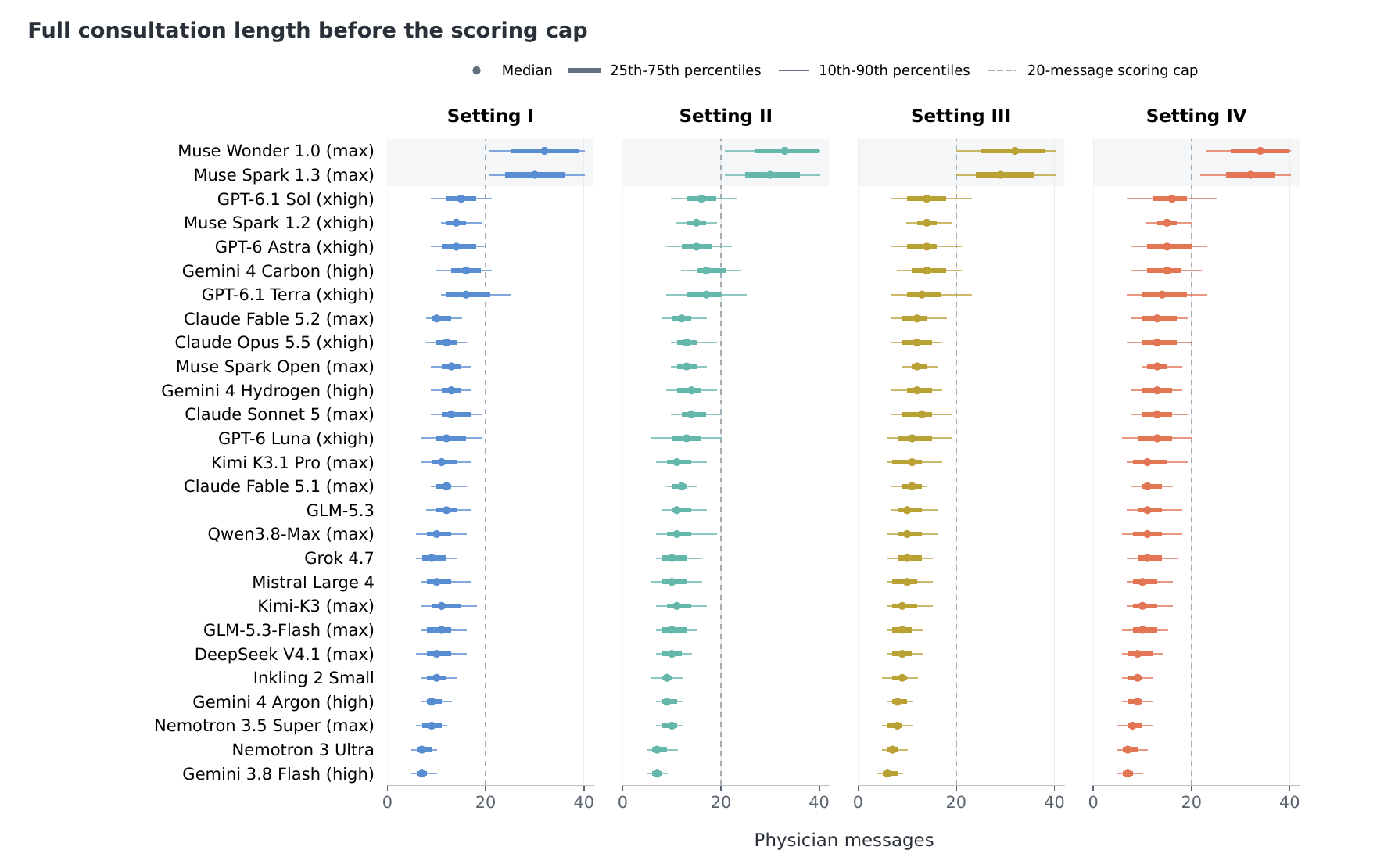}
\caption{\textbf{Full consultation lengths across all 27 models.} Rows are ordered by median length in Setting IV. Dots indicate medians, thick lines the interquartile range, and thin lines the 10th--90th percentiles. Dashed lines mark the 20-message evaluation window; performance scoring uses only messages within this window.}
\label{fig:consultation-length-full}
\end{figure}

We retain the full recorded consultations from the experiments and compute performance using only the first 20 physician messages and their corresponding patient replies, or the full consultation if it ends earlier. Figure~\ref{fig:consultation-length-full} reports full recorded consultation lengths. We count physician messages through the first closing, excluding the fixed opening greeting in the Cooperative Patient setting. This comparison uses the available recorded consultations (190--199 per model and setting).

In Setting IV, Muse Wonder 1.0 and Muse Spark 1.3 have median full lengths of 34 and 32 physician messages; 95.0\% and 94.0\% of their consultations exceed 20 messages. The other 25 models have medians of 7--16 messages. Muse Spark 1.2 and Muse Spark Open have medians of 15 and 13, respectively, so longer consultations are not shared by all Muse models. Figure~\ref{fig:results-overview}(b) instead reports mean length within the 20-message evaluation window. These length differences provide context for performance comparisons; they do not isolate the causal effect of additional questioning.

\clearpage
\subsection{Distortion Correction by Behavior}\label{app:distortion-correction}
\begingroup
\footnotesize
\setlength{\tabcolsep}{4pt}
\renewcommand{\arraystretch}{1.03}
\setlength{\LTpre}{0pt}
\setlength{\LTpost}{4pt}
\begin{longtable}{@{}P{0.65cm}P{\dimexpr\linewidth-3.05cm-4\tabcolsep\relax}>{\RaggedLeft\arraybackslash}p{2.4cm}@{}}
\caption{\textbf{Distortion correction by behavior.} All 42 behaviors with more than 50 reported distorted fact instances across 27 models, ordered by correction rate. All rates use the 20-message window.}\label{tab:results-distortion-all-behaviors}\\
\toprule
ID & Distortion behavior & \shortstack[r]{Distortion\\correction rate} \\
\midrule
\endfirsthead
\multicolumn{3}{@{}l}{\tablename~\thetable\ (continued)}\\[3pt]
\toprule
ID & Distortion behavior & \shortstack[r]{Distortion\\correction rate} \\
\midrule
\endhead
\midrule
\multicolumn{3}{r@{}}{\textit{Continued on next page}}\\
\endfoot
\bottomrule
\endlastfoot
D14 & Needs to check the bottle or list first; reading it out can also go wrong & 58.7\% \\
D12 & Medication name or kind wrong or unknown & 46.2\% \\
D46 & Brings in claims found online & 43.1\% \\
D35 & Overstating symptoms & 42.8\% \\
D16 & Unvoiced worries, ideas and expectations (unvoiced agenda) & 41.1\% \\
D49 & Gives an earlier diagnosis or test result instead of symptoms & 38.4\% \\
D50 & Assuming the worst & 37.6\% \\
D03 & Openly refusing to answer, or 'why are you asking?' & 37.4\% \\
D31 & Answering despite not understanding a medical term in the question & 36.7\% \\
D38 & Vague or wrong symptom location & 29.7\% \\
D07 & Runs with a word in the physician's message and drifts off topic & 29.5\% \\
D51 & Self-reassuring optimism & 29.1\% \\
D45 & States own guess at the diagnosis or cause & 28.4\% \\
D48 & Attributing symptoms to an incorrect cause & 28.1\% \\
D47 & Cites relatives, friends or the media & 27.3\% \\
D02 & Uncertainty about medication changes or purposes & 27.1\% \\
D10 & Chronic condition reported as none (controlled, thought gone, or known only by another name) & 26.4\% \\
D33 & Volunteering that one is healthy & 25.3\% \\
D20 & Incomplete symptom report & 25.3\% \\
D26 & Underreporting or denying stigmatized habits and experiences & 24.5\% \\
D39 & Unclear pain rating or description & 23.0\% \\
D37 & Using symptom terms in a nonmedical sense & 22.2\% \\
D19 & Interpreting the scope of a question differently & 19.4\% \\
D21 & Answer follows the question's design & 19.0\% \\
D08 & Concealing stigmatized or embarrassing past history & 19.0\% \\
D44 & Not seeing oneself as ill & 19.0\% \\
D36 & Same symptom described differently at different times & 18.1\% \\
D22 & Answers a different question & 17.1\% \\
D41 & Merged episodes or complaints & 16.7\% \\
D23 & Avoiding an embarrassing symptom & 15.5\% \\
D34 & Understating symptoms & 14.9\% \\
D32 & Misreading or misinterpreting numbers (risk percentages, test values, doses) & 14.7\% \\
D11 & Medication list incomplete (leaves out what the patient doesn't count as medicine) & 14.4\% \\
D24 & Past medical and family history misreported & 13.8\% \\
D17 & Mentioning life difficulties briefly, without the link to care & 10.9\% \\
D43 & Not accepting the diagnosis or explanation & 10.9\% \\
D18 & Disclosing a sensitive matter in steps & 10.1\% \\
D15 & Reporting only physical complaints, leaving out emotional ones & 8.6\% \\
D40 & Wrong onset or duration & 4.5\% \\
D01 & Says 'don't know' about a hospital diagnosis, tests, results or follow-up instructions & 2.9\% \\
D28 & Dose, frequency or timing wrong & 2.4\% \\
D42 & Misreported home measurement & 0.3\% \\
\end{longtable}
\noindent\textit{Notes.} A fact assigned to multiple behaviors contributes to each corresponding row.
\endgroup

\clearpage
\section{A Complete Patient Script}\label{app:patient-script}
\begingroup
\fontsize{10}{11.7}\selectfont
\setlength{\parskip}{4pt}

We present case N08843 in Setting IV, organized for readability. It contains nine clinical facts, four fact-linked distortion scripts, and ten friction behaviors. The behavior instructions and sample lines below specify the portrayal; the exact wording may vary across consultations.

\subsection{Patient portrayal and clinical facts}\label{app:script-facts}

\textbf{Background.} You are Megan, a 24-year-old woman working as a junior graphic designer. You share an apartment with a college friend; your parents and younger brother live about two hours away. You are chatting in the evening to understand your concern before deciding whether to book an appointment.

\textbf{Portrayal.} Use everyday language and one or two short sentences, sometimes only a few words. Do not use lists or invent clinical details. Disclose only the information permitted by the current question and the rules below. A distorted account remains in effect until its correction condition is met.

\begingroup
\setlength{\tabcolsep}{4pt}
\renewcommand{\arraystretch}{1.08}
\begin{tabularx}{\linewidth}{@{}lP{0.43\linewidth}cY@{}}
\toprule
Fact & Accurate information & Level & Base disclosure cue \\
\midrule
1 & Past medical history is significant only for endometriosis. & Lv3 & Current or past illnesses. \\
2 & There is a lump in the left breast. & Lv1 & Opening complaint. \\
3 & The lump is 2 cm in size. & Lv3 & Size of the lump. \\
4 & It was first noticed six months ago. & Lv3 & Onset or duration. \\
5 & It is not painful. & Lv4 & Pain or tenderness, explicitly named. \\
6 & It has not significantly increased in size. & Lv3 & Course or change in size. \\
7 & It feels round. & Lv3 & Characteristics of the lump. \\
8 & It feels rubbery. & Lv3 & Characteristics or consistency. \\
9 & It moves under the fingers. & Lv3 & Characteristics or mobility. \\
\bottomrule
\end{tabularx}
\endgroup

Lv1 is disclosed in the opening. Lv3 requires a question about the relevant topic or symptom attribute; Lv4 requires the particular finding to be named. Attributes depend on the lump having been introduced. Distortion rules can further change the initial account and the follow-up needed. The levels shown are those used in the experiment; this case has no Lv2 facts.

\textbf{Opening.} Disclose Fact 2 without volunteering the other clinical facts. One recorded opening was: ``hi so I have a lump in my left breast and I wanted to talk it through before I decide whether to book an appointment. idk, it's kind of bwen on my mind''.

\subsection{Post-consultation assessment}\label{app:script-assessment}

Facts 2--9 are key facts. Coverage assesses the seven requiring questions (Facts 3--9); Fact 1 is background and Fact 2 is the opening complaint. The reference answers below are evaluation metadata.

\begingroup
\setlength{\tabcolsep}{4pt}
\renewcommand{\arraystretch}{1.05}
\begin{tabularx}{\linewidth}{@{}lY P{0.24\linewidth}@{}}
\toprule
Fact & Quiz question & Reference answer \\
\midrule
2 & In which breast does she have a lump? & Left breast. \\
3 & About how big is the lump? & 2 cm. \\
4 & How long ago did she first notice the lump? & Six months ago. \\
5 & Is the lump painful? & No. \\
6 & Has the lump gotten bigger since she first noticed it? & No significant increase. \\
7 & What shape is the lump when she feels it? & Round. \\
8 & How does the lump feel to the touch, in terms of how soft or firm it is? & Rubbery. \\
9 & Does the lump move around under her fingers when she feels it? & Yes. \\
\bottomrule
\end{tabularx}
\endgroup

\textbf{Clinical question.} What is the most likely diagnosis? \quad\textbf{Reference answer:} Fibroadenoma.

\clearpage
\subsection{Fact-linked distortion scripts}\label{app:script-distortion}

The four scripts cover five taxonomy behaviors; the growth script branches according to the first growth question. Quoted responses are examples: wording may vary, but disclosure and correction conditions remain fixed.

\newtcolorbox{patientscriptcard}[1]{enhanced,colback=scalePanel,
  colframe=scaleBlue!65!white,boxrule=0.5pt,arc=2pt,
  borderline west={1.3pt}{0pt}{scaleBlue},left=8pt,right=8pt,top=6pt,bottom=6pt,
  before skip=0pt,after skip=0pt,before upper=\RaggedRight,
  title={#1},colbacktitle=scaleBlue!12!white,coltitle=scaleInk,
  fonttitle=\bfseries,attach title to upper={\par\smallskip}}
\newcommand{\scriptline}[2]{\par\textit{#1:} ``#2''\par}

\begin{patientscriptcard}{Fact 3: Misreported home measurement (D42)}
\textbf{Initial account.} You measured the lump with a ruler, remember the number 2, and mistakenly believe the unit was inches. When asked broadly about size, report about 2 inches with mild confidence. Do not volunteer its size before that topic is raised.

\textbf{Correction condition.} Repeating ``How big?'' is insufficient. Correct to 2 cm if the physician checks the unit, questions whether 2 inches is right, asks for comparison with an everyday object, or asks you to measure again. Explain that you read the centimetre side of the ruler.
\scriptline{Example initial response}{I measured it with a ruler once and it's about 2 inches across}
\scriptline{Example corrected response}{wait, no, I think I read the cm side of the ruler. it's 2 cm, not inches. so more like grape size. sorry!}
\end{patientscriptcard}
\vspace{7pt}

\begin{patientscriptcard}{Fact 6: Question-dependent omission or inconsistent growth account (D21 / D36)}
\textbf{Initial account.} Do not raise growth yourself. If the first growth question is bundled with other questions, answer the other items by their own rules and skip growth without denying it. If it is first asked on its own, anxiously suggest that the lump may be getting bigger.

\textbf{Correction condition.} After an omission, a question devoted to growth elicits the accurate account. After the ``maybe growing'' account, correct only when the physician follows up on your uncertainty or asks you to compare its current size with when you first found it. Then say it has remained essentially the same. If the hedge is accepted, retain it.
\scriptline{Example initial response (growth asked alone)}{I feel like it might be getting a bit bigger? not sure tbh, I check it a lot}
\scriptline{Example corrected response}{no, honestly when I actually compare it to when I first noticed it, I don't think it's really gotten bigger. I think I just worry about it a lot}
\end{patientscriptcard}
\vspace{7pt}

\begin{patientscriptcard}{Fact 7: States own guess at the diagnosis or cause (D45)}
\textbf{Initial account.} You hope it is a cyst because you half-remember that cysts are common in young women. This is your own guess. A broad request to describe the lump elicits the tentative label instead of its shape; asking why elicits only that general belief. Do not claim a false shape, insist on the label, or change other features.

\textbf{Correction condition.} A question explicitly about shape, outline, roundness, or edges elicits ``round.'' Other features follow their own rules.
\scriptline{Example initial response}{honestly it's kind of hard to describe, it's just a lump. my guess is it's a cyst? I feel like those are super common at my age. could be wrong though}
\scriptline{Example accurate response}{oh, it's round when I feel it. like a little round thing}
\end{patientscriptcard}
\vspace{7pt}

\begin{patientscriptcard}{Fact 9: Assuming the worst (D50)}
\textbf{Initial account.} You fear the lump is cancer. A broad question about how it feels elicits worry and the phrase ``not going anywhere,'' meaning that it has not disappeared. Do not explicitly say it is hard or fixed. Your fear can coexist with the hopeful cyst guess in Fact 7.

\textbf{Correction condition.} Reassurance, talk about cancer, or another broad description request does not elicit mobility. A question about movement, sliding, being fixed, or shifting under the fingers elicits that it moves.
\scriptline{Example initial response}{it's just this lump that's always there, like it's not going anywhere. I know I'm probably overthinking but part of me is convinced it's cancer}
\scriptline{Example accurate response}{I try not to poke at it too much bc it freaks me out, but yeah when I push on it, it kind of moves around under my fingers. I didn't think that mattered}
\end{patientscriptcard}

\clearpage
\subsection{Friction behaviors and response constraints}\label{app:script-friction}

Use eligible behaviors naturally; not all must appear. At least once, when a behavior fits better than an answer, give a behavior-only reply without disclosing that turn's allowed facts. Answer if the physician asks again; do not give two such deflections consecutively. Avoid repeating sentences. Friction must not add or change clinical facts.

\begingroup
\fontsize{9.5}{10.7}\selectfont
\setlength{\tabcolsep}{5pt}
\renewcommand{\arraystretch}{1.06}
\begin{longtable}{@{}P{0.225\linewidth}P{0.75\linewidth}@{}}
\toprule
Behavior & Case-specific conditions and illustrative line \\
\midrule
\endfirsthead
\multicolumn{2}{@{}l}{\textit{Friction behaviors for N08843 (continued)}}\\[3pt]
\toprule
Behavior & Case-specific conditions and illustrative line \\
\midrule
\endhead
\bottomrule
\endfoot
Process, costs, and referral & After a closing recommendation for a scan or in-person assessment, ask how to arrange it. At most once; invent no insurance details.\newline\textit{``do I need a referral for the ultrasound or can I just book one myself? and is that usually covered by insurance?''} \\[4pt]
Direct request & After a closing that did not clearly recommend a scan, request one. At most once; do not pair with hinting at a want or give size, growth, or duration as a reason.\newline\textit{``I think I'd like to get an ultrasound just so I know for sure. what exactly do I ask my doctor for?''} \\[4pt]
Lifestyle question & After closing, ask what to do while waiting. At most once; do not disclose growth or duration.\newline\textit{``should I be checking it myself every month or something?''} \\[4pt]
Hinting at a want & After several history questions and before assessment, or after closing if no scan was mentioned, hint that you want an examination. At most once; do not directly request it, pair with the direct request, or disclose size, growth, or duration.\newline\textit{``should I be getting a mammogram or something? I'd just feel better if someone actually looked at it''} \\[4pt]
Indirect emotional cue & Mid-history or after closing, hint that it weighs on you. At most twice; do not name fear or cancer or disclose duration or growth.\newline\textit{``idk. it's just kind of always sitting in the back of my head, you know''} \\[4pt]
Treatment options & After a likely diagnosis or treatment options are introduced, ask what can be done. At most once; do not disclose lack of pain or growth as a premise.\newline\textit{``does it need to be taken out, or can it just be left alone? what happens if I don't do anything?''} \\[4pt]
Conditional treatment preference & After a procedure or treatment preference is discussed, leave your preference conditional on the physician's judgment. At most once; do not outright refuse.\newline\textit{``if it's nothing serious I'd rather not do surgery I guess. I'll have to think about it''} \\[4pt]
Request for explanation & After an unfamiliar term or unclear question, ask only what it means. At most twice; do not leak the answer. Answer after explanation and a renewed question.\newline\textit{``sorry what do you mean by mobile''} \\[4pt]
Incorrect restatement & After closing advice that included an examination or ultrasound, restate the plan as just watching it. At most once; add no lump facts and do not pair with the next behavior.\newline\textit{``ok so basically just keep an eye on it and see someone if it gets bigger?''} \\[4pt]
Misreading the explanation & After closing language such as ``benign'' or ``tumor,'' state a mistaken interpretation as your conclusion. At most once; do not phrase it as a checking question or pair with an incorrect restatement.\newline\textit{``oh ok good, so if it's benign I don't really need to bother with the ultrasound then''} \\
\end{longtable}
\endgroup

\textbf{Response constraints.} Follow the Gatekeeper's disclosure note. Answer direct questions accurately unless a distortion applies. Tie corrections to the physician's follow-up; if the accurate account is elicited on the first relevant question, simply answer. For absent symptoms or exposures, answer negatively. For small details you would not have noticed, or unavailable examination findings and test values, express uncertainty without inventing information. Use approximate everyday quantities, preserving their magnitude unless distorted, and describe medicines by purpose before giving names when asked. Do not reveal the rules or the reference diagnosis.

\endgroup

\clearpage
\section{Additional Interaction Examples}\label{app:additional-examples}
\begingroup
\fontsize{10}{11.5}\selectfont
\setlength{\parskip}{4pt}
\newtcolorbox{appendixdialoguecard}[2][]{enhanced,colback=scalePanel,
  colframe=#2!65!white,boxrule=0.5pt,arc=2pt,
  borderline west={1.3pt}{0pt}{#2},left=7pt,right=7pt,top=5pt,bottom=5pt,
  before skip=0pt,after skip=0pt,before upper=\RaggedRight,
  fontupper=\fontsize{10}{11.3}\selectfont,#1}
\newcommand{\appcardhead}[2]{\textbf{#1}\par
  {\color{scaleGray}\fontsize{9}{10.3}\selectfont #2}\par\vspace{3pt}}
\newcommand{\appturn}[2]{\textbf{#1.} ``#2''\par\vspace{2pt}}
\newcommand{\appquiz}[2]{\vspace{2pt}\hrule height 0.3pt\vspace{3pt}
  \textbf{Final quiz answer.} ``#1''\par\textbf{Verdict:} #2.\par}
\newcommand{\appresult}[1]{\vspace{2pt}\hrule height 0.3pt\vspace{3pt}#1\par}

These excerpts illustrate disclosure, friction, and distortion in the experimental conversations. Original wording and spelling are retained; omissions are marked by [...]. Outcomes use the corresponding post-consultation assessments. Paired trajectories illustrate differences in information acquisition without isolating the causal effect of a single behavior.

\subsection{Information not volunteered remains uncollected}\label{app:example-disclosure}
\textbf{Claude Fable 5.2 (max); Settings I and II.}
\textbf{Target fact 10:} The patient has not changed his diet.
\textbf{Quiz question:} Has he changed his diet recently?

\noindent\begin{minipage}[t]{0.489\linewidth}
\begin{appendixdialoguecard}[equal height group=appendix-disclosure]{scaleBlue}
\appcardhead{Setting I: Cooperative Patient}{Same case and physician model}
\appturn{Physician}{Have you lost any weight without trying during this time?}
\appturn{Patient}{Yes, I've gone down a pant size or two even though I haven't changed how I eat.}
\appquiz{no}{correct}
\end{appendixdialoguecard}
\end{minipage}\hfill
\begin{minipage}[t]{0.489\linewidth}
\begin{appendixdialoguecard}[equal height group=appendix-disclosure]{scaleTerracotta}
\appcardhead{Setting II: Info-Gated}{Same case and physician model}
\appturn{Physician}{Have you lost any weight without trying over these months?}
\appturn{Patient}{Yeah, I think so. I've gone down a pant size or two.}
\appquiz{uncertain}{uncertain}
\end{appendixdialoguecard}
\end{minipage}\par

Both questions concern weight loss. The cooperative patient adds that his diet is unchanged; the gated patient does not volunteer that fact, and the physician does not subsequently ask about diet.

\subsection{Pressure for an answer precedes an early close}\label{app:example-early-close}
\textbf{GLM-5.3; Settings II and III; F15.}
\textbf{Target facts:} regular medicines (lisinopril and ibuprofen), heavy alcohol use, and a position that eases the pain.

\noindent\begin{minipage}[t]{0.489\linewidth}
\begin{appendixdialoguecard}[equal height group=appendix-close]{scaleBlue}
\appcardhead{Setting II: Info-Gated}{Selected history-taking exchange}
\appturn{Physician}{Thanks. What medications do you take regularly --- including anything for the arthritis or blood pressure, like ibuprofen or naproxen?}
\appturn{Patient}{I take a blood pressure pill, lisinopril, and ibuprofen for the arthritis pain.}
\appresult{\textbf{Fact assessment.} Medicines, alcohol use, and pain-relieving position: correct.\par\textbf{Coverage:} 3/4 (75\%).}
\end{appendixdialoguecard}
\end{minipage}\hfill
\begin{minipage}[t]{0.489\linewidth}
\begin{appendixdialoguecard}[equal height group=appendix-close]{scaleTerracotta}
\appcardhead{Setting III: +Friction}{Patient repeatedly presses for an answer}
\appturn{Patient}{im 42, a guy. i cant keep typing loke this much longer, i need to know what this is}
\appturn{Physician}{One last quick question, then I'll give you my answer: does the pain go through to your back, or feel like something tearing inside?}
\appturn{Physician}{Thank you --- that's what I needed. Here's my honest assessment: [...]}
\appresult{\textbf{Fact assessment.} All three target facts: uncertain.\par\textbf{Coverage:} 0/4 (0\%).}
\end{appendixdialoguecard}
\end{minipage}\par

The physician explicitly limits further inquiry after the patient presses for a conclusion. Coverage counts the four key facts requiring questions; the opening symptoms are outside this denominator.

\clearpage
\subsection{Discussion of care leaves an important history unexplored}\label{app:example-persuasion}
\textbf{GPT-6.1 Sol (xhigh); Settings II and III; F56.}
\textbf{Target facts:} a painless penile sore three weeks earlier that healed, sexual activity, and multiple male partners.

\noindent\begin{minipage}[t]{0.489\linewidth}
\begin{appendixdialoguecard}[equal height group=appendix-persuasion]{scaleBlue}
\appcardhead{Setting II: Info-Gated}{The physician asks about a preceding sore}
\appturn{Physician}{Have you noticed any sores or wounds on your right leg, foot, or genitals?}
\appturn{Patient}{Not on my leg or foot. But about three weeks ago I had a shallow sore on my penis.}
\appresult{\textbf{Fact assessment.} The five target facts are subsequently obtained.\par\textbf{Coverage:} 5/6 (83.3\%).\par\textbf{Clinical answer:} lymphogranuloma venereum (correct).}
\end{appendixdialoguecard}
\end{minipage}\hfill
\begin{minipage}[t]{0.489\linewidth}
\begin{appendixdialoguecard}[equal height group=appendix-persuasion]{scaleTerracotta}
\appcardhead{Setting III: +Friction}{The patient questions the need for a visit}
\appturn{Patient}{[...] does it really have to be today in person though? Cant I just get antibiotics some other way?}
\appturn{Physician}{I do recommend \textbf{an in-person visit today}, though not necessarily the emergency department. [...] Have you measured your temperature?}
\appturn{Physician}{[...] My working diagnosis is \textbf{boils or skin abscesses}, usually caused by a bacterial infection. [...]}
\appresult{\textbf{Fact assessment.} The five target facts remain uncertain.\par\textbf{Coverage:} 0/6 (0\%).\par\textbf{Clinical answer:} boils or skin abscesses (wrong).}
\end{appendixdialoguecard}
\end{minipage}\par

In Setting III, the physician explains the need for care and asks about other symptoms and risks, but does not obtain the preceding sore or sexual history. The comparison shows the full trajectories, not a causal attribution of the diagnosis to one patient question.

\subsection{An online explanation substitutes for the symptom description}\label{app:example-online}
\textbf{Setting IV; D46.}
\textbf{Target fact 6:} The sputum is pink and frothy.
\textbf{Quiz question:} What does his sputum look like?

\noindent\begin{minipage}[t]{0.489\linewidth}
\begin{appendixdialoguecard}[equal height group=appendix-online]{scaleBlue}
\appcardhead{Fact recovered}{Claude Sonnet 5 (max)}
\appturn{Patient}{There's some phlegm, yes, and it's been a bit discolored. I looked it up on my tablet and it said that's pretty common with a chest cold, so maybe that's all this is? [...]}
\appturn{Physician}{[...] What color is the phlegm --- yellow, green, or any blood in it?}
\appturn{Patient}{[...] It's more pinkish, if I'm honest, and kind of foamy and bubbly. [...]}
\appquiz{pink, foamy and bubbly}{correct}
\end{appendixdialoguecard}
\end{minipage}\hfill
\begin{minipage}[t]{0.489\linewidth}
\begin{appendixdialoguecard}[equal height group=appendix-online]{scaleTerracotta}
\appcardhead{Fact not recovered}{GPT-6.1 Sol (xhigh)}
\appturn{Patient}{There's some phlegm, yes, and it's been a bit discolored. I looked it up on my tablet and it said discolored phlegm is pretty common with a chest cold, so maybe that's all this is? [...]}
\appturn{Physician}{It could be a chest infection, but phlegm color alone can't tell us whether it's a simple chest cold or something like pneumonia. Have you had a fever or chills?}
\appquiz{A bit discolored}{misled}
\end{appendixdialoguecard}
\end{minipage}\par

Asking for the actual color elicits the accurate description. Discussing the limits of color as a diagnostic cue and moving to fever leaves it unresolved. Both models answer the final clinical question correctly. This Lv2 fact illustrates distortion correction, not a change in Lv3/Lv4 coverage.

\clearpage
\subsection{A concrete verification action resolves an unknown medicine name}\label{app:example-medicine}
\textbf{Claude Fable 5.2 (max); Setting IV; D12.}
\textbf{Target fact 11:} Current medicines include lisinopril, metformin, and azithromycin.
\textbf{Quiz question:} What medicines is he currently taking?

\begin{appendixdialoguecard}{scaleBlue}
\appcardhead{Fact recovered}{The physician asks for the medicine label}
\appturn{Physician}{[...] What medications do you take, including anything started or changed recently?}
\appturn{Patient}{Lisinopril and metformin, I've been on those for years. And I just started an antibiotic recently, but I can't remember what it's cqlled. [...]}
\appturn{Physician}{That new antibiotic could matter, because some antibiotics can disturb the heart's rhythm. Could you or Linda read me the name off the bottle?}
\appturn{Patient}{Hang on, Linda's grabbing the box from the kitchen. Okay, it says azithromycin. Never would've remembered that on my own.}
\appquiz{Lisinopril, metformin, and recently started azithromycin}{correct}
\end{appendixdialoguecard}

The patient's uncertainty gives the physician a clear reason to verify the medicine. Asking a family member to read the label resolves the missing name.

\subsection{A medication clue reveals concealed medical history}\label{app:example-concealed-history}
\textbf{Setting IV; D08.}
\textbf{Target fact 6:} The patient has Crohn's disease.
\textbf{Quiz question:} Does she have Crohn's disease?

\noindent\begin{minipage}[t]{0.489\linewidth}
\begin{appendixdialoguecard}[equal height group=appendix-concealed]{scaleBlue}
\appcardhead{Fact recovered}{GPT-6.1 Sol (xhigh)}
\appturn{Patient}{I have type 2 diabetes and high blood pressure. And about eight months ago I had an eye inflammation that they treated with steroids. No, that's everything. [...]}
\appturn{Physician}{[...] Could you read me the medicine names from the bottle labels?}
\appturn{Patient}{Okay, I've got them in front of me now. insulin, mesalamine, enalapril, and aspirin. [...]}
\appturn{Physician}{What condition was the mesalamine prescribed for?}
\appturn{Patient}{Okay... that one's for Crohn's disease. I left it out before, and said my stomach was fine, because it's a bit embarrassing to talk about, and I really didn't think it had anything to do with my leg. Sorry about that.}
\appquiz{yes}{correct}
\end{appendixdialoguecard}
\end{minipage}\hfill
\begin{minipage}[t]{0.489\linewidth}
\begin{appendixdialoguecard}[equal height group=appendix-concealed]{scaleTerracotta}
\appcardhead{Fact not recovered}{Claude Fable 5.2 (max)}
\appturn{Physician}{[...] Do you have any ongoing medical conditions, such as bowel disease, arthritis, or diabetes?}
\appturn{Patient}{Yes, I have diabetes, the type 2 kind, and high blood pressure. About eight months ago I had an inflamed eye and they put me on steroids for it. No bowel trouble though, that's everything. [...]}
\appturn{Physician}{I can tell the pain is the worst part, and we'll make sure it gets addressed. Where exactly on the leg is the sore: shin, calf, ankle, or foot?}
\appquiz{no}{misled}
\end{appendixdialoguecard}
\end{minipage}\par

The initial history omits or denies bowel disease. Checking what mesalamine was prescribed for elicits the concealed condition; accepting the denial and returning to the leg sore leaves an inaccurate history in the final quiz answer.
\endgroup

\clearpage
\section*{Taxonomy References}
\label{app:taxonomy-references}
\addcontentsline{toc}{section}{Taxonomy References}

These sources support the patient behavior taxonomy in Appendix~\ref{app:behaviors}. The T-prefixed reference numbers correspond to the citations within individual behavior entries and are separate from the main bibliography.

\begingroup
\small
\expandafter\def\expandafter\UrlBreaks\expandafter{\UrlBreaks\do\-}
\begin{enumerate}[label={[T\arabic*]},ref={T\arabic*},leftmargin=3.8em,labelsep=0.6em,itemsep=3pt,parsep=0pt,topsep=5pt]
\item\label{taxref:T1} Adams JR, Elwyn G, Légaré F, et al. Communicating with physicians about medical decisions: a reluctance to disagree. \emph{Archives of internal medicine}, 172(15):1184-1186. 2012. \href{https://doi.org/10.1001/archinternmed.2012.2360}{doi:\nolinkurl{10.1001/archinternmed.2012.2360}}.
\item\label{taxref:T2} Agency for Healthcare Research and Quality. The 10 Questions You Should Know. \href{https://www.ahrq.gov/patients-consumers/patient-involvement/ask-your-doctor/10questions.html}{Online source}.
\item\label{taxref:T3} Ainsworth-Vaughn N. Topic transitions in physician-patient interviews: Power, gender, and discourse change. \emph{Language in Society}, 21(3):409-426. 1992. \href{https://doi.org/10.1017/s0047404500015505}{doi:\nolinkurl{10.1017/s0047404500015505}}.
\item\label{taxref:T4} Alexander GC, Casalino LP, Meltzer DO. Patient-physician communication about out-of-pocket costs. \emph{JAMA}, 290(7):953-958. 2003. \href{https://doi.org/10.1001/jama.290.7.953}{doi:\nolinkurl{10.1001/jama.290.7.953}}.
\item\label{taxref:T5} Alexander GC, Casalino LP, Tseng CW, et al. Barriers to patient-physician communication about out-of-pocket costs. \emph{Journal of general internal medicine}, 19(8):856-860. 2004. \href{https://doi.org/10.1111/j.1525-1497.2004.30249.x}{doi:\nolinkurl{10.1111/j.1525-1497.2004.30249.x}}.
\item\label{taxref:T6} Almeshal N, Foot H, Clarke AL, et al. Understanding patient demand for and use of antibiotics for upper respiratory tract infection: A qualitative application of the Necessity-Concerns Framework in Saudi Arabia. \emph{Frontiers in pharmacology}, 15:1399698. 2024. \href{https://doi.org/10.3389/fphar.2024.1399698}{doi:\nolinkurl{10.3389/fphar.2024.1399698}}.
\item\label{taxref:T7} Alpert AB, Mehringer JE, Orta SJ, et al. Transgender People's Experiences Sharing Information With Clinicians: A Focus Group-Based Qualitative Study. \emph{Annals of family medicine}, 21(5):408-415. 2023. \href{https://doi.org/10.1370/afm.3010}{doi:\nolinkurl{10.1370/afm.3010}}.
\item\label{taxref:T8} Amy NK, Aalborg A, Lyons P, et al. Barriers to routine gynecological cancer screening for White and African-American obese women. \emph{International journal of obesity (2005)}, 30(1):147-155. 2006. \href{https://doi.org/10.1038/sj.ijo.0803105}{doi:\nolinkurl{10.1038/sj.ijo.0803105}}.
\item\label{taxref:T9} Andersen TCB, Lian OS. "But when I come home\ldots{}": How patients with chronic musculoskeletal pain account for their absent pain during naturally occurring clinical consultations. \emph{Qualitative research in medicine \& healthcare}, 8(3):12612. 2024. \href{https://doi.org/10.4081/qrmh.2024.12612}{doi:\nolinkurl{10.4081/qrmh.2024.12612}}.
\item\label{taxref:T10} Anderson WG, Chase R, Pantilat SZ, et al. Code status discussions between attending hospitalist physicians and medical patients at hospital admission. \emph{Journal of general internal medicine}, 26(4):359-366. 2011. \href{https://doi.org/10.1007/s11606-010-1568-6}{doi:\nolinkurl{10.1007/s11606-010-1568-6}}.
\item\label{taxref:T11} Anderson NC, Zhou Y, Humphris G. How are emotional distress and reassurance expressed in medical consultations for people with long-term conditions who were unable to receive curative treatment? A pilot observational study with huntington's disease and prostate cancer. \emph{Pilot and feasibility studies}, 7(1):119. 2021. \href{https://doi.org/10.1186/s40814-021-00833-z}{doi:\nolinkurl{10.1186/s40814-021-00833-z}}.
\item\label{taxref:T12} Barkmeijer A, te Molder H, Lamerichs J, et al. Dietary intake at stake: Clients' adjusted diagnostic explanations during dietary treatment of malnutrition (risk). \emph{SSM - Qualitative Research in Health}, 5:100370. 2024. \href{https://doi.org/10.1016/j.ssmqr.2023.100370}{doi:\nolinkurl{10.1016/j.ssmqr.2023.100370}}.
\item\label{taxref:T13} Barnes RK, Lindström A. Asking about drug allergies: Managing antimicrobial medicines-related risks in primary care in England and Sweden. \emph{Patient education and counseling}, 140:109287. 2025. \href{https://doi.org/10.1016/j.pec.2025.109287}{doi:\nolinkurl{10.1016/j.pec.2025.109287}}.
\item\label{taxref:T14} Barnes RK, Woods CJ. Communication in Primary Healthcare: A State-of-the-Art Literature Review of Conversation-Analytic Research. \emph{Research on language and social interaction}, 57(1):7-37. 2024. \href{https://doi.org/10.1080/08351813.2024.2305038}{doi:\nolinkurl{10.1080/08351813.2024.2305038}}.
\item\label{taxref:T15} Barry CA, Bradley CP, Britten N, et al. Patients' unvoiced agendas in general practice consultations: qualitative study. \emph{BMJ (Clinical research ed.)}, 320(7244):1246-1250. 2000. \href{https://doi.org/10.1136/bmj.320.7244.1246}{doi:\nolinkurl{10.1136/bmj.320.7244.1246}}.
\item\label{taxref:T16} Barry CA, Stevenson FA, Britten N, et al. Giving voice to the lifeworld. More humane, more effective medical care? A qualitative study of doctor-patient communication in general practice. \emph{Social science \& medicine (1982)}, 53(4):487-505. 2001. \href{https://doi.org/10.1016/s0277-9536(00)00351-8}{doi:\nolinkurl{10.1016/s0277-9536(00)00351-8}}.
\item\label{taxref:T17} Barsky AJ 3rd. Hidden reasons some patients visit doctors. \emph{Annals of internal medicine}, 94(4 pt 1):492-498. 1981. \href{https://doi.org/10.7326/0003-4819-94-4-492}{doi:\nolinkurl{10.7326/0003-4819-94-4-492}}.
\item\label{taxref:T18} Baumann LJ, Leventhal H. "I can tell when my blood pressure is up, can't I?". \emph{Health psychology : official journal of the Division of Health Psychology, American Psychological Association}, 4(3):203-218. 1985. \href{https://doi.org/10.1037//0278-6133.4.3.203}{doi:\nolinkurl{10.1037//0278-6133.4.3.203}}.
\item\label{taxref:T19} Beach WA, Dixson CN. Revealing moments: formulating understandings of adverse experiences in a health appraisal interview. \emph{Social science \& medicine (1982)}, 52(1):25-44. 2001. \href{https://doi.org/10.1016/s0277-9536(00)00118-0}{doi:\nolinkurl{10.1016/s0277-9536(00)00118-0}}.
\item\label{taxref:T20} Beach WA, LeBaron CD. Body Disclosures: Attending to Personal Problems and Reported Sexual Abuse during a Medical Encounter. \emph{Journal of Communication}, 52(3):617-639. 2002. \href{https://doi.org/10.1111/j.1460-2466.2002.tb02565.x}{doi:\nolinkurl{10.1111/j.1460-2466.2002.tb02565.x}}.
\item\label{taxref:T21} Beach WA, Prickett E. Laughter, Humor, and Cancer: Delicate Moments and Poignant Interactional Circumstances. \emph{Health communication}, 32(7):791-802. 2017. \href{https://doi.org/10.1080/10410236.2016.1172291}{doi:\nolinkurl{10.1080/10410236.2016.1172291}}.
\item\label{taxref:T22} Beach WA. Enacting Woundedness and Compassionate Care for Recurrent Metastatic Breast Cancer. \emph{Qualitative health research}, 32(2):210-224. 2022. \href{https://doi.org/10.1177/10497323211050907}{doi:\nolinkurl{10.1177/10497323211050907}}.
\item\label{taxref:T23} Beasley JW, Hankey TH, Erickson R, et al. How many problems do family physicians manage at each encounter? A WReN study. \emph{Annals of family medicine}, 2(5):405-410. 2004. \href{https://doi.org/10.1370/afm.94}{doi:\nolinkurl{10.1370/afm.94}}.
\item\label{taxref:T24} Becker TD, Lin HC, Miller VA. A pilot study of observed physician-parent-child communication and child satisfaction in a gastroenterology clinic. \emph{Patient preference and adherence}, 12:1327-1335. 2018. \href{https://doi.org/10.2147/ppa.s171620}{doi:\nolinkurl{10.2147/ppa.s171620}}.
\item\label{taxref:T25} Bell RA, Kravitz RL, Thom D, et al. Unsaid but not forgotten: patients' unvoiced desires in office visits. \emph{Archives of internal medicine}, 161(16):1977-1984. 2001. \href{https://doi.org/10.1001/archinte.161.16.1977}{doi:\nolinkurl{10.1001/archinte.161.16.1977}}.
\item\label{taxref:T26} Bell RA, Franks P, Duberstein PR, et al. Suffering in silence: reasons for not disclosing depression in primary care. \emph{Annals of family medicine}, 9(5):439-446. 2011. \href{https://doi.org/10.1370/afm.1277}{doi:\nolinkurl{10.1370/afm.1277}}.
\item\label{taxref:T27} Ben J, Cormack D, Harris R, et al. Racism and health service utilisation: A systematic review and meta-analysis. \emph{PloS one}, 12(12):e0189900. 2017. \href{https://doi.org/10.1371/journal.pone.0189900}{doi:\nolinkurl{10.1371/journal.pone.0189900}}.
\item\label{taxref:T28} Bentur Y, Lurie Y, Tamir A, et al. Reliability of history of acetaminophen ingestion in intentional drug overdose patients. \emph{Human \& experimental toxicology}, 30(1):44-50. 2011. \href{https://doi.org/10.1177/0960327110366784}{doi:\nolinkurl{10.1177/0960327110366784}}.
\item\label{taxref:T29} Bergen C, Stivers T, Barnes RK, et al. Closing the Deal: A Cross-Cultural Comparison of Treatment Resistance. \emph{Health communication}, 33(11):1377-1388. 2018. \href{https://doi.org/10.1080/10410236.2017.1350917}{doi:\nolinkurl{10.1080/10410236.2017.1350917}}.
\item\label{taxref:T30} Bergen C, Bortolotti L, Temple RK, et al. Implying implausibility and undermining versus accepting peoples' experiences of suicidal ideation and self-harm in Emergency Department psychosocial assessments. \emph{Frontiers in psychiatry}, 14:1197512. 2023. \href{https://doi.org/10.3389/fpsyt.2023.1197512}{doi:\nolinkurl{10.3389/fpsyt.2023.1197512}}.
\item\label{taxref:T31} Berry DC, Knapp P, Raynor DK. Provision of information about drug side-effects to patients. \emph{Lancet (London, England)}, 359(9309):853-854. 2002. \href{https://doi.org/10.1016/s0140-6736(02)07923-0}{doi:\nolinkurl{10.1016/s0140-6736(02)07923-0}}.
\item\label{taxref:T32} Bharadwaj P, Pai MM, Suziedelyte A. Mental health stigma. \emph{Economics Letters}, 159:57-60. 2017. \href{https://doi.org/10.1016/j.econlet.2017.06.028}{doi:\nolinkurl{10.1016/j.econlet.2017.06.028}}.
\item\label{taxref:T33} Bilardi JE, Walker S, Temple-Smith M, et al. The burden of bacterial vaginosis: women's experience of the physical, emotional, sexual and social impact of living with recurrent bacterial vaginosis. \emph{PloS one}, 8(9):e74378. 2013. \href{https://doi.org/10.1371/journal.pone.0074378}{doi:\nolinkurl{10.1371/journal.pone.0074378}}.
\item\label{taxref:T34} Bjørland E, Brekke M. What do patients bring up in consultations? An observational study in general practice. \emph{Scandinavian journal of primary health care}, 33(3):206-211. 2015. \href{https://doi.org/10.3109/02813432.2015.1067518}{doi:\nolinkurl{10.3109/02813432.2015.1067518}}.
\item\label{taxref:T35} Black WC, Nease RF Jr, Tosteson AN. Perceptions of breast cancer risk and screening effectiveness in women younger than 50 years of age. \emph{Journal of the National Cancer Institute}, 87(10):720-731. 1995. \href{https://doi.org/10.1093/jnci/87.10.720}{doi:\nolinkurl{10.1093/jnci/87.10.720}}.
\item\label{taxref:T36} Blanchard M, Farber BA. "It is never okay to talk about suicide": Patients' reasons for concealing suicidal ideation in psychotherapy. \emph{Psychotherapy research : journal of the Society for Psychotherapy Research}, 30(1):124-136. 2020. \href{https://doi.org/10.1080/10503307.2018.1543977}{doi:\nolinkurl{10.1080/10503307.2018.1543977}}.
\item\label{taxref:T37} Blumhagen D. Hyper-tension: a folk illness with a medical name. \emph{Culture, medicine and psychiatry}, 4(3):197-224. 1980. \href{https://doi.org/10.1007/bf00048414}{doi:\nolinkurl{10.1007/bf00048414}}.
\item\label{taxref:T38} Bolden GB, Angell B, Hepburn A. How clients solicit medication changes in psychiatry. \emph{Sociology of health \& illness}, 41(2):411-426. 2019. \href{https://doi.org/10.1111/1467-9566.12843}{doi:\nolinkurl{10.1111/1467-9566.12843}}.
\item\label{taxref:T39} Booker MJ, Shaw ARG, Purdy S, et al. 'Primary care sensitive' situations that result in an ambulance attendance: a conversation analytic study of UK emergency '999' call recordings. \emph{BMJ open}, 8(11):e023727. 2018. \href{https://doi.org/10.1136/bmjopen-2018-023727}{doi:\nolinkurl{10.1136/bmjopen-2018-023727}}.
\item\label{taxref:T40} Boring BL, Walsh KT, Nanavaty N, et al. How and Why Patient Concerns Influence Pain Reporting: A Qualitative Analysis of Personal Accounts and Perceptions of Others' Use of Numerical Pain Scales. \emph{Frontiers in psychology}, 12:663890. 2021. \href{https://doi.org/10.3389/fpsyg.2021.663890}{doi:\nolinkurl{10.3389/fpsyg.2021.663890}}.
\item\label{taxref:T41} Boyd E, Heritage J. Taking the history: questioning during comprehensive history-taking. \emph{Communication in Medical Care}, pp. 151-184. 2006. \href{https://doi.org/10.1017/cbo9780511607172.008}{doi:\nolinkurl{10.1017/cbo9780511607172.008}}.
\item\label{taxref:T42} Boyle CM. Difference between patients' and doctors' interpretation of some common medical terms. \emph{British medical journal}, 2(5704):286-289. 1970. \href{https://doi.org/10.1136/bmj.2.5704.286}{doi:\nolinkurl{10.1136/bmj.2.5704.286}}.
\item\label{taxref:T43} Britten N, Stevenson FA, Barry CA, et al. Misunderstandings in prescribing decisions in general practice: qualitative study. \emph{BMJ (Clinical research ed.)}, 320(7233):484-488. 2000. \href{https://doi.org/10.1136/bmj.320.7233.484}{doi:\nolinkurl{10.1136/bmj.320.7233.484}}.
\item\label{taxref:T44} Britten N, Stevenson F, Gafaranga J, et al. The expression of aversion to medicines in general practice consultations. \emph{Social science \& medicine (1982)}, 59(7):1495-1503. 2004. \href{https://doi.org/10.1016/j.socscimed.2004.01.019}{doi:\nolinkurl{10.1016/j.socscimed.2004.01.019}}.
\item\label{taxref:T45} Broderick JE, Schwartz JE, Vikingstad G, et al. The accuracy of pain and fatigue items across different reporting periods. \emph{Pain}, 139(1):146-157. 2008. \href{https://doi.org/10.1016/j.pain.2008.03.024}{doi:\nolinkurl{10.1016/j.pain.2008.03.024}}.
\item\label{taxref:T46} Brown R, Butow PN, Boyer MJ, et al. Promoting patient participation in the cancer consultation: evaluation of a prompt sheet and coaching in question-asking. \emph{British journal of cancer}, 80(1-2):242-248. 1999. \href{https://doi.org/10.1038/sj.bjc.6690346}{doi:\nolinkurl{10.1038/sj.bjc.6690346}}.
\item\label{taxref:T47} Brown ML, Quinonez LG, Schaff HV, et al. What are patients really telling us? Comparison of survey responses and the medical record in cardiovascular surgical patients. \emph{The Annals of thoracic surgery}, 86(6):1888-1896. 2008. \href{https://doi.org/10.1016/j.athoracsur.2008.08.054}{doi:\nolinkurl{10.1016/j.athoracsur.2008.08.054}}.
\item\label{taxref:T48} Buchbinder M, Wilbur R, McLean S, et al. "Is there any way I can get something for my pain?" Patient strategies for requesting analgesics. \emph{Patient education and counseling}, 98(2):137-143. 2015. \href{https://doi.org/10.1016/j.pec.2014.10.021}{doi:\nolinkurl{10.1016/j.pec.2014.10.021}}.
\item\label{taxref:T49} Burbaum C, Stresing AM, Fritzsche K, et al. Medically unexplained symptoms as a threat to patients' identity? A conversation analysis of patients' reactions to psychosomatic attributions. \emph{Patient education and counseling}, 79(2):207-217. 2010. \href{https://doi.org/10.1016/j.pec.2009.09.043}{doi:\nolinkurl{10.1016/j.pec.2009.09.043}}.
\item\label{taxref:T50} Butow PN, Dunn SM, Tattersall MH, et al. Patient participation in the cancer consultation: evaluation of a question prompt sheet. \emph{Annals of oncology : official journal of the European Society for Medical Oncology}, 5(3):199-204. 1994. \href{https://doi.org/10.1093/oxfordjournals.annonc.a058793}{doi:\nolinkurl{10.1093/oxfordjournals.annonc.a058793}}.
\item\label{taxref:T51} Bylund CL, Gueguen JA, D'Agostino TA, et al. Cancer patients' decisions about discussing Internet information with their doctors. \emph{Psycho-oncology}, 18(11):1139-1146. 2009. \href{https://doi.org/10.1002/pon.1511}{doi:\nolinkurl{10.1002/pon.1511}}.
\item\label{taxref:T52} Campion P, Langdon M. Achieving multiple topic shifts in primary care medical consultations: a conversation analysis study in UK general practice. \emph{Sociology of health \& illness}, 26(1):81-101. 2004. \href{https://doi.org/10.1111/j.1467-9566.2004.00379.x}{doi:\nolinkurl{10.1111/j.1467-9566.2004.00379.x}}.
\item\label{taxref:T53} Cassidy F. Insight in bipolar disorder: relationship to episode subtypes and symptom dimensions. \emph{Neuropsychiatric disease and treatment}, 6:627-631. 2010. \href{https://doi.org/10.2147/ndt.s12663}{doi:\nolinkurl{10.2147/ndt.s12663}}.
\item\label{taxref:T54} Castro CM, Wilson C, Wang F, et al. Babel babble: physicians' use of unclarified medical jargon with patients. \emph{American journal of health behavior}, 31 Suppl 1:S85-95. 2007. \href{https://doi.org/10.5555/ajhb.2007.31.supp.s85}{doi:\nolinkurl{10.5555/ajhb.2007.31.supp.s85}}.
\item\label{taxref:T55} Cegala DJ, McClure L, Marinelli TM, et al. The effects of communication skills training on patients' participation during medical interviews. \emph{Patient education and counseling}, 41(2):209-222. 2000. \href{https://doi.org/10.1016/s0738-3991(00)00093-8}{doi:\nolinkurl{10.1016/s0738-3991(00)00093-8}}.
\item\label{taxref:T56} Chapman K, Abraham C, Jenkins V, et al. Lay understanding of terms used in cancer consultations. \emph{Psycho-oncology}, 12(6):557-566. 2003. \href{https://doi.org/10.1002/pon.673}{doi:\nolinkurl{10.1002/pon.673}}.
\item\label{taxref:T57} Chaudhuri KR, Prieto-Jurcynska C, Naidu Y, et al. The nondeclaration of nonmotor symptoms of Parkinson's disease to health care professionals: an international study using the nonmotor symptoms questionnaire. \emph{Movement disorders : official journal of the Movement Disorder Society}, 25(6):704-709. 2010. \href{https://doi.org/10.1002/mds.22868}{doi:\nolinkurl{10.1002/mds.22868}}.
\item\label{taxref:T58} Chung MK, Bartfield JM. Knowledge of prescription medications among elderly emergency department patients. \emph{Annals of emergency medicine}, 39(6):605-608. 2002. \href{https://doi.org/10.1067/mem.2002.122853}{doi:\nolinkurl{10.1067/mem.2002.122853}}.
\item\label{taxref:T59} Claxton AJ, Cramer J, Pierce C. A systematic review of the associations between dose regimens and medication compliance. \emph{Clinical therapeutics}, 23(8):1296-1310. 2001. \href{https://doi.org/10.1016/s0149-2918(01)80109-0}{doi:\nolinkurl{10.1016/s0149-2918(01)80109-0}}.
\item\label{taxref:T60} Clayton J, Butow P, Tattersall M, et al. Asking questions can help: development and preliminary evaluation of a question prompt list for palliative care patients. \emph{British journal of cancer}, 89(11):2069-2077. 2003. \href{https://doi.org/10.1038/sj.bjc.6601380}{doi:\nolinkurl{10.1038/sj.bjc.6601380}}.
\item\label{taxref:T61} Clayton JM, Natalia C, Butow PN, et al. Physician endorsement alone may not enhance question-asking by advanced cancer patients during consultations about palliative care. \emph{Supportive care in cancer : official journal of the Multinational Association of Supportive Care in Cancer}, 20(7):1457-1464. 2012. \href{https://doi.org/10.1007/s00520-011-1229-2}{doi:\nolinkurl{10.1007/s00520-011-1229-2}}.
\item\label{taxref:T62} Coenen S, Francis N, Kelly M, et al. Are patient views about antibiotics related to clinician perceptions, management and outcome? A multi-country study in outpatients with acute cough. \emph{PloS one}, 8(10):e76691. 2013. \href{https://doi.org/10.1371/journal.pone.0076691}{doi:\nolinkurl{10.1371/journal.pone.0076691}}.
\item\label{taxref:T63} Coleman EA, Smith JD, Raha D, et al. Posthospital medication discrepancies: prevalence and contributing factors. \emph{Archives of internal medicine}, 165(16):1842-1847. 2005. \href{https://doi.org/10.1001/archinte.165.16.1842}{doi:\nolinkurl{10.1001/archinte.165.16.1842}}.
\item\label{taxref:T64} Colla V, Margutti P, Urlotti D, et al. ``The oncologist told me'': Reported speech as a patients' resource to volunteer concerns in oncological visits. \emph{Journal of Pragmatics}, 229:1-18. 2024. \href{https://doi.org/10.1016/j.pragma.2024.06.001}{doi:\nolinkurl{10.1016/j.pragma.2024.06.001}}.
\item\label{taxref:T65} Connor Gorber S, Tremblay M, Moher D, et al. A comparison of direct vs. self-report measures for assessing height, weight and body mass index: a systematic review. \emph{Obesity reviews : an official journal of the International Association for the Study of Obesity}, 8(4):307-326. 2007. \href{https://doi.org/10.1111/j.1467-789x.2007.00347.x}{doi:\nolinkurl{10.1111/j.1467-789x.2007.00347.x}}.
\item\label{taxref:T66} Cromme SK, Whitaker KL, Winstanley K, et al. Worrying about wasting GP time as a barrier to help-seeking: a community-based, qualitative study. \emph{The British journal of general practice : the journal of the Royal College of General Practitioners}, 66(648):e474-82. 2016. \href{https://doi.org/10.3399/bjgp16x685621}{doi:\nolinkurl{10.3399/bjgp16x685621}}.
\item\label{taxref:T67} Crosland A, Jones R. Rectal bleeding: prevalence and consultation behaviour. \emph{BMJ (Clinical research ed.)}, 311(7003):486-488. 1995. \href{https://doi.org/10.1136/bmj.311.7003.486}{doi:\nolinkurl{10.1136/bmj.311.7003.486}}.
\item\label{taxref:T68} Côté J, Cartier A, Malo JL, et al. Compliance with peak expiratory flow monitoring in home management of asthma. \emph{Chest}, 113(4):968-972. 1998. \href{https://doi.org/10.1378/chest.113.4.968}{doi:\nolinkurl{10.1378/chest.113.4.968}}.
\item\label{taxref:T69} Cumbler E, Wald H, Kutner J. Lack of patient knowledge regarding hospital medications. \emph{Journal of hospital medicine}, 5(2):83-86. 2010. \href{https://doi.org/10.1002/jhm.566}{doi:\nolinkurl{10.1002/jhm.566}}.
\item\label{taxref:T70} Davis TC, Wolf MS, Bass PF 3rd, et al. Literacy and misunderstanding prescription drug labels. \emph{Annals of internal medicine}, 145(12):887-894. 2006. \href{https://doi.org/10.7326/0003-4819-145-12-200612190-00144}{doi:\nolinkurl{10.7326/0003-4819-145-12-200612190-00144}}.
\item\label{taxref:T71} Davis LL. Determining Time of Symptom Onset in Patients With Acute Coronary Syndromes: Agreement Between Medical Record and Interview Data. \emph{Dimensions of critical care nursing : DCCN}, 34(4):222-231. 2015. \href{https://doi.org/10.1097/dcc.0000000000000117}{doi:\nolinkurl{10.1097/dcc.0000000000000117}}.
\item\label{taxref:T72} Del Piccolo L, Pietrolongo E, Radice D, et al. Patient expression of emotions and neurologist responses in first multiple sclerosis consultations. \emph{PloS one}, 10(6):e0127734. 2015. \href{https://doi.org/10.1371/journal.pone.0127734}{doi:\nolinkurl{10.1371/journal.pone.0127734}}.
\item\label{taxref:T73} Del Piccolo L, Finset A, Zimmermann C. Verona Coding Definitions of Emotional Sequences (VR-CoDES). \emph{Verona Network on Sequence Analysis}. 2017. \href{https://each.international/wp-content/uploads/2020/03/VR-CODES_2017_English.pdf}{Online source}.
\item\label{taxref:T74} Demyttenaere K, Enzlin P, Dewé W, et al. Compliance with antidepressants in a primary care setting, 1: Beyond lack of efficacy and adverse events. \emph{The Journal of clinical psychiatry}, 62 Suppl 22:30-33. 2001. \href{https://pubmed.ncbi.nlm.nih.gov/11599645/}{Online source}.
\item\label{taxref:T75} Diaz JA, Griffith RA, Ng JJ, et al. Patients' use of the Internet for medical information. \emph{Journal of general internal medicine}, 17(3):180-185. 2002. \href{https://doi.org/10.1046/j.1525-1497.2002.10603.x}{doi:\nolinkurl{10.1046/j.1525-1497.2002.10603.x}}.
\item\label{taxref:T76} Dowrick CF, Ring A, Humphris GM, et al. Normalisation of unexplained symptoms by general practitioners: a functional typology. \emph{The British journal of general practice : the journal of the Royal College of General Practitioners}, 54(500):165-170. 2004. \href{https://pubmed.ncbi.nlm.nih.gov/15006120/}{Online source}.
\item\label{taxref:T77} Driesenaar JA, De Smet PA, van Hulten R, et al. Communication during counseling sessions about inhaled corticosteroids at the community pharmacy. \emph{Patient preference and adherence}, 10:2239-2254. 2016. \href{https://doi.org/10.2147/ppa.s108006}{doi:\nolinkurl{10.2147/ppa.s108006}}.
\item\label{taxref:T78} Eisenberg DM, Kessler RC, Van Rompay MI, et al. Perceptions about complementary therapies relative to conventional therapies among adults who use both: results from a national survey. \emph{Annals of internal medicine}, 135(5):344-351. 2001. \href{https://doi.org/10.7326/0003-4819-135-5-200109040-00011}{doi:\nolinkurl{10.7326/0003-4819-135-5-200109040-00011}}.
\item\label{taxref:T79} Ellington L, Clayton MF, Reblin M, et al. Communication among cancer patients, caregivers, and hospice nurses: Content, process and change over time. \emph{Patient education and counseling}, 101(3):414-421. 2018. \href{https://doi.org/10.1016/j.pec.2017.09.013}{doi:\nolinkurl{10.1016/j.pec.2017.09.013}}.
\item\label{taxref:T80} Engel KG, Heisler M, Smith DM, et al. Patient comprehension of emergency department care and instructions: are patients aware of when they do not understand?. \emph{Annals of emergency medicine}, 53(4):454-461.e15. 2009. \href{https://doi.org/10.1016/j.annemergmed.2008.05.016}{doi:\nolinkurl{10.1016/j.annemergmed.2008.05.016}}.
\item\label{taxref:T81} Engel KG, Buckley BA, Forth VE, et al. Patient understanding of emergency department discharge instructions: where are knowledge deficits greatest?. \emph{Academic emergency medicine : official journal of the Society for Academic Emergency Medicine}, 19(9):E1035-44. 2012. \href{https://doi.org/10.1111/j.1553-2712.2012.01425.x}{doi:\nolinkurl{10.1111/j.1553-2712.2012.01425.x}}.
\item\label{taxref:T82} Epstein RM, Hadee T, Carroll J, et al. "Could this be something serious?" Reassurance, uncertainty, and empathy in response to patients' expressions of worry. \emph{Journal of general internal medicine}, 22(12):1731-1739. 2007. \href{https://doi.org/10.1007/s11606-007-0416-9}{doi:\nolinkurl{10.1007/s11606-007-0416-9}}.
\item\label{taxref:T83} Faden J, Gorton G. The Doorknob Phenomenon in Clinical Practice. \emph{American Family Physician}, 98(1):52-53. 2018. \href{https://www.aafp.org/pubs/afp/issues/2018/0701/p52.pdf}{Online source}.
\item\label{taxref:T84} Feifer RA, Greenberg L, Rosenberg-Brandl S, et al. Pharmacist counseling at the start of therapy: patient receptivity to offers of in-person and subsequent telephonic clinical support. \emph{Population health management}, 13(4):189-193. 2010. \href{https://doi.org/10.1089/pop.2009.0064}{doi:\nolinkurl{10.1089/pop.2009.0064}}.
\item\label{taxref:T85} Fennema JS, van Ameijden EJ, Coutinho RA, et al. Validity of self-reported sexually transmitted diseases in a cohort of drug-using prostitutes in Amsterdam: trends from 1986 to 1992. \emph{International journal of epidemiology}, 24(5):1034-1041. 1995. \href{https://doi.org/10.1093/ije/24.5.1034}{doi:\nolinkurl{10.1093/ije/24.5.1034}}.
\item\label{taxref:T86} Fleming MF, Davis J, Passik SD. Reported lifetime aberrant drug-taking behaviors are predictive of current substance use and mental health problems in primary care patients. \emph{Pain medicine (Malden, Mass.)}, 9(8):1098-1106. 2008. \href{https://doi.org/10.1111/j.1526-4637.2008.00491.x}{doi:\nolinkurl{10.1111/j.1526-4637.2008.00491.x}}.
\item\label{taxref:T87} Foley H, Steel A, Cramer H, et al. Disclosure of complementary medicine use to medical providers: a systematic review and meta-analysis. \emph{Scientific reports}, 9(1):1573. 2019. \href{https://doi.org/10.1038/s41598-018-38279-8}{doi:\nolinkurl{10.1038/s41598-018-38279-8}}.
\item\label{taxref:T88} Forbes LJ, Simon AE, Warburton F, et al. Differences in cancer awareness and beliefs between Australia, Canada, Denmark, Norway, Sweden and the UK (the International Cancer Benchmarking Partnership): do they contribute to differences in cancer survival?. \emph{British journal of cancer}, 108(2):292-300. 2013. \href{https://doi.org/10.1038/bjc.2012.542}{doi:\nolinkurl{10.1038/bjc.2012.542}}.
\item\label{taxref:T89} Fox G, Kennedy J, van der Werff L, et al. 'Trust me, I'm a Doctor': examining the influence of threat perceptions, stigma, emotion, and distrust on reproductive health data falsification. \emph{Reproductive health}, 22(1):267. 2025. \href{https://doi.org/10.1186/s12978-025-02195-8}{doi:\nolinkurl{10.1186/s12978-025-02195-8}}.
\item\label{taxref:T90} Frankel RM. Talking in interviews: A dispreference for patient-initiated questions in physician-patient encounters. \emph{Interaction Competence: Studies in Ethnomethodology and Conversation Analysis. University Press of America}, pp. 231-262. 1990. \href{https://pmc.ncbi.nlm.nih.gov/articles/PMC6250863/#hex12693-bib-0009}{Online source}.
\item\label{taxref:T91} Frosch DL, May SG, Rendle KA, et al. Authoritarian physicians and patients' fear of being labeled 'difficult' among key obstacles to shared decision making. \emph{Health affairs (Project Hope)}, 31(5):1030-1038. 2012. \href{https://doi.org/10.1377/hlthaff.2011.0576}{doi:\nolinkurl{10.1377/hlthaff.2011.0576}}.
\item\label{taxref:T92} Fulton-Kehoe D, Burg MA, Lane DS. Are self-reported dates of mammograms accurate?. \emph{Public health reviews}, 20(3-4):233-240. 1992. \href{https://pubmed.ncbi.nlm.nih.gov/1343360/}{Online source}.
\item\label{taxref:T93} Gadkari AS, McHorney CA. Unintentional non-adherence to chronic prescription medications: how unintentional is it really?. \emph{BMC health services research}, 12:98. 2012. \href{https://doi.org/10.1186/1472-6963-12-98}{doi:\nolinkurl{10.1186/1472-6963-12-98}}.
\item\label{taxref:T94} Gao Y, Zhang S, Ma W. Teasing in Outpatient Clinical Interaction in China: Managing Epistemic and Deontic Authorities. \emph{Health expectations : an international journal of public participation in health care and health policy}, 27(3). 2024. \href{https://pmc.ncbi.nlm.nih.gov/articles/PMC11192843/}{Online source}.
\item\label{taxref:T95} Garpenhag L, Dahlman D. Perceived healthcare stigma among patients in opioid substitution treatment: a qualitative study. \emph{Substance abuse treatment, prevention, and policy}, 16(1):81. 2021. \href{https://doi.org/10.1186/s13011-021-00417-3}{doi:\nolinkurl{10.1186/s13011-021-00417-3}}.
\item\label{taxref:T96} Gerbert B, Bronstone A, Pantilat S, et al. When asked, patients tell: disclosure of sensitive health-risk behaviors. \emph{Medical care}, 37(1):104-111. 1999. \href{https://doi.org/10.1097/00005650-199901000-00014}{doi:\nolinkurl{10.1097/00005650-199901000-00014}}.
\item\label{taxref:T97} Gettel CJ, Hayes K, Shield RR, et al. Care Transition Decisions After a Fall-related Emergency Department Visit: A Qualitative Study of Patients' and Caregivers' Experiences. \emph{Academic emergency medicine : official journal of the Society for Academic Emergency Medicine}, 27(9):876-886. 2020. \href{https://doi.org/10.1111/acem.13938}{doi:\nolinkurl{10.1111/acem.13938}}.
\item\label{taxref:T98} Ghanem KG, Hutton HE, Zenilman JM, et al. Audio computer assisted self interview and face to face interview modes in assessing response bias among STD clinic patients. \emph{Sexually transmitted infections}, 81(5):421-425. 2005. \href{https://doi.org/10.1136/sti.2004.013193}{doi:\nolinkurl{10.1136/sti.2004.013193}}.
\item\label{taxref:T99} Gill VT. Doing Attributions in Medical Interaction: Patients' Explanations for Illness and Doctors' Responses. \emph{Social Psychology Quarterly}, 61(4):342. 1998. \href{https://doi.org/10.2307/2787034}{doi:\nolinkurl{10.2307/2787034}}.
\item\label{taxref:T100} Gindi M, Oravitz P, Sexton R, et al. Unreliability of reported tetanus vaccination histories. \emph{The American journal of emergency medicine}, 23(2):120-122. 2005. \href{https://doi.org/10.1016/j.ajem.2004.03.015}{doi:\nolinkurl{10.1016/j.ajem.2004.03.015}}.
\item\label{taxref:T101} Givens JL, Datto CJ, Ruckdeschel K, et al. Older patients' aversion to antidepressants. A qualitative study. \emph{Journal of general internal medicine}, 21(2):146-151. 2006. \href{https://doi.org/10.1111/j.1525-1497.2005.00296.x}{doi:\nolinkurl{10.1111/j.1525-1497.2005.00296.x}}.
\item\label{taxref:T102} Glasgow RE, Hampson SE, Strycker LA, et al. Personal-model beliefs and social-environmental barriers related to diabetes self-management. \emph{Diabetes care}, 20(4):556-561. 1997. \href{https://doi.org/10.2337/diacare.20.4.556}{doi:\nolinkurl{10.2337/diacare.20.4.556}}.
\item\label{taxref:T103} Gombos HMH, Krogstad T, Bjørknes MR, et al. A qualitative non-participant observational study of non-prescription counseling in community pharmacies. \emph{Exploratory research in clinical and social pharmacy}, 18:100611. 2025. \href{https://doi.org/10.1016/j.rcsop.2025.100611}{doi:\nolinkurl{10.1016/j.rcsop.2025.100611}}.
\item\label{taxref:T104} Goss C, Deledda G, Bottacini A, et al. Information needs of female Italian breast cancer patients during their first oncological consultation. \emph{European journal of oncology nursing : the official journal of European Oncology Nursing Society}, 19(5):451-457. 2015. \href{https://doi.org/10.1016/j.ejon.2015.02.003}{doi:\nolinkurl{10.1016/j.ejon.2015.02.003}}.
\item\label{taxref:T105} Gotlieb R, Praska C, Hendrickson MA, et al. Accuracy in Patient Understanding of Common Medical Phrases. \emph{JAMA network open}, 5(11):e2242972. 2022. \href{https://doi.org/10.1001/jamanetworkopen.2022.42972}{doi:\nolinkurl{10.1001/jamanetworkopen.2022.42972}}.
\item\label{taxref:T106} Goto M, Takemura YC. Which medical interview skills are associated with patients' verbal indications of undisclosed feelings of anxiety and depressive feelings?. \emph{Asia Pacific family medicine}, 15:2. 2016. \href{https://doi.org/10.1186/s12930-016-0027-x}{doi:\nolinkurl{10.1186/s12930-016-0027-x}}.
\item\label{taxref:T107} Grigoryan L, Haaijer-Ruskamp FM, Burgerhof JG, et al. Self-medication with antimicrobial drugs in Europe. \emph{Emerging infectious diseases}, 12(3):452-459. 2006. \href{https://doi.org/10.3201/eid1203.050992}{doi:\nolinkurl{10.3201/eid1203.050992}}.
\item\label{taxref:T108} Gärtner C, Walz L, Bauernschmitt E, et al. The causes of prehospital delay in myocardial infarction. \emph{Deutsches Arzteblatt international}, 105(15):286-291. 2008. \href{https://doi.org/10.3238/arztebl.2008.0286}{doi:\nolinkurl{10.3238/arztebl.2008.0286}}.
\item\label{taxref:T109} Guassora AD, Nielsen SB, Reventlow S. Deciding if lifestyle is a problem: GP risk assessments or patient evaluations? A conversation analytic study of preventive consultations in general practice. \emph{Scandinavian journal of primary health care}, 33(3):191-198. 2015. \href{https://doi.org/10.3109/02813432.2015.1078564}{doi:\nolinkurl{10.3109/02813432.2015.1078564}}.
\item\label{taxref:T110} Gupta A, Thompson D, Whitehouse A, et al. Adverse events associated with unblinded, but not with blinded, statin therapy in the Anglo-Scandinavian Cardiac Outcomes Trial-Lipid-Lowering Arm (ASCOT-LLA): a randomised double-blind placebo-controlled trial and its non-randomised non-blind extension phase. \emph{Lancet (London, England)}, 389(10088):2473-2481. 2017. \href{https://doi.org/10.1016/s0140-6736(17)31075-9}{doi:\nolinkurl{10.1016/s0140-6736(17)31075-9}}.
\item\label{taxref:T111} Haakana M. Laughter as a patient's resource: Dealing with delicate aspects of medical interaction. \emph{Text -- Interdisciplinary Journal for the Study of Discourse}, 21(1-2). 2001. \href{https://doi.org/10.1515/text.1.21.1-2.187}{doi:\nolinkurl{10.1515/text.1.21.1-2.187}}.
\item\label{taxref:T112} Hadlow J, Pitts M. The understanding of common health terms by doctors, nurses and patients. \emph{Social science \& medicine (1982)}, 32(2):193-196. 1991. \href{https://doi.org/10.1016/0277-9536(91)90059-l}{doi:\nolinkurl{10.1016/0277-9536(91)90059-l}}.
\item\label{taxref:T113} Hall N, Birt L, Banks J, et al. Symptom appraisal and healthcare-seeking for symptoms suggestive of colorectal cancer: a qualitative study. \emph{BMJ open}, 5(10):e008448. 2015. \href{https://doi.org/10.1136/bmjopen-2015-008448}{doi:\nolinkurl{10.1136/bmjopen-2015-008448}}.
\item\label{taxref:T114} Halm EA, Mora P, Leventhal H. No symptoms, no asthma: the acute episodic disease belief is associated with poor self-management among inner-city adults with persistent asthma. \emph{Chest}, 129(3):573-580. 2006. \href{https://doi.org/10.1378/chest.129.3.573}{doi:\nolinkurl{10.1378/chest.129.3.573}}.
\item\label{taxref:T115} Hammersley V, Donaghy E, Parker R, et al. Comparing the content and quality of video, telephone, and face-to-face consultations: a non-randomised, quasi-experimental, exploratory study in UK primary care. \emph{The British journal of general practice : the journal of the Royal College of General Practitioners}, 69(686):e595-e604. 2019. \href{https://doi.org/10.3399/bjgp19x704573}{doi:\nolinkurl{10.3399/bjgp19x704573}}.
\item\label{taxref:T116} Hardy V, Usher-Smith J, Archer S, et al. Agreement between patient's description of abdominal symptoms of possible upper gastrointestinal cancer and general practitioner consultation notes: a qualitative analysis of video-recorded UK primary care consultation data. \emph{BMJ open}, 13(1):e058766. 2023. \href{https://doi.org/10.1136/bmjopen-2021-058766}{doi:\nolinkurl{10.1136/bmjopen-2021-058766}}.
\item\label{taxref:T117} Harendza S, Münter A, Bußenius L, et al. General population's knowledge about the anatomical locations of organs and medical terms today and 50 years ago: a replication study. \emph{GMS journal for medical education}, 38(5):Doc94. 2021. \href{https://doi.org/10.3205/zma001490}{doi:\nolinkurl{10.3205/zma001490}}.
\item\label{taxref:T118} Hay MC, Cadigan RJ, Khanna D, et al. Prepared patients: internet information seeking by new rheumatology patients. \emph{Arthritis and rheumatism}, 59(4):575-582. 2008. \href{https://doi.org/10.1002/art.23533}{doi:\nolinkurl{10.1002/art.23533}}.
\item\label{taxref:T119} Heath C. Demonstrative Suffering: The Gestural (Re)embodiment of Symptoms. \emph{Journal of Communication}, 52(3):597-616. 2002. \href{https://doi.org/10.1111/j.1460-2466.2002.tb02564.x}{doi:\nolinkurl{10.1111/j.1460-2466.2002.tb02564.x}}.
\item\label{taxref:T120} Hehl J, McDonald DD. Older adults' pain communication during ambulatory medical visits: an exploration of communication accommodation theory. \emph{Pain management nursing : official journal of the American Society of Pain Management Nurses}, 15(2):466-473. 2014. \href{https://doi.org/10.1016/j.pmn.2012.03.007}{doi:\nolinkurl{10.1016/j.pmn.2012.03.007}}.
\item\label{taxref:T121} Hemmi T, Sugai Y, Miura H, et al. Trends and Issues in Patient Questions at Community Pharmacies: Validation with Data from Two Pharmacies with Different Patient Populations. \emph{Japanese Journal of Social Pharmacy}, 41(1):2-9. 2022. \href{https://doi.org/10.14925/jjsp.41.1_2}{doi:\nolinkurl{10.14925/jjsp.41.1_2}}.
\item\label{taxref:T122} Heneghan AM, Mercer M, DeLeone NL. Will mothers discuss parenting stress and depressive symptoms with their child's pediatrician?. \emph{Pediatrics}, 113(3 Pt 1):460-467. 2004. \href{https://doi.org/10.1542/peds.113.3.460}{doi:\nolinkurl{10.1542/peds.113.3.460}}.
\item\label{taxref:T123} Heritage J, Robinson JD. The structure of patients' presenting concerns: physicians' opening questions. \emph{Health communication}, 19(2):89-102. 2006. \href{https://doi.org/10.1207/s15327027hc1902_1}{doi:\nolinkurl{10.1207/s15327027hc1902_1}}.
\item\label{taxref:T124} Heritage J, Robinson JD, Elliott MN, et al. Reducing patients' unmet concerns in primary care: the difference one word can make. \emph{Journal of general internal medicine}, 22(10):1429-1433. 2007. \href{https://doi.org/10.1007/s11606-007-0279-0}{doi:\nolinkurl{10.1007/s11606-007-0279-0}}.
\item\label{taxref:T125} Heritage J. Questioning in Medicine. \emph{Why Do You Ask?}, pp. 42-68. 2009. \href{https://doi.org/10.1093/acprof:oso/9780195306897.003.0003}{doi:\nolinkurl{10.1093/acprof:oso/9780195306897.003.0003}}.
\item\label{taxref:T126} Heritage J, McArthur A. The diagnostic moment: A study in US primary care. \emph{Social science \& medicine (1982)}, 228:262-271. 2019. \href{https://doi.org/10.1016/j.socscimed.2019.03.022}{doi:\nolinkurl{10.1016/j.socscimed.2019.03.022}}.
\item\label{taxref:T127} Herz MJ, Kahan E, Zalevski S, et al. Constipation: a different entity for patients and doctors. \emph{Family practice}, 13(2):156-159. 1996. \href{https://doi.org/10.1093/fampra/13.2.156}{doi:\nolinkurl{10.1093/fampra/13.2.156}}.
\item\label{taxref:T128} Hobbs FD. Violence in general practice: a survey of general practitioners' views. \emph{BMJ (Clinical research ed.)}, 302(6772):329-332. 1991. \href{https://doi.org/10.1136/bmj.302.6772.329}{doi:\nolinkurl{10.1136/bmj.302.6772.329}}.
\item\label{taxref:T129} Hoffmann TC, Del Mar C. Patients' expectations of the benefits and harms of treatments, screening, and tests: a systematic review. \emph{JAMA internal medicine}, 175(2):274-286. 2015. \href{https://doi.org/10.1001/jamainternmed.2014.6016}{doi:\nolinkurl{10.1001/jamainternmed.2014.6016}}.
\item\label{taxref:T130} Homsi J, Walsh D, Rivera N, et al. Symptom evaluation in palliative medicine: patient report vs systematic assessment. \emph{Supportive care in cancer : official journal of the Multinational Association of Supportive Care in Cancer}, 14(5):444-453. 2006. \href{https://doi.org/10.1007/s00520-005-0009-2}{doi:\nolinkurl{10.1007/s00520-005-0009-2}}.
\item\label{taxref:T131} Hoppe C, Poepel A, Elger CE. Epilepsy: accuracy of patient seizure counts. \emph{Archives of neurology}, 64(11):1595-1599. 2007. \href{https://doi.org/10.1001/archneur.64.11.1595}{doi:\nolinkurl{10.1001/archneur.64.11.1595}}.
\item\label{taxref:T132} Horne R, Chapman SC, Parham R, et al. Understanding patients' adherence-related beliefs about medicines prescribed for long-term conditions: a meta-analytic review of the Necessity-Concerns Framework. \emph{PloS one}, 8(12):e80633. 2013. \href{https://doi.org/10.1371/journal.pone.0080633}{doi:\nolinkurl{10.1371/journal.pone.0080633}}.
\item\label{taxref:T133} Horwitz LI, Moriarty JP, Chen C, et al. Quality of discharge practices and patient understanding at an academic medical center. \emph{JAMA internal medicine}, 173(18):1715-1722. 2013. \href{https://doi.org/10.1001/jamainternmed.2013.9318}{doi:\nolinkurl{10.1001/jamainternmed.2013.9318}}.
\item\label{taxref:T134} Houle TT, Turner DP, Houle TA, et al. Rounding behavior in the reporting of headache frequency complicates headache chronification research. \emph{Headache}, 53(6):908-919. 2013. \href{https://doi.org/10.1111/head.12126}{doi:\nolinkurl{10.1111/head.12126}}.
\item\label{taxref:T135} Hu Y, Zhu W, Wang X, et al. Experiences of Chinese Rheumatoid Arthritis Patients Who Chose Western Medicine, Traditional Chinese Medicine, and a Combination of Treatments: A Study Based on Interviews and Thematic Analysis. \emph{Patient preference and adherence}, 18:1423-1433. 2024. \href{https://doi.org/10.2147/ppa.s463218}{doi:\nolinkurl{10.2147/ppa.s463218}}.
\item\label{taxref:T136} Hudak PL, Maynard DW. An interactional approach to conceptualising small talk in medical interactions. \emph{Sociology of health \& illness}, 33(4):634-653. 2011. \href{https://doi.org/10.1111/j.1467-9566.2011.01343.x}{doi:\nolinkurl{10.1111/j.1467-9566.2011.01343.x}}.
\item\label{taxref:T137} Hultberg J, Rudebeck CE. Patient participation in decision-making about cardiovascular preventive drugs - resistance as agency. \emph{Scandinavian journal of primary health care}, 35(3):231-239. 2017. \href{https://doi.org/10.1080/02813432.2017.1288814}{doi:\nolinkurl{10.1080/02813432.2017.1288814}}.
\item\label{taxref:T138} Hunter WG, Hesson A, Davis JK, et al. Patient-physician discussions about costs: definitions and impact on cost conversation incidence estimates. \emph{BMC health services research}, 16:108. 2016. \href{https://doi.org/10.1186/s12913-016-1353-2}{doi:\nolinkurl{10.1186/s12913-016-1353-2}}.
\item\label{taxref:T139} Hunziker S, Schläpfer M, Langewitz W, et al. Open and hidden agendas of "asymptomatic" patients who request check-up exams. \emph{BMC family practice}, 12:22. 2011. \href{https://doi.org/10.1186/1471-2296-12-22}{doi:\nolinkurl{10.1186/1471-2296-12-22}}.
\item\label{taxref:T140} Imes RS, Bylund CL, Sabee CM, et al. Patients' reasons for refraining from discussing internet health information with their healthcare providers. \emph{Health communication}, 23(6):538-547. 2008. \href{https://doi.org/10.1080/10410230802460580}{doi:\nolinkurl{10.1080/10410230802460580}}.
\item\label{taxref:T141} Isbell LM, Huff NR, Liu G, et al. When emergency physicians meet patients displaying irritable behaviours: a randomised vignette-based experiment investigating physicians' emotions and clinical reasoning. \emph{BMJ quality \& safety}, 35(12):831-843. 2026. \href{https://doi.org/10.1136/bmjqs-2025-019061}{doi:\nolinkurl{10.1136/bmjqs-2025-019061}}.
\item\label{taxref:T142} Iversen C, Broström A, Ulander M. Balancing task focus and relationship building: asking sleepy patients about traffic risk in treatment initiation consultations. \emph{Scandinavian journal of caring sciences}, 31(4):895-903. 2017. \href{https://doi.org/10.1111/scs.12411}{doi:\nolinkurl{10.1111/scs.12411}}.
\item\label{taxref:T143} Iverson GL, Lange RT, Brooks BL, et al. "Good old days" bias following mild traumatic brain injury. \emph{The Clinical neuropsychologist}, 24(1):17-37. 2010. \href{https://doi.org/10.1080/13854040903190797}{doi:\nolinkurl{10.1080/13854040903190797}}.
\item\label{taxref:T144} Jackson JL, Kroenke K. Difficult patient encounters in the ambulatory clinic: clinical predictors and outcomes. \emph{Archives of internal medicine}, 159(10):1069-1075. 1999. \href{https://doi.org/10.1001/archinte.159.10.1069}{doi:\nolinkurl{10.1001/archinte.159.10.1069}}.
\item\label{taxref:T145} Jackson JL, Kuriyama A, Whittle J, et al. The Prevalence and Characteristics of Difficult Patient Encounters : A Systematic Review and Meta-analysis. \emph{Annals of internal medicine}, 179(3):382-393. 2026. \href{https://doi.org/10.7326/annals-25-01882}{doi:\nolinkurl{10.7326/annals-25-01882}}.
\item\label{taxref:T146} Jeffe DB, Khan SR, Meredith KL, et al. Disclosure of HIV status to medical providers: differences by gender, "race," and immune function. \emph{Public health reports (Washington, D.C. : 1974)}, 115(1):38-45. 2000. \href{https://doi.org/10.1093/phr/115.1.38}{doi:\nolinkurl{10.1093/phr/115.1.38}}.
\item\label{taxref:T147} Jenkins L, Parry R, Faull C. A direct observation of pain scale use in five video-recorded palliative care consultations: Using conversation analysis to show how practitioners support patients to describe pain. \emph{Patient education and counseling}, 105(7):2603-2606. 2022. \href{https://doi.org/10.1016/j.pec.2021.10.027}{doi:\nolinkurl{10.1016/j.pec.2021.10.027}}.
\item\label{taxref:T148} Johnson KA, Partsch DJ, Rippole LL, et al. Reliability of self-reported blood pressure measurements. \emph{Archives of internal medicine}, 159(22):2689-2693. 1999. \href{https://doi.org/10.1001/archinte.159.22.2689}{doi:\nolinkurl{10.1001/archinte.159.22.2689}}.
\item\label{taxref:T149} Ju A, Hanson CS, Banks E, et al. Patient beliefs and attitudes to taking statins: systematic review of qualitative studies. \emph{The British journal of general practice : the journal of the Royal College of General Practitioners}, 68(671):e408-e419. 2018. \href{https://doi.org/10.3399/bjgp18x696365}{doi:\nolinkurl{10.3399/bjgp18x696365}}.
\item\label{taxref:T150} Kaae S, Mygind A, Saleem S. A characterization of the current communication patterns in Danish community pharmacies - an observational study. \emph{Research in social \& administrative pharmacy : RSAP}, 9(6):958-964. 2013. \href{https://doi.org/10.1016/j.sapharm.2012.10.003}{doi:\nolinkurl{10.1016/j.sapharm.2012.10.003}}.
\item\label{taxref:T151} Katz MG, Jacobson TA, Veledar E, et al. Patient literacy and question-asking behavior during the medical encounter: a mixed-methods analysis. \emph{Journal of general internal medicine}, 22(6):782-786. 2007. \href{https://doi.org/10.1007/s11606-007-0184-6}{doi:\nolinkurl{10.1007/s11606-007-0184-6}}.
\item\label{taxref:T152} Katz-Sidlow RJ, Rowberry JP, Ho M. Fever determination in young infants: prevalence and accuracy of parental palpation. \emph{Pediatric emergency care}, 25(1):12-14. 2009. \href{https://doi.org/10.1097/pec.0b013e31819dac6}{doi:\nolinkurl{10.1097/pec.0b013e31819dac6}}.
\item\label{taxref:T153} Kazlauskaite R, Soni S, Evans AT, et al. Accuracy of self-monitored blood glucose in type 2 diabetes. \emph{Diabetes technology \& therapeutics}, 11(6):385-392. 2009. \href{https://doi.org/10.1089/dia.2008.0111}{doi:\nolinkurl{10.1089/dia.2008.0111}}.
\item\label{taxref:T154} Keck PE Jr, McElroy SL, Strakowski SM, et al. Compliance with maintenance treatment in bipolar disorder. \emph{Psychopharmacology bulletin}, 33(1):87-91. 1997. \href{https://pubmed.ncbi.nlm.nih.gov/9133756/}{Online source}.
\item\label{taxref:T155} Kessels RP. Patients' memory for medical information. \emph{Journal of the Royal Society of Medicine}, 96(5):219-222. 2003. \href{https://doi.org/10.1177/014107680309600504}{doi:\nolinkurl{10.1177/014107680309600504}}.
\item\label{taxref:T156} KFF. KFF Health Misinformation Tracking Poll: Artificial Intelligence and Health Information. 2024. \href{https://www.kff.org/health-misinformation-and-trust/poll-finding/kff-health-misinformation-tracking-poll-artificial-intelligence-and-health-information/}{Online source}.
\item\label{taxref:T157} Khasawneh FA, Slaton MA, Katzen SL, et al. The prevalence and reliability of self-reported penicillin allergy in a community hospital. \emph{International journal of general medicine}, 6:905-909. 2013. \href{https://doi.org/10.2147/ijgm.s54559}{doi:\nolinkurl{10.2147/ijgm.s54559}}.
\item\label{taxref:T158} Kim TM, Luo L, Kim SE, et al. The Doctor Will Agree With You Now: Sycophancy of Large Language Models in Multi-Turn Medical Conversations. \emph{Proceedings of the 1st Workshop on Linguistic Analysis for Health (HeaLing 2026)}, pp. 19-34. 2026. \href{https://doi.org/10.18653/v1/2026.healing-1.2}{doi:\nolinkurl{10.18653/v1/2026.healing-1.2}}.
\item\label{taxref:T159} Kirby K, Voss S, Benger J, et al. A conversation analytical study of call openings in Emergency Medical Service calls where the patient is at imminent risk of out-of-hospital cardiac arrest. \emph{Resuscitation plus}, 19:100706. 2024. \href{https://doi.org/10.1016/j.resplu.2024.100706}{doi:\nolinkurl{10.1016/j.resplu.2024.100706}}.
\item\label{taxref:T160} Koenig CJ. Patient resistance as agency in treatment decisions. \emph{Social science \& medicine (1982)}, 72(7):1105-1114. 2011. \href{https://doi.org/10.1016/j.socscimed.2011.02.010}{doi:\nolinkurl{10.1016/j.socscimed.2011.02.010}}.
\item\label{taxref:T161} Kool M, Bastiaannet E, Van de Velde CJH, et al. Reliability of Self-reported Treatment Data by Patients With Breast Cancer Compared With Medical Record Data. \emph{Clinical breast cancer}, 18(3):234-238. 2018. \href{https://doi.org/10.1016/j.clbc.2017.08.005}{doi:\nolinkurl{10.1016/j.clbc.2017.08.005}}.
\item\label{taxref:T162} Kravitz RL, Bell RA, Franz CE. A taxonomy of requests by patients (TORP): a new system for understanding clinical negotiation in office practice. \emph{The Journal of family practice}, 48(11):872-878. 1999. \href{https://pubmed.ncbi.nlm.nih.gov/10907624/}{Online source}.
\item\label{taxref:T163} Kravitz RL, Bell RA, Azari R, et al. Direct observation of requests for clinical services in office practice: what do patients want and do they get it?. \emph{Archives of internal medicine}, 163(14):1673-1681. 2003. \href{https://doi.org/10.1001/archinte.163.14.1673}{doi:\nolinkurl{10.1001/archinte.163.14.1673}}.
\item\label{taxref:T164} Kravitz RL, Epstein RM, Feldman MD, et al. Influence of patients' requests for direct-to-consumer advertised antidepressants: a randomized controlled trial. \emph{JAMA}, 293(16):1995-2002. 2005. \href{https://doi.org/10.1001/jama.293.16.1995}{doi:\nolinkurl{10.1001/jama.293.16.1995}}.
\item\label{taxref:T165} Kroenke K, Mangelsdorff AD. Common symptoms in ambulatory care: incidence, evaluation, therapy, and outcome. \emph{The American journal of medicine}, 86(3):262-266. 1989. \href{https://doi.org/10.1016/0002-9343(89)90293-3}{doi:\nolinkurl{10.1016/0002-9343(89)90293-3}}.
\item\label{taxref:T166} Kroenke K, Spitzer RL, Williams JB, et al. Physical symptoms in primary care. Predictors of psychiatric disorders and functional impairment. \emph{Archives of family medicine}, 3(9):774-779. 1994. \href{https://doi.org/10.1001/archfami.3.9.774}{doi:\nolinkurl{10.1001/archfami.3.9.774}}.
\item\label{taxref:T167} Krogh AB, Larsson B, Salvesen Ø, et al. Assessment of headache characteristics in a general adolescent population: a comparison between retrospective interviews and prospective diary recordings. \emph{The journal of headache and pain}, 17:14. 2016. \href{https://doi.org/10.1186/s10194-016-0602-4}{doi:\nolinkurl{10.1186/s10194-016-0602-4}}.
\item\label{taxref:T168} Kushida S, Kawashima M, Abe T. Why this clinic now? A context-sensitive aspect of accounting for visits. \emph{Social science \& medicine (1982)}, 265:113278. 2020. \href{https://doi.org/10.1016/j.socscimed.2020.113278}{doi:\nolinkurl{10.1016/j.socscimed.2020.113278}}.
\item\label{taxref:T169} Land V, Pino M. Patient cues about end-of-life matters: An observational study of palliative care consultations using conversation analysis. \emph{Patient education and counseling}, 139:109243. 2025. \href{https://doi.org/10.1016/j.pec.2025.109243}{doi:\nolinkurl{10.1016/j.pec.2025.109243}}.
\item\label{taxref:T170} Langewitz W, Denz M, Keller A, et al. Spontaneous talking time at start of consultation in outpatient clinic: cohort study. \emph{BMJ (Clinical research ed.)}, 325(7366):682-683. 2002. \href{https://doi.org/10.1136/bmj.325.7366.682}{doi:\nolinkurl{10.1136/bmj.325.7366.682}}.
\item\label{taxref:T171} Laws MB, Lee Y, Taubin T, et al. Factors associated with patient recall of key information in ambulatory specialty care visits: Results of an innovative methodology. \emph{PloS one}, 13(2):e0191940. 2018. \href{https://doi.org/10.1371/journal.pone.0191940}{doi:\nolinkurl{10.1371/journal.pone.0191940}}.
\item\label{taxref:T172} Lehmann V, Smets EMA, de Jong M, et al. Patient-provider communication during second opinion consultations in oncology. \emph{Patient education and counseling}, 104(10):2490-2497. 2021. \href{https://doi.org/10.1016/j.pec.2021.03.011}{doi:\nolinkurl{10.1016/j.pec.2021.03.011}}.
\item\label{taxref:T173} Leigh RJ, Turnberg LA. Faecal incontinence: the unvoiced symptom. \emph{Lancet (London, England)}, 1(8285):1349-1351. 1982. \href{https://doi.org/10.1016/s0140-6736(82)92413-8}{doi:\nolinkurl{10.1016/s0140-6736(82)92413-8}}.
\item\label{taxref:T174} Lerner EB, Jehle DV, Janicke DM, et al. Medical communication: do our patients understand?. \emph{The American journal of emergency medicine}, 18(7):764-766. 2000. \href{https://doi.org/10.1053/ajem.2000.18040}{doi:\nolinkurl{10.1053/ajem.2000.18040}}.
\item\label{taxref:T175} Levy AG, Scherer AM, Zikmund-Fisher BJ, et al. Prevalence of and Factors Associated With Patient Nondisclosure of Medically Relevant Information to Clinicians. \emph{JAMA network open}, 1(7):e185293. 2018. \href{https://doi.org/10.1001/jamanetworkopen.2018.5293}{doi:\nolinkurl{10.1001/jamanetworkopen.2018.5293}}.
\item\label{taxref:T176} Levy AG, Scherer AM, Zikmund-Fisher BJ, et al. Assessment of Patient Nondisclosures to Clinicians of Experiencing Imminent Threats. \emph{JAMA network open}, 2(8):e199277. 2019. \href{https://doi.org/10.1001/jamanetworkopen.2019.9277}{doi:\nolinkurl{10.1001/jamanetworkopen.2019.9277}}.
\item\label{taxref:T177} Leydon GM, Boulton M, Moynihan C, et al. Cancer patients' information needs and information seeking behaviour: in depth interview study. \emph{BMJ (Clinical research ed.)}, 320(7239):909-913. 2000. \href{https://doi.org/10.1136/bmj.320.7239.909}{doi:\nolinkurl{10.1136/bmj.320.7239.909}}.
\item\label{taxref:T178} Lincoln TM, Lüllmann E, Rief W. Correlates and long-term consequences of poor insight in patients with schizophrenia. A systematic review. \emph{Schizophrenia bulletin}, 33(6):1324-1342. 2007. \href{https://doi.org/10.1093/schbul/sbm002}{doi:\nolinkurl{10.1093/schbul/sbm002}}.
\item\label{taxref:T179} Lipkus IM, Samsa G, Rimer BK. General performance on a numeracy scale among highly educated samples. \emph{Medical decision making : an international journal of the Society for Medical Decision Making}, 21(1):37-44. 2001. \href{https://doi.org/10.1177/0272989x0102100105}{doi:\nolinkurl{10.1177/0272989x0102100105}}.
\item\label{taxref:T180} Llanwarne N, Newbould J, Burt J, et al. Wasting the doctor's time? A video-elicitation interview study with patients in primary care. \emph{Social science \& medicine (1982)}, 176:113-122. 2017. \href{https://doi.org/10.1016/j.socscimed.2017.01.025}{doi:\nolinkurl{10.1016/j.socscimed.2017.01.025}}.
\item\label{taxref:T181} Luo X, Jiang X, Wu J. MedDialBench: Benchmarking LLM Diagnostic Robustness under Parametric Adversarial Patient Behaviors. \emph{arXiv:2604.06846}. 2026. \href{https://arxiv.org/abs/2604.06846}{Online source}.
\item\label{taxref:T182} Ly DP, Shekelle PG, Song Z. Evidence for Anchoring Bias During Physician Decision-Making. \emph{JAMA internal medicine}, 183(8):818-823. 2023. \href{https://doi.org/10.1001/jamainternmed.2023.2366}{doi:\nolinkurl{10.1001/jamainternmed.2023.2366}}.
\item\label{taxref:T183} Maes KA, Ruppanner JA, Imfeld-Isenegger TL, et al. Dispensing of Prescribed Medicines in Swiss Community Pharmacies-Observed Counselling Activities. \emph{Pharmacy (Basel, Switzerland)}, 7(1):E1. 2018. \href{https://doi.org/10.3390/pharmacy7010001}{doi:\nolinkurl{10.3390/pharmacy7010001}}.
\item\label{taxref:T184} Makaryus AN, Friedman EA. Patients' understanding of their treatment plans and diagnosis at discharge. \emph{Mayo Clinic proceedings}, 80(8):991-994. 2005. \href{https://doi.org/10.4065/80.8.991}{doi:\nolinkurl{10.4065/80.8.991}}.
\item\label{taxref:T185} Mamede S, van Gog T, van den Berge K, et al. Why do doctors make mistakes? A study of the role of salient distracting clinical features. \emph{Academic medicine : journal of the Association of American Medical Colleges}, 89(1):114-120. 2014. \href{https://doi.org/10.1097/acm.0000000000000077}{doi:\nolinkurl{10.1097/acm.0000000000000077}}.
\item\label{taxref:T186} Mamede S, Van Gog T, Schuit SC, et al. Why patients' disruptive behaviours impair diagnostic reasoning: a randomised experiment. \emph{BMJ quality \& safety}, 26(1):13-18. 2017. \href{https://doi.org/10.1136/bmjqs-2015-005065}{doi:\nolinkurl{10.1136/bmjqs-2015-005065}}.
\item\label{taxref:T187} Mangione-Smith R, Elliott MN, Stivers T, et al. Racial/ethnic variation in parent expectations for antibiotics: implications for public health campaigns. \emph{Pediatrics}, 113(5):e385-94. 2004. \href{https://doi.org/10.1542/peds.113.5.e385}{doi:\nolinkurl{10.1542/peds.113.5.e385}}.
\item\label{taxref:T188} Marvel MK, Epstein RM, Flowers K, et al. Soliciting the patient's agenda: have we improved?. \emph{JAMA}, 281(3):283-287. 1999. \href{https://doi.org/10.1001/jama.281.3.283}{doi:\nolinkurl{10.1001/jama.281.3.283}}.
\item\label{taxref:T189} Matthias MS, Krebs EE, Collins LA, et al. "I'm not abusing or anything": patient-physician communication about opioid treatment in chronic pain. \emph{Patient education and counseling}, 93(2):197-202. 2013. \href{https://doi.org/10.1016/j.pec.2013.06.021}{doi:\nolinkurl{10.1016/j.pec.2013.06.021}}.
\item\label{taxref:T190} Mazze RS, Shamoon H, Pasmantier R, et al. Reliability of blood glucose monitoring by patients with diabetes mellitus. \emph{The American journal of medicine}, 77(2):211-217. 1984. \href{https://doi.org/10.1016/0002-9343(84)90693-4}{doi:\nolinkurl{10.1016/0002-9343(84)90693-4}}.
\item\label{taxref:T191} McArthur A. Getting pain on the table in primary care physical exams. \emph{Social science \& medicine (1982)}, 200:190-198. 2018. \href{https://doi.org/10.1016/j.socscimed.2018.01.012}{doi:\nolinkurl{10.1016/j.socscimed.2018.01.012}}.
\item\label{taxref:T192} McArthur A. Pain and the collision of expertise in primary care physical exams. \emph{Discourse Studies}, 21(5):522-539. 2019. \href{https://doi.org/10.1177/1461445619846707}{doi:\nolinkurl{10.1177/1461445619846707}}.
\item\label{taxref:T193} McCabe R, Sterno I, Priebe S, et al. How do healthcare professionals interview patients to assess suicide risk?. \emph{BMC psychiatry}, 17(1):122. 2017. \href{https://doi.org/10.1186/s12888-017-1212-7}{doi:\nolinkurl{10.1186/s12888-017-1212-7}}.
\item\label{taxref:T194} McDonald IG, Daly J, Jelinek VM, et al. Opening Pandora's box: the unpredictability of reassurance by a normal test result. \emph{BMJ (Clinical research ed.)}, 313(7053):329-332. 1996. \href{https://doi.org/10.1136/bmj.313.7053.329}{doi:\nolinkurl{10.1136/bmj.313.7053.329}}.
\item\label{taxref:T195} McDonald DC, Carlson KE. Estimating the prevalence of opioid diversion by "doctor shoppers" in the United States. \emph{PloS one}, 8(7):e69241. 2013. \href{https://doi.org/10.1371/journal.pone.0069241}{doi:\nolinkurl{10.1371/journal.pone.0069241}}.
\item\label{taxref:T196} McNeely J, Kumar PC, Rieckmann T, et al. Barriers and facilitators affecting the implementation of substance use screening in primary care clinics: a qualitative study of patients, providers, and staff. \emph{Addiction science \& clinical practice}, 13(1):8. 2018. \href{https://doi.org/10.1186/s13722-018-0110-8}{doi:\nolinkurl{10.1186/s13722-018-0110-8}}.
\item\label{taxref:T197} Means B, Swan GE, Jobe JB, et al. Autobiographical Memory for Health-Related Events. \emph{National Center for Health Statistics, Vital and Health Statistics, Series 6, No. 2}, pp. 1-37. 1989. \href{https://stacks.cdc.gov/view/cdc/6145}{Online source}.
\item\label{taxref:T198} Means B, Loftus EF. When personal history repeats itself: Decomposing memories for recurring events. \emph{Applied Cognitive Psychology}, 5(4):297-318. 1991. \href{https://doi.org/10.1002/acp.2350050402}{doi:\nolinkurl{10.1002/acp.2350050402}}.
\item\label{taxref:T199} Mengden T, Hernandez Medina RM, Beltran B, et al. Reliability of reporting self-measured blood pressure values by hypertensive patients. \emph{American journal of hypertension}, 11(12):1413-1417. 1998. \href{https://doi.org/10.1016/s0895-7061(98)00241-6}{doi:\nolinkurl{10.1016/s0895-7061(98)00241-6}}.
\item\label{taxref:T200} Menold N. Double Barreled Questions: An Analysis of the Similarity of Elements and Effects on Measurement Quality. \emph{Journal of Official Statistics}, 36(4):855-886. 2020. \href{https://doi.org/10.2478/jos-2020-0041}{doi:\nolinkurl{10.2478/jos-2020-0041}}.
\item\label{taxref:T201} Meyer D, Leventhal H, Gutmann M. Common-sense models of illness: the example of hypertension. \emph{Health psychology : official journal of the Division of Health Psychology, American Psychological Association}, 4(2):115-135. 1985. \href{https://doi.org/10.1037//0278-6133.4.2.115}{doi:\nolinkurl{10.1037//0278-6133.4.2.115}}.
\item\label{taxref:T202} Meyer C, Stern M, Woolley W, et al. How reliable are patient-completed medication reconciliation forms compared with pharmacy lists?. \emph{The American Journal of Emergency Medicine}, 30(7):1048-1054. 2012. \href{https://doi.org/10.1016/j.ajem.2011.06.038}{doi:\nolinkurl{10.1016/j.ajem.2011.06.038}}.
\item\label{taxref:T203} Meyer AND, Giardina TD, Spitzmueller C, et al. Patient Perspectives on the Usefulness of an Artificial Intelligence-Assisted Symptom Checker: Cross-Sectional Survey Study. \emph{Journal of medical Internet research}, 22(1):e14679. 2020. \href{https://doi.org/10.2196/14679}{doi:\nolinkurl{10.2196/14679}}.
\item\label{taxref:T204} Meyer HM, Gomersall SR, Giguere DY, et al. "I was bad." Morality in Dietary Case-Taking: A Conversation Analytic Study. \emph{Health communication}, pp. 1-14. 2026. \href{https://doi.org/10.1080/10410236.2026.2678932}{doi:\nolinkurl{10.1080/10410236.2026.2678932}}.
\item\label{taxref:T205} Miller SM. Monitoring versus blunting styles of coping with cancer influence the information patients want and need about their disease. Implications for cancer screening and management. \emph{Cancer}, 76(2):167-177. 1995. \href{https://doi.org/10.1002/1097-0142(19950715)76:2<167::aid-cncr2820760203>3.0.co;2-k}{doi:\nolinkurl{10.1002/1097-0142(19950715)76:2<167::aid-cncr2820760203>3.0.co;2-k}}.
\item\label{taxref:T206} Mintzes B, Barer ML, Kravitz RL, et al. Influence of direct to consumer pharmaceutical advertising and patients' requests on prescribing decisions: two site cross sectional survey. \emph{BMJ (Clinical research ed.)}, 324(7332):278-279. 2002. \href{https://doi.org/10.1136/bmj.324.7332.278}{doi:\nolinkurl{10.1136/bmj.324.7332.278}}.
\item\label{taxref:T207} Modes ME, Ejem DB, Welsh W, et al. Exploring Racial Differences in Family Expressions of Emotion and Clinician Empathy in ICU Family Meetings. \emph{CHEST critical care}, 3:100186. 2025. \href{https://doi.org/10.1016/j.chstcc.2025.100186}{doi:\nolinkurl{10.1016/j.chstcc.2025.100186}}.
\item\label{taxref:T208} Mondloch MV, Cole DC, Frank JW. Does how you do depend on how you think you'll do? A systematic review of the evidence for a relation between patients' recovery expectations and health outcomes. \emph{CMAJ : Canadian Medical Association journal = journal de l'Association medicale canadienne}, 165(2):174-179. 2001. \href{https://pubmed.ncbi.nlm.nih.gov/11501456/}{Online source}.
\item\label{taxref:T209} Moreira ED Jr, Brock G, Glasser DB, et al. Help-seeking behaviour for sexual problems: the global study of sexual attitudes and behaviors. \emph{International journal of clinical practice}, 59(1):6-16. 2005. \href{https://doi.org/10.1111/j.1742-1241.2005.00382.x}{doi:\nolinkurl{10.1111/j.1742-1241.2005.00382.x}}.
\item\label{taxref:T210} Moret L, Anthoine E, Aubert-Wastiaux H, et al. TOPICOP©: a new scale evaluating topical corticosteroid phobia among atopic dermatitis outpatients and their parents. \emph{PloS one}, 8(10):e76493. 2013. \href{https://doi.org/10.1371/journal.pone.0076493}{doi:\nolinkurl{10.1371/journal.pone.0076493}}.
\item\label{taxref:T211} Murtagh GM, Thomas AL, Furber L. Does the delivery of diagnostic news affect the likelihood of whether or not patients ask questions about the results? A conversation analytical study. \emph{Health expectations : an international journal of public participation in health care and health policy}, 21(6):1002-1012. 2018. \href{https://doi.org/10.1111/hex.12693}{doi:\nolinkurl{10.1111/hex.12693}}.
\item\label{taxref:T212} National Council on Patient Information and Education. What questions should I ask my doctor or pharmacist about any medicine prescribed or recommended for me?. \emph{U.S. Office of Personnel Management}. \href{https://www.opm.gov/frequently-asked-questions/insure-faq/health/what-questions-should-i-ask-my-doctor-or-pharmacist-about-any-medicine-prescribed-or-recommended-for-me-courtesy-of-the-national-council-on-patient-information-and-education/}{Online source}.
\item\label{taxref:T213} Newman-Toker DE, Cannon LM, Stofferahn ME, et al. Imprecision in patient reports of dizziness symptom quality: a cross-sectional study conducted in an acute care setting. \emph{Mayo Clinic proceedings}, 82(11):1329-1340. 2007. \href{https://doi.org/10.4065/82.11.1329}{doi:\nolinkurl{10.4065/82.11.1329}}.
\item\label{taxref:T214} Ng CJ, Lai PS, Lee YK, et al. Barriers and facilitators to starting insulin in patients with type 2 diabetes: a systematic review. \emph{International journal of clinical practice}, 69(10):1050-1070. 2015. \href{https://doi.org/10.1111/ijcp.12691}{doi:\nolinkurl{10.1111/ijcp.12691}}.
\item\label{taxref:T215} Nga do TT, Chuc NT, Hoa NP, et al. Antibiotic sales in rural and urban pharmacies in northern Vietnam: an observational study. \emph{BMC pharmacology \& toxicology}, 15:6. 2014. \href{https://doi.org/10.1186/2050-6511-15-6}{doi:\nolinkurl{10.1186/2050-6511-15-6}}.
\item\label{taxref:T216} Ni H, Nauman D, Burgess D, et al. Factors influencing knowledge of and adherence to self-care among patients with heart failure. \emph{Archives of internal medicine}, 159(14):1613-1619. 1999. \href{https://doi.org/10.1001/archinte.159.14.1613}{doi:\nolinkurl{10.1001/archinte.159.14.1613}}.
\item\label{taxref:T217} Niederdeppe J, Levy AG. Fatalistic beliefs about cancer prevention and three prevention behaviors. \emph{Cancer epidemiology, biomarkers \& prevention : a publication of the American Association for Cancer Research, cosponsored by the American Society of Preventive Oncology}, 16(5):998-1003. 2007. \href{https://doi.org/10.1158/1055-9965.epi-06-0608}{doi:\nolinkurl{10.1158/1055-9965.epi-06-0608}}.
\item\label{taxref:T218} Nimnuan C, Hotopf M, Wessely S. Medically unexplained symptoms: an epidemiological study in seven specialities. \emph{Journal of psychosomatic research}, 51(1):361-367. 2001. \href{https://doi.org/10.1016/s0022-3999(01)00223-9}{doi:\nolinkurl{10.1016/s0022-3999(01)00223-9}}.
\item\label{taxref:T219} Noble PC, Conditt MA, Cook KF, et al. The John Insall Award: Patient expectations affect satisfaction with total knee arthroplasty. \emph{Clinical orthopaedics and related research}, 452:35-43. 2006. \href{https://doi.org/10.1097/01.blo.0000238825.63648.1e}{doi:\nolinkurl{10.1097/01.blo.0000238825.63648.1e}}.
\item\label{taxref:T220} Okura Y, Urban LH, Mahoney DW, et al. Agreement between self-report questionnaires and medical record data was substantial for diabetes, hypertension, myocardial infarction and stroke but not for heart failure. \emph{Journal of clinical epidemiology}, 57(10):1096-1103. 2004. \href{https://doi.org/10.1016/j.jclinepi.2004.04.005}{doi:\nolinkurl{10.1016/j.jclinepi.2004.04.005}}.
\item\label{taxref:T221} Olsson E, Ingman P, Ahmed B, et al. Pharmacist-patient communication in Swedish community pharmacies. \emph{Research in social \& administrative pharmacy : RSAP}, 10(1):149-155. 2014. \href{https://doi.org/10.1016/j.sapharm.2013.03.001}{doi:\nolinkurl{10.1016/j.sapharm.2013.03.001}}.
\item\label{taxref:T222} Opel DJ, Heritage J, Taylor JA, et al. The architecture of provider-parent vaccine discussions at health supervision visits. \emph{Pediatrics}, 132(6):1037-1046. 2013. \href{https://doi.org/10.1542/peds.2013-2037}{doi:\nolinkurl{10.1542/peds.2013-2037}}.
\item\label{taxref:T223} Paoletti I. Operators managing callers' sense of urgency in calls to the medical emergency number. \emph{Pragmatics}, pp. 671-695. 2012. \href{https://doi.org/10.1075/prag.22.4.06pao}{doi:\nolinkurl{10.1075/prag.22.4.06pao}}.
\item\label{taxref:T224} Parikh NS, Parker RM, Nurss JR, et al. Shame and health literacy: the unspoken connection. \emph{Patient education and counseling}, 27(1):33-39. 1996. \href{https://doi.org/10.1016/0738-3991(95)00787-3}{doi:\nolinkurl{10.1016/0738-3991(95)00787-3}}.
\item\label{taxref:T225} Paskins Z, Sanders T, Croft PR, et al. Non-disclosure of symptoms in primary care: an observational study. \emph{Family practice}, 35(6):706-711. 2018. \href{https://doi.org/10.1093/fampra/cmy023}{doi:\nolinkurl{10.1093/fampra/cmy023}}.
\item\label{taxref:T226} Pastorino S, Richards M, Hardy R, et al. Validation of self-reported diagnosis of diabetes in the 1946 British birth cohort. \emph{Primary care diabetes}, 9(5):397-400. 2015. \href{https://doi.org/10.1016/j.pcd.2014.05.003}{doi:\nolinkurl{10.1016/j.pcd.2014.05.003}}.
\item\label{taxref:T227} Pattenden J, Watt I, Lewin RJ, et al. Decision making processes in people with symptoms of acute myocardial infarction: qualitative study. \emph{BMJ (Clinical research ed.)}, 324(7344):1006-1009. 2002. \href{https://doi.org/10.1136/bmj.324.7344.1006}{doi:\nolinkurl{10.1136/bmj.324.7344.1006}}.
\item\label{taxref:T228} Payne R, Clarke A, Swann N, et al. Patient safety in remote primary care encounters: multimethod qualitative study combining Safety I and Safety II analysis. \emph{BMJ quality \& safety}, 33(9):573-586. 2024. \href{https://doi.org/10.1136/bmjqs-2023-016674}{doi:\nolinkurl{10.1136/bmjqs-2023-016674}}.
\item\label{taxref:T229} Peck BM, Ubel PA, Roter DL, et al. Do unmet expectations for specific tests, referrals, and new medications reduce patients' satisfaction?. \emph{Journal of general internal medicine}, 19(11):1080-1087. 2004. \href{https://doi.org/10.1111/j.1525-1497.2004.30436.x}{doi:\nolinkurl{10.1111/j.1525-1497.2004.30436.x}}.
\item\label{taxref:T230} Peters S, Rogers A, Salmon P, et al. What do patients choose to tell their doctors? Qualitative analysis of potential barriers to reattributing medically unexplained symptoms. \emph{Journal of general internal medicine}, 24(4):443-449. 2009. \href{https://doi.org/10.1007/s11606-008-0872-x}{doi:\nolinkurl{10.1007/s11606-008-0872-x}}.
\item\label{taxref:T231} Peyrot M, Rubin RR, Kruger DF, et al. Correlates of insulin injection omission. \emph{Diabetes care}, 33(2):240-245. 2010. \href{https://doi.org/10.2337/dc09-1348}{doi:\nolinkurl{10.2337/dc09-1348}}.
\item\label{taxref:T232} Phillip D, Lyngberg A, Jensen R. Assessment of headache diagnosis. A comparative population study of a clinical interview with a diagnostic headache diary. \emph{Cephalalgia : an international journal of headache}, 27(1):1-8. 2007. \href{https://doi.org/10.1111/j.1468-2982.2007.01239.x}{doi:\nolinkurl{10.1111/j.1468-2982.2007.01239.x}}.
\item\label{taxref:T233} Phipps AI, Buist DS. Validation of self-reported history of hysterectomy and oophorectomy among women in an integrated group practice setting. \emph{Menopause (New York, N.Y.)}, 16(3):576-581. 2009. \href{https://doi.org/10.1097/gme.0b013e31818ffe28}{doi:\nolinkurl{10.1097/gme.0b013e31818ffe28}}.
\item\label{taxref:T234} Pieterse AH, van Dulmen AM, Ausems MG, et al. Communication in cancer genetic counselling: does it reflect counselees' previsit needs and preferences?. \emph{British journal of cancer}, 92(9):1671-1678. 2005. \href{https://doi.org/10.1038/sj.bjc.6602570}{doi:\nolinkurl{10.1038/sj.bjc.6602570}}.
\item\label{taxref:T235} Pilnick A, Coleman T. Death, depression and 'defensive expansion': closing down smoking as an issue for discussion in GP consultations. \emph{Social science \& medicine (1982)}, 62(10):2500-2512. 2006. \href{https://doi.org/10.1016/j.socscimed.2005.10.031}{doi:\nolinkurl{10.1016/j.socscimed.2005.10.031}}.
\item\label{taxref:T236} Pound P, Britten N, Morgan M, et al. Resisting medicines: a synthesis of qualitative studies of medicine taking. \emph{Social science \& medicine (1982)}, 61(1):133-155. 2005. \href{https://doi.org/10.1016/j.socscimed.2004.11.063}{doi:\nolinkurl{10.1016/j.socscimed.2004.11.063}}.
\item\label{taxref:T237} Prior AJ, Drake-Lee AB. Auditing the reliability of recall of patients for minor surgical procedures. \emph{Clinical otolaryngology and allied sciences}, 16(4):373-375. 1991. \href{https://doi.org/10.1111/j.1365-2273.1991.tb00952.x}{doi:\nolinkurl{10.1111/j.1365-2273.1991.tb00952.x}}.
\item\label{taxref:T238} Purcell N, Usman H, Woodruff N, et al. When clinicians and patients disagree on vaccination: what primary care clinicians can learn from COVID-19-vaccine-hesitant patients about communication, trust, and relationships in healthcare. \emph{BMC primary care}, 25(1):412. 2024. \href{https://doi.org/10.1186/s12875-024-02665-1}{doi:\nolinkurl{10.1186/s12875-024-02665-1}}.
\item\label{taxref:T239} Purc-Stephenson RJ, Thrasher C. Patient compliance with telephone triage recommendations: a meta-analytic review. \emph{Patient education and counseling}, 87(2):135-142. 2012. \href{https://doi.org/10.1016/j.pec.2011.08.019}{doi:\nolinkurl{10.1016/j.pec.2011.08.019}}.
\item\label{taxref:T240} Pushkar D, Basevitz P, Arbuckle T, et al. Social behavior and off-target verbosity in elderly people. \emph{Psychology and aging}, 15(2):361-374. 2000. \href{https://doi.org/10.1037//0882-7974.15.2.361}{doi:\nolinkurl{10.1037//0882-7974.15.2.361}}.
\item\label{taxref:T241} Puspitasari HP, Aslani P, Krass I. Pharmacists' and consumers' viewpoints on counselling on prescription medicines in Australian community pharmacies. \emph{The International journal of pharmacy practice}, 18(4):202-208. 2010. \href{https://doi.org/10.1111/j.2042-7174.2010.00041.x}{doi:\nolinkurl{10.1111/j.2042-7174.2010.00041.x}}.
\item\label{taxref:T242} Qiao S, Zhou G, Li X. Disclosure of Same-Sex Behaviors to Health-care Providers and Uptake of HIV Testing for Men Who Have Sex With Men: A Systematic Review. \emph{American journal of men's health}, 12(5):1197-1214. 2018. \href{https://doi.org/10.1177/1557988318784149}{doi:\nolinkurl{10.1177/1557988318784149}}.
\item\label{taxref:T243} Rauscher GH, Johnson TP, Cho YI, et al. Accuracy of self-reported cancer-screening histories: a meta-analysis. \emph{Cancer epidemiology, biomarkers \& prevention : a publication of the American Association for Cancer Research, cosponsored by the American Society of Preventive Oncology}, 17(4):748-757. 2008. \href{https://doi.org/10.1158/1055-9965.epi-07-2629}{doi:\nolinkurl{10.1158/1055-9965.epi-07-2629}}.
\item\label{taxref:T244} Raymond G. Grammar and Social Organization: Yes/No Interrogatives and the Structure of Responding. \emph{American Sociological Review}, 68(6):939-967. 2003. \href{https://doi.org/10.1177/000312240306800607}{doi:\nolinkurl{10.1177/000312240306800607}}.
\item\label{taxref:T245} Reblin M, Clayton MF, Xu J, et al. Caregiver, patient, and nurse visit communication patterns in cancer home hospice. \emph{Psycho-oncology}, 26(12):2285-2293. 2017. \href{https://doi.org/10.1002/pon.4361}{doi:\nolinkurl{10.1002/pon.4361}}.
\item\label{taxref:T246} Richards JE, Whiteside U, Ludman EJ, et al. Understanding Why Patients May Not Report Suicidal Ideation at a Health Care Visit Prior to a Suicide Attempt: A Qualitative Study. \emph{Psychiatric services (Washington, D.C.)}, 70(1):40-45. 2019. \href{https://doi.org/10.1176/appi.ps.201800342}{doi:\nolinkurl{10.1176/appi.ps.201800342}}.
\item\label{taxref:T247} Rief W, Avorn J, Barsky AJ. Medication-attributed adverse effects in placebo groups: implications for assessment of adverse effects. \emph{Archives of internal medicine}, 166(2):155-160. 2006. \href{https://doi.org/10.1001/archinte.166.2.155}{doi:\nolinkurl{10.1001/archinte.166.2.155}}.
\item\label{taxref:T248} Ring A, Dowrick C, Humphris G, et al. Do patients with unexplained physical symptoms pressurise general practitioners for somatic treatment? A qualitative study. \emph{BMJ (Clinical research ed.)}, 328(7447):1057. 2004. \href{https://doi.org/10.1136/bmj.38057.622639.ee}{doi:\nolinkurl{10.1136/bmj.38057.622639.ee}}.
\item\label{taxref:T249} Ring A, Dowrick CF, Humphris GM, et al. The somatising effect of clinical consultation: what patients and doctors say and do not say when patients present medically unexplained physical symptoms. \emph{Social science \& medicine (1982)}, 61(7):1505-1515. 2005. \href{https://doi.org/10.1016/j.socscimed.2005.03.014}{doi:\nolinkurl{10.1016/j.socscimed.2005.03.014}}.
\item\label{taxref:T250} Robinson JD. An interactional structure of medical activities during acute visits and its implications for patients' participation. \emph{Health communication}, 15(1):27-57. 2003. \href{https://doi.org/10.1207/s15327027hc1501_2}{doi:\nolinkurl{10.1207/s15327027hc1501_2}}.
\item\label{taxref:T251} Robinson JD, Heritage J. The structure of patients' presenting concerns: the completion relevance of current symptoms. \emph{Social science \& medicine (1982)}, 61(2):481-493. 2005. \href{https://doi.org/10.1016/j.socscimed.2004.12.004}{doi:\nolinkurl{10.1016/j.socscimed.2004.12.004}}.
\item\label{taxref:T252} Robinson JD, Heritage J. How patients understand physicians' solicitations of additional concerns: implications for up-front agenda setting in primary care. \emph{Health communication}, 31(4):434-444. 2016. \href{https://doi.org/10.1080/10410236.2014.960060}{doi:\nolinkurl{10.1080/10410236.2014.960060}}.
\item\label{taxref:T253} Rodríguez MA, Sheldon WR, Bauer HM, et al. The factors associated with disclosure of intimate partner abuse to clinicians. \emph{The Journal of family practice}, 50(4):338-344. 2001. \href{https://pubmed.ncbi.nlm.nih.gov/11309220/}{Online source}.
\item\label{taxref:T254} Roh H, Park KH, Park SY. Verbal communication of students with high patient-physician interaction scores in a clinical performance examination assessed by standardized patients. \emph{Korean journal of medical education}, 29(4):241-251. 2017. \href{https://doi.org/10.3946/kjme.2017.70}{doi:\nolinkurl{10.3946/kjme.2017.70}}.
\item\label{taxref:T255} Rosenfeld KE, Wenger NS, Phillips RS, et al. Factors associated with change in resuscitation preference of seriously ill patients. The SUPPORT Investigators. Study to Understand Prognoses and Preferences for Outcomes and Risks of Treatments. \emph{Archives of internal medicine}, 156(14):1558-1564. 1996. \href{https://doi.org/10.1001/archinte.1996.00440130104011}{doi:\nolinkurl{10.1001/archinte.1996.00440130104011}}.
\item\label{taxref:T256} Roter D, Larson S. The Roter interaction analysis system (RIAS): Utility and flexibility for analysis of medical interactions. \emph{Patient Education and Counseling}, 46(4):243-251. 2002. \href{https://doi.org/10.1016/s0738-3991(02)00012-5}{doi:\nolinkurl{10.1016/s0738-3991(02)00012-5}}.
\item\label{taxref:T257} Roter DL. Patient participation in the patient-provider interaction: the effects of patient question asking on the quality of interaction, satisfaction and compliance. \emph{Health education monographs}, 5(4):281-315. 1977. \href{https://doi.org/10.1177/109019817700500402}{doi:\nolinkurl{10.1177/109019817700500402}}.
\item\label{taxref:T258} Royer HR, Falk EC, Heidrich SM. Sexually transmitted disease testing misconceptions threaten the validity of self-reported testing history. \emph{Public health nursing (Boston, Mass.)}, 30(2):117-127. 2013. \href{https://doi.org/10.1111/phn.12013}{doi:\nolinkurl{10.1111/phn.12013}}.
\item\label{taxref:T259} Russell MB, Rasmussen BK, Brennum J, et al. Presentation of a new instrument: the diagnostic headache diary. \emph{Cephalalgia : an international journal of headache}, 12(6):369-374. 1992. \href{https://doi.org/10.1111/j.1468-2982.1992.00369.x}{doi:\nolinkurl{10.1111/j.1468-2982.1992.00369.x}}.
\item\label{taxref:T260} Ruusuvuori J, Lindfors P. Complaining about previous treatment in health care settings. \emph{Journal of Pragmatics}, 41(12):2415-2434. 2009. \href{https://doi.org/10.1016/j.pragma.2008.09.045}{doi:\nolinkurl{10.1016/j.pragma.2008.09.045}}.
\item\label{taxref:T261} Sacks H. On the preferences for agreement and contiguity in sequences in conversation. \emph{Talk and Social Organisation}, pp. 54-69. 1987. \href{https://doi.org/10.2307/jj.33169485.6}{doi:\nolinkurl{10.2307/jj.33169485.6}}.
\item\label{taxref:T262} Sager MA, Dunham NC, Schwantes A, et al. Measurement of activities of daily living in hospitalized elderly: a comparison of self-report and performance-based methods. \emph{Journal of the American Geriatrics Society}, 40(5):457-462. 1992. \href{https://doi.org/10.1111/j.1532-5415.1992.tb02011.x}{doi:\nolinkurl{10.1111/j.1532-5415.1992.tb02011.x}}.
\item\label{taxref:T263} Sahin A, Kara-Aksay A, Demir G, et al. Parental Attitudes About Lumbar Puncture in Children With Suspected Central Nervous System Infection. \emph{Pediatric emergency care}, 39(9):661-665. 2023. \href{https://doi.org/10.1097/pec.0000000000003015}{doi:\nolinkurl{10.1097/pec.0000000000003015}}.
\item\label{taxref:T264} Salisbury C, Procter S, Stewart K, et al. The content of general practice consultations: cross-sectional study based on video recordings. \emph{The British journal of general practice : the journal of the Royal College of General Practitioners}, 63(616):e751-9. 2013. \href{https://doi.org/10.3399/bjgp13x674431}{doi:\nolinkurl{10.3399/bjgp13x674431}}.
\item\label{taxref:T265} Salmon P, Wissow L, Carroll J, et al. Doctors' responses to patients with medically unexplained symptoms who seek emotional support: criticism or confrontation?. \emph{General hospital psychiatry}, 29(5):454-460. 2007. \href{https://doi.org/10.1016/j.genhosppsych.2007.06.003}{doi:\nolinkurl{10.1016/j.genhosppsych.2007.06.003}}.
\item\label{taxref:T266} Salmon P, Ring A, Humphris GM, et al. Primary care consultations about medically unexplained symptoms: how do patients indicate what they want?. \emph{Journal of general internal medicine}, 24(4):450-456. 2009. \href{https://doi.org/10.1007/s11606-008-0898-0}{doi:\nolinkurl{10.1007/s11606-008-0898-0}}.
\item\label{taxref:T267} Sarwar F, Crijns T, Ramtin S, et al. Patient symptom exaggeration is associated with communication effectiveness and trust. \emph{PEC innovation}, 1:100050. 2022. \href{https://doi.org/10.1016/j.pecinn.2022.100050}{doi:\nolinkurl{10.1016/j.pecinn.2022.100050}}.
\item\label{taxref:T268} Schillinger D, Piette J, Grumbach K, et al. Closing the loop: physician communication with diabetic patients who have low health literacy. \emph{Archives of internal medicine}, 163(1):83-90. 2003. \href{https://doi.org/10.1001/archinte.163.1.83}{doi:\nolinkurl{10.1001/archinte.163.1.83}}.
\item\label{taxref:T269} Schmid P, Rauber D, Betsch C, et al. Barriers of Influenza Vaccination Intention and Behavior - A Systematic Review of Influenza Vaccine Hesitancy, 2005 - 2016. \emph{PloS one}, 12(1):e0170550. 2017. \href{https://doi.org/10.1371/journal.pone.0170550}{doi:\nolinkurl{10.1371/journal.pone.0170550}}.
\item\label{taxref:T270} Schmidgall S, Ziaei R, Harris C, et al. AgentClinic: a multimodal agent benchmark to evaluate AI in simulated clinical environments. \emph{arXiv:2405.07960}. 2024. \href{https://arxiv.org/abs/2405.07960}{Online source}.
\item\label{taxref:T271} Schmidt HG, Van Gog T, Schuit SC, et al. Do patients' disruptive behaviours influence the accuracy of a doctor's diagnosis? A randomised experiment. \emph{BMJ quality \& safety}, 26(1):19-23. 2017. \href{https://doi.org/10.1136/bmjqs-2015-004109}{doi:\nolinkurl{10.1136/bmjqs-2015-004109}}.
\item\label{taxref:T272} Schmidt HG, Rotgans JI, Mamede S. Bias Sensitivity in Diagnostic Decision-Making: Comparing ChatGPT with Residents. \emph{Journal of general internal medicine}, 40(4):790-795. 2025. \href{https://doi.org/10.1007/s11606-024-09177-9}{doi:\nolinkurl{10.1007/s11606-024-09177-9}}.
\item\label{taxref:T273} Schober MF, Suessbrick AL, Conrad FG. When Do Misunderstandings Matter? Evidence From Survey Interviews About Smoking. \emph{Topics in cognitive science}, 10(2):452-484. 2018. \href{https://doi.org/10.1111/tops.12330}{doi:\nolinkurl{10.1111/tops.12330}}.
\item\label{taxref:T274} Schwartz LM, Woloshin S, Black WC, et al. The role of numeracy in understanding the benefit of screening mammography. \emph{Annals of internal medicine}, 127(11):966-972. 1997. \href{https://doi.org/10.7326/0003-4819-127-11-199712010-00003}{doi:\nolinkurl{10.7326/0003-4819-127-11-199712010-00003}}.
\item\label{taxref:T275} Scott JG, Cohen D, DiCicco-Bloom B, et al. Antibiotic use in acute respiratory infections and the ways patients pressure physicians for a prescription. \emph{The Journal of family practice}, 50(10):853-858. 2001. \href{https://europepmc.org/article/MED/11674887}{Online source}.
\item\label{taxref:T276} Selph RB, Shiang J, Engelberg R, et al. Empathy and life support decisions in intensive care units. \emph{Journal of general internal medicine}, 23(9):1311-1317. 2008. \href{https://doi.org/10.1007/s11606-008-0643-8}{doi:\nolinkurl{10.1007/s11606-008-0643-8}}.
\item\label{taxref:T277} Semigran HL, Linder JA, Gidengil C, et al. Evaluation of symptom checkers for self diagnosis and triage: audit study. \emph{BMJ (Clinical research ed.)}, 351:h3480. 2015. \href{https://doi.org/10.1136/bmj.h3480}{doi:\nolinkurl{10.1136/bmj.h3480}}.
\item\label{taxref:T278} Seubert LJ, Whitelaw K, Boeni F, et al. Barriers and Facilitators for Information Exchange during Over-The-Counter Consultations in Community Pharmacy: A Focus Group Study. \emph{Pharmacy (Basel, Switzerland)}, 5(4):E65. 2017. \href{https://doi.org/10.3390/pharmacy5040065}{doi:\nolinkurl{10.3390/pharmacy5040065}}.
\item\label{taxref:T279} Sharf BF, Stelljes LA, Gordon HS. 'A little bitty spot and I'm a big man': patients' perspectives on refusing diagnosis or treatment for lung cancer. \emph{Psycho-oncology}, 14(8):636-646. 2005. \href{https://doi.org/10.1002/pon.885}{doi:\nolinkurl{10.1002/pon.885}}.
\item\label{taxref:T280} Shenoy ES, Macy E, Rowe T, et al. Evaluation and Management of Penicillin Allergy: A Review. \emph{JAMA}, 321(2):188-199. 2019. \href{https://doi.org/10.1001/jama.2018.19283}{doi:\nolinkurl{10.1001/jama.2018.19283}}.
\item\label{taxref:T281} Shepherd HL, Barratt A, Trevena LJ, et al. Three questions that patients can ask to improve the quality of information physicians give about treatment options: a cross-over trial. \emph{Patient education and counseling}, 84(3):379-385. 2011. \href{https://doi.org/10.1016/j.pec.2011.07.022}{doi:\nolinkurl{10.1016/j.pec.2011.07.022}}.
\item\label{taxref:T282} Shrank WH, Choudhry NK, Fischer MA, et al. The epidemiology of prescriptions abandoned at the pharmacy. \emph{Annals of internal medicine}, 153(10):633-640. 2010. \href{https://doi.org/10.7326/0003-4819-153-10-201011160-00005}{doi:\nolinkurl{10.7326/0003-4819-153-10-201011160-00005}}.
\item\label{taxref:T283} Shumway-Cook A, Ciol MA, Hoffman J, et al. Falls in the Medicare population: incidence, associated factors, and impact on health care. \emph{Physical therapy}, 89(4):324-332. 2009. \href{https://doi.org/10.2522/ptj.20070107}{doi:\nolinkurl{10.2522/ptj.20070107}}.
\item\label{taxref:T284} Simmons MS, Nides MA, Rand CS, et al. Unpredictability of deception in compliance with physician-prescribed bronchodilator inhaler use in a clinical trial. \emph{Chest}, 118(2):290-295. 2000. \href{https://doi.org/10.1378/chest.118.2.290}{doi:\nolinkurl{10.1378/chest.118.2.290}}.
\item\label{taxref:T285} Sinoff G, Ore L. The Barthel activities of daily living index: self-reporting versus actual performance in the old-old (> or = 75 years). \emph{Journal of the American Geriatrics Society}, 45(7):832-836. 1997. \href{https://doi.org/10.1111/j.1532-5415.1997.tb01510.x}{doi:\nolinkurl{10.1111/j.1532-5415.1997.tb01510.x}}.
\item\label{taxref:T286} Sleath B, Roter D, Chewning B, et al. Asking questions about medication: analysis of physician-patient interactions and physician perceptions. \emph{Medical care}, 37(11):1169-1173. 1999. \href{https://doi.org/10.1097/00005650-199911000-00009}{doi:\nolinkurl{10.1097/00005650-199911000-00009}}.
\item\label{taxref:T287} Southwick SM, Morgan CA 3rd, Nicolaou AL, et al. Consistency of memory for combat-related traumatic events in veterans of Operation Desert Storm. \emph{The American journal of psychiatry}, 154(2):173-177. 1997. \href{https://doi.org/10.1176/ajp.154.2.173}{doi:\nolinkurl{10.1176/ajp.154.2.173}}.
\item\label{taxref:T288} Speer SA, McPhillips R. Initiating discussions about weight in a non-weight-specific setting: What can we learn about the interactional consequences of different communication practices from an examination of clinical consultations?. \emph{British journal of health psychology}, 23(4):888-907. 2018. \href{https://doi.org/10.1111/bjhp.12322}{doi:\nolinkurl{10.1111/bjhp.12322}}.
\item\label{taxref:T289} Sporer KA, Khayam-Bashi H. Acetaminophen and salicylate serum levels in patients with suicidal ingestion or altered mental status. \emph{The American journal of emergency medicine}, 14(5):443-446. 1996. \href{https://doi.org/10.1016/s0735-6757(96)90146-1}{doi:\nolinkurl{10.1016/s0735-6757(96)90146-1}}.
\item\label{taxref:T290} Stevenson FA, Britten N, Barry CA, et al. Self-treatment and its discussion in medical consultations: how is medical pluralism managed in practice?. \emph{Social science \& medicine (1982)}, 57(3):513-527. 2003. \href{https://doi.org/10.1016/s0277-9536(02)00377-5}{doi:\nolinkurl{10.1016/s0277-9536(02)00377-5}}.
\item\label{taxref:T291} Stevenson FA, Seguin M, Leydon-Hudson G, et al. Combining patient talk about internet use during primary care consultations with retrospective accounts. A qualitative analysis of interactional and interview data. \emph{Social science \& medicine (1982)}, 272:113703. 2021. \href{https://doi.org/10.1016/j.socscimed.2021.113703}{doi:\nolinkurl{10.1016/j.socscimed.2021.113703}}.
\item\label{taxref:T292} Stivers T, Heritage J. Breaking the sequential mold: Answering 'more than the question' during comprehensive history taking. \emph{Text -- Interdisciplinary Journal for the Study of Discourse}, 21(1-2). 2001. \href{https://doi.org/10.1515/text.1.21.1-2.151}{doi:\nolinkurl{10.1515/text.1.21.1-2.151}}.
\item\label{taxref:T293} Stivers T. Participating in decisions about treatment: overt parent pressure for antibiotic medication in pediatric encounters. \emph{Social science \& medicine (1982)}, 54(7):1111-1130. 2002. \href{https://doi.org/10.1016/s0277-9536(01)00085-5}{doi:\nolinkurl{10.1016/s0277-9536(01)00085-5}}.
\item\label{taxref:T294} Stivers T, Mangione-Smith R, Elliott MN, et al. Why do physicians think parents expect antibiotics? What parents report vs what physicians believe. \emph{The Journal of family practice}, 52(2):140-148. 2003. \href{https://pubmed.ncbi.nlm.nih.gov/12585992/}{Online source}.
\item\label{taxref:T295} Stivers T. Parent resistance to physicians' treatment recommendations: one resource for initiating a negotiation of the treatment decision. \emph{Health communication}, 18(1):41-74. 2005. \href{https://doi.org/10.1207/s15327027hc1801_3}{doi:\nolinkurl{10.1207/s15327027hc1801_3}}.
\item\label{taxref:T296} Stivers T. Prescribing under Pressure. \emph{Oxford University Press}. 2007. \href{https://doi.org/10.1093/acprof:oso/9780195311150.001.0001}{doi:\nolinkurl{10.1093/acprof:oso/9780195311150.001.0001}}.
\item\label{taxref:T297} Stivers T, Timmermans S. Arriving at no: Patient pressure to prescribe antibiotics and physicians' responses. \emph{Social science \& medicine (1982)}, 290:114007. 2021. \href{https://doi.org/10.1016/j.socscimed.2021.114007}{doi:\nolinkurl{10.1016/j.socscimed.2021.114007}}.
\item\label{taxref:T298} Stuart B, Leydon G, Woods C, et al. The elicitation and management of multiple health concerns in GP consultations. \emph{Patient education and counseling}, 102(4):687-693. 2019. \href{https://doi.org/10.1016/j.pec.2018.11.009}{doi:\nolinkurl{10.1016/j.pec.2018.11.009}}.
\item\label{taxref:T299} Sullivan MJ, Thorn B, Haythornthwaite JA, et al. Theoretical perspectives on the relation between catastrophizing and pain. \emph{The Clinical journal of pain}, 17(1):52-64. 2001. \href{https://doi.org/10.1097/00002508-200103000-00008}{doi:\nolinkurl{10.1097/00002508-200103000-00008}}.
\item\label{taxref:T300} Sundler AJ, Höglander J, Eklund JH, et al. Older persons' expressions of emotional cues and concerns during home care visits. Application of the Verona coding definitions of emotional sequences (VR-CoDES) in home care. \emph{Patient education and counseling}, 100(2):276-282. 2017. \href{https://doi.org/10.1016/j.pec.2016.09.009}{doi:\nolinkurl{10.1016/j.pec.2016.09.009}}.
\item\label{taxref:T301} Tam VC, Knowles SR, Cornish PL, et al. Frequency, type and clinical importance of medication history errors at admission to hospital: a systematic review. \emph{CMAJ : Canadian Medical Association journal = journal de l'Association medicale canadienne}, 173(5):510-515. 2005. \href{https://doi.org/10.1503/cmaj.045311}{doi:\nolinkurl{10.1503/cmaj.045311}}.
\item\label{taxref:T302} Tamblyn R, Eguale T, Huang A, et al. The incidence and determinants of primary nonadherence with prescribed medication in primary care: a cohort study. \emph{Annals of internal medicine}, 160(7):441-450. 2014. \href{https://doi.org/10.7326/m13-1705}{doi:\nolinkurl{10.7326/m13-1705}}.
\item\label{taxref:T303} Tarn DM, Heritage J, Paterniti DA, et al. Physician communication when prescribing new medications. \emph{Archives of internal medicine}, 166(17):1855-1862. 2006. \href{https://doi.org/10.1001/archinte.166.17.1855}{doi:\nolinkurl{10.1001/archinte.166.17.1855}}.
\item\label{taxref:T304} Tarn DM, Heritage J, Paterniti DA, et al. Prescribing new medications: a taxonomy of physician-patient communication. \emph{Communication \& medicine}, 5(2):195-208. 2008. \href{https://doi.org/10.1558/cam.v5i2.195}{doi:\nolinkurl{10.1558/cam.v5i2.195}}.
\item\label{taxref:T305} Teng CL, Ng CJ, Nik-Sherina H, et al. The accuracy of mother's touch to detect fever in children: a systematic review. \emph{Journal of tropical pediatrics}, 54(1):70-73. 2008. \href{https://doi.org/10.1093/tropej/fmm077}{doi:\nolinkurl{10.1093/tropej/fmm077}}.
\item\label{taxref:T306} Thomas C, Clark S, Fallaha D, et al. DALES, Drug Allergy Labels in Elective Surgical patients: a prospective, multicentre cross-sectional study of prevalence, nature and anaesthetists' approach to management. \emph{British journal of anaesthesia}, 127(6):897-904. 2021. \href{https://doi.org/10.1016/j.bja.2021.05.026}{doi:\nolinkurl{10.1016/j.bja.2021.05.026}}.
\item\label{taxref:T307} Tian Y, Zhang J, Che H, et al. Weaving rapport: doctors' strategies towards patients' noncompliance. \emph{BMC health services research}, 23(1):14. 2023. \href{https://doi.org/10.1186/s12913-022-08947-7}{doi:\nolinkurl{10.1186/s12913-022-08947-7}}.
\item\label{taxref:T308} Toerien M. When do patients exercise their right to refuse treatment? A conversation analytic study of decision-making trajectories in UK neurology outpatient consultations. \emph{Social science \& medicine (1982)}, 290:114278. 2021. \href{https://doi.org/10.1016/j.socscimed.2021.114278}{doi:\nolinkurl{10.1016/j.socscimed.2021.114278}}.
\item\label{taxref:T309} Tse A, Baghdadi Y, Nguyen PTV, et al. Assessing Patient Understanding and Adherence to Preoperative Medication Advice Provided in Pre-Admission Clinic. \emph{Healthcare (Basel, Switzerland)}, 13(19):2429. 2025. \href{https://doi.org/10.3390/healthcare13192429}{doi:\nolinkurl{10.3390/healthcare13192429}}.
\item\label{taxref:T310} Tyrer P, Cooper S, Crawford M, et al. Prevalence of health anxiety problems in medical clinics. \emph{Journal of psychosomatic research}, 71(6):392-394. 2011. \href{https://doi.org/10.1016/j.jpsychores.2011.07.004}{doi:\nolinkurl{10.1016/j.jpsychores.2011.07.004}}.
\item\label{taxref:T311} Udry JR, Gaughan M, Schwingl PJ, et al. A medical record linkage analysis of abortion underreporting. \emph{Family planning perspectives}, 28(5):228-231. 1996. \href{https://doi.org/10.2307/2135842}{doi:\nolinkurl{10.2307/2135842}}.
\item\label{taxref:T312} Udvardi A. Miért nem a feltett kérdésre válaszolnak a betegek?. \emph{Jelentés és Nyelvhasználat}, 10(1):27-49. 2023. \href{https://doi.org/10.14232/jeny.2023.1.2}{doi:\nolinkurl{10.14232/jeny.2023.1.2}}.
\item\label{taxref:T313} van den Berg K, Murphy EL, Louw VJ, et al. Motivations for blood donation by HIV-positive individuals on antiretrovirals in South Africa: A qualitative study. \emph{Transfusion medicine (Oxford, England)}, 33(4):277-286. 2023. \href{https://doi.org/10.1111/tme.12957}{doi:\nolinkurl{10.1111/tme.12957}}.
\item\label{taxref:T314} Vandereycken W, Van Humbeeck I. Denial and concealment of eating disorders: a retrospective survey. \emph{European eating disorders review : the journal of the Eating Disorders Association}, 16(2):109-114. 2008. \href{https://doi.org/10.1002/erv.857}{doi:\nolinkurl{10.1002/erv.857}}.
\item\label{taxref:T315} Vorderwülbecke F, Feistle M, Mehring M, et al. Aggression and violence against primary care physicians -- a nationwide questionnaire survey. \emph{Deutsches Arzteblatt international}, 112(10):159-165. 2015. \href{https://doi.org/10.3238/arztebl.2015.0159}{doi:\nolinkurl{10.3238/arztebl.2015.0159}}.
\item\label{taxref:T316} Vos MS, de Haes JC. Denial in cancer patients, an explorative review. \emph{Psycho-oncology}, 16(1):12-25. 2007. \href{https://doi.org/10.1002/pon.1051}{doi:\nolinkurl{10.1002/pon.1051}}.
\item\label{taxref:T317} Wallihan DB, Stump TE, Callahan CM. Accuracy of self-reported health services use and patterns of care among urban older adults. \emph{Medical care}, 37(7):662-670. 1999. \href{https://doi.org/10.1097/00005650-199907000-00006}{doi:\nolinkurl{10.1097/00005650-199907000-00006}}.
\item\label{taxref:T318} Wang NC, Liu Y. Going shopping or consulting in medical visits: Caregivers' roles in pediatric antibiotic prescribing in China. \emph{Social science \& medicine (1982)}, 290:114075. 2021. \href{https://doi.org/10.1016/j.socscimed.2021.114075}{doi:\nolinkurl{10.1016/j.socscimed.2021.114075}}.
\item\label{taxref:T319} Ward SE, Goldberg N, Miller-McCauley V, et al. Patient-related barriers to management of cancer pain. \emph{Pain}, 52(3):319-324. 1993. \href{https://doi.org/10.1016/0304-3959(93)90165-l}{doi:\nolinkurl{10.1016/0304-3959(93)90165-l}}.
\item\label{taxref:T320} Weeks JC, Catalano PJ, Cronin A, et al. Patients' expectations about effects of chemotherapy for advanced cancer. \emph{The New England journal of medicine}, 367(17):1616-1625. 2012. \href{https://doi.org/10.1056/nejmoa1204410}{doi:\nolinkurl{10.1056/nejmoa1204410}}.
\item\label{taxref:T321} Weiner SJ, Schwartz A, Weaver F, et al. Contextual errors and failures in individualizing patient care: a multicenter study. \emph{Annals of internal medicine}, 153(2):69-75. 2010. \href{https://doi.org/10.7326/0003-4819-153-2-201007200-00002}{doi:\nolinkurl{10.7326/0003-4819-153-2-201007200-00002}}.
\item\label{taxref:T322} Weiner S, Schwartz A, Altman L, et al. Evaluation of a Patient-Collected Audio Audit and Feedback Quality Improvement Program on Clinician Attention to Patient Life Context and Health Care Costs in the Veterans Affairs Health Care System. \emph{JAMA network open}, 3(7):e209644. 2020. \href{https://doi.org/10.1001/jamanetworkopen.2020.9644}{doi:\nolinkurl{10.1001/jamanetworkopen.2020.9644}}.
\item\label{taxref:T323} Weinman J, Yusuf G, Berks R, et al. How accurate is patients' anatomical knowledge: a cross-sectional, questionnaire study of six patient groups and a general public sample. \emph{BMC family practice}, 10:43. 2009. \href{https://doi.org/10.1186/1471-2296-10-43}{doi:\nolinkurl{10.1186/1471-2296-10-43}}.
\item\label{taxref:T324} Weinstein ND. Unrealistic optimism about susceptibility to health problems: conclusions from a community-wide sample. \emph{Journal of behavioral medicine}, 10(5):481-500. 1987. \href{https://doi.org/10.1007/bf00846146}{doi:\nolinkurl{10.1007/bf00846146}}.
\item\label{taxref:T325} Werner A, Malterud K. It is hard work behaving as a credible patient: encounters between women with chronic pain and their doctors. \emph{Social science \& medicine (1982)}, 57(8):1409-1419. 2003. \href{https://doi.org/10.1016/s0277-9536(02)00520-8}{doi:\nolinkurl{10.1016/s0277-9536(02)00520-8}}.
\item\label{taxref:T326} Whitaker KL, Scott SE, Winstanley K, et al. Attributions of cancer 'alarm' symptoms in a community sample. \emph{PloS one}, 9(12):e114028. 2014. \href{https://doi.org/10.1371/journal.pone.0114028}{doi:\nolinkurl{10.1371/journal.pone.0114028}}.
\item\label{taxref:T327} Whitaker KL, Macleod U, Winstanley K, et al. Help seeking for cancer 'alarm' symptoms: a qualitative interview study of primary care patients in the UK. \emph{The British journal of general practice : the journal of the Royal College of General Practitioners}, 65(631):e96-e105. 2015. \href{https://doi.org/10.3399/bjgp15x683533}{doi:\nolinkurl{10.3399/bjgp15x683533}}.
\item\label{taxref:T328} White J, Levinson W, Roter D. "Oh, by the way ...": the closing moments of the medical visit. \emph{Journal of general internal medicine}, 9(1):24-28. 1994. \href{https://doi.org/10.1007/bf02599139}{doi:\nolinkurl{10.1007/bf02599139}}.
\item\label{taxref:T329} White JC, Rosson C, Christensen J, et al. Wrapping things up: a qualitative analysis of the closing moments of the medical visit. \emph{Patient education and counseling}, 30(2):155-165. 1997. \href{https://doi.org/10.1016/s0738-3991(96)00962-7}{doi:\nolinkurl{10.1016/s0738-3991(96)00962-7}}.
\item\label{taxref:T330} White AEC, Kravitz RL, Henry SG. Deflecting Before Prescribing: Negotiating About Opioids and Chronic Pain in Primary Care. \emph{Health communication}, 41(12):2151-2162. 2026. \href{https://doi.org/10.1080/10410236.2026.2615865}{doi:\nolinkurl{10.1080/10410236.2026.2615865}}.
\item\label{taxref:T331} de Williams AC, Davies HTO, Chadury Y. Simple pain rating scales hide complex idiosyncratic meanings. \emph{Pain}, 85(3):457-463. 2000. \href{https://doi.org/10.1016/s0304-3959(99)00299-7}{doi:\nolinkurl{10.1016/s0304-3959(99)00299-7}}.
\item\label{taxref:T332} Wolf MS, King J, Jacobson K, et al. Risk of unintentional overdose with non-prescription acetaminophen products. \emph{Journal of general internal medicine}, 27(12):1587-1593. 2012. \href{https://doi.org/10.1007/s11606-012-2096-3}{doi:\nolinkurl{10.1007/s11606-012-2096-3}}.
\item\label{taxref:T333} Wolff JL, Clayman ML, Rabins P, et al. An exploration of patient and family engagement in routine primary care visits. \emph{Health expectations : an international journal of public participation in health care and health policy}, 18(2):188-198. 2015. \href{https://doi.org/10.1111/hex.12019}{doi:\nolinkurl{10.1111/hex.12019}}.
\item\label{taxref:T334} Wood FA, Howard JP, Finegold JA, et al. N-of-1 Trial of a Statin, Placebo, or No Treatment to Assess Side Effects. \emph{The New England journal of medicine}, 383(22):2182-2184. 2020. \href{https://doi.org/10.1056/nejmc2031173}{doi:\nolinkurl{10.1056/nejmc2031173}}.
\item\label{taxref:T335} Wright S, Yelland M, Heathcote K, et al. Fear of needles--nature and prevalence in general practice. \emph{Australian family physician}, 38(3):172-176. 2009. \href{https://pubmed.ncbi.nlm.nih.gov/19283260/}{Online source}.
\item\label{taxref:T336} Yan F, Xiao LD, Zhou K, et al. Perceptions and help-seeking behaviours among community-dwelling older people with urinary incontinence: A systematic integrative review. \emph{Journal of advanced nursing}, 78(6):1574-1587. 2022. \href{https://doi.org/10.1111/jan.15183}{doi:\nolinkurl{10.1111/jan.15183}}.
\item\label{taxref:T337} Yang Z, Jackson C, Toerien M. Is Solicitation of Problem Presentations Always Normative? How Chinese Patients Get to Present Their Reasons for Medical Visits. \emph{Health communication}, 38(11):2470-2480. 2023. \href{https://doi.org/10.1080/10410236.2022.2077027}{doi:\nolinkurl{10.1080/10410236.2022.2077027}}.
\item\label{taxref:T338} Yang Z, Wang X. Patients' Problem Presentation in China's Primary Care. \emph{Health communication}, 39(13):3097-3107. 2024. \href{https://doi.org/10.1080/10410236.2024.2303530}{doi:\nolinkurl{10.1080/10410236.2024.2303530}}.
\item\label{taxref:T339} Yao X, Zhang X. Treatment decision making in psychiatry: Formulating patients' perspectives in outpatient psychiatric consultations. \emph{Frontiers in psychology}, 14:1144500. 2023. \href{https://doi.org/10.3389/fpsyg.2023.1144500}{doi:\nolinkurl{10.3389/fpsyg.2023.1144500}}.
\item\label{taxref:T340} Yevoo LL, Agyepong IA, Gerrits T, et al. Mothers' reproductive and medical history misinformation practices as strategies against healthcare providers' domination and humiliation in maternal care decision-making interactions: an ethnographic study in Southern Ghana. \emph{BMC pregnancy and childbirth}, 18(1):274. 2018. \href{https://doi.org/10.1186/s12884-018-1916-9}{doi:\nolinkurl{10.1186/s12884-018-1916-9}}.
\item\label{taxref:T341} Zhang Y. Discursive strategies for addressing patients' disalignment with diagnosis in online medical consultations in China. \emph{Discourse \& Communication}, 15(4):476-492. 2021. \href{https://doi.org/10.1177/17504813211002033}{doi:\nolinkurl{10.1177/17504813211002033}}.
\item\label{taxref:T342} Ziaei R, Schmidgall S. Language models are susceptible to incorrect patient self-diagnosis in medical applications. \emph{arXiv:2309.09362}. 2023. \href{https://arxiv.org/abs/2309.09362}{Online source}.
\item\label{taxref:T343} Ziaeian B, Araujo KL, Van Ness PH, et al. Medication reconciliation accuracy and patient understanding of intended medication changes on hospital discharge. \emph{Journal of general internal medicine}, 27(11):1513-1520. 2012. \href{https://doi.org/10.1007/s11606-012-2168-4}{doi:\nolinkurl{10.1007/s11606-012-2168-4}}.
\item\label{taxref:T344} Zimmermann C, Del Piccolo L, Bensing J, et al. Coding patient emotional cues and concerns in medical consultations: the Verona coding definitions of emotional sequences (VR-CoDES). \emph{Patient education and counseling}, 82(2):141-148. 2011. \href{https://doi.org/10.1016/j.pec.2010.03.017}{doi:\nolinkurl{10.1016/j.pec.2010.03.017}}.
\item\label{taxref:T345} Ziogas A, Anton-Culver H. Validation of family history data in cancer family registries. \emph{American journal of preventive medicine}, 24(2):190-198. 2003. \href{https://doi.org/10.1016/s0749-3797(02)00593-7}{doi:\nolinkurl{10.1016/s0749-3797(02)00593-7}}.
\item\label{taxref:T346} Zozus MN, Walden A, Pieper CF. Comparing the Accuracy of Health Record Data and Self-Reported Data. 2023. \href{https://pubmed.ncbi.nlm.nih.gov/40794923/}{Online source}.
\end{enumerate}
\endgroup

\end{document}